\pdfoutput=1

\documentclass[10pt,twocolumn,letterpaper]{article}

\usepackage[pagenumbers]{cvpr} %

\usepackage{array}
\usepackage{tabularx}       %
\newcolumntype{Y}{>{\centering\arraybackslash}X}
\usepackage{multirow}
\usepackage{makecell}
\usepackage{colortbl}       %
\usepackage{float}          %
\usepackage{pifont}         %

\ifdefined\pdfsuppressptexinfo\pdfsuppressptexinfo=-1\relax\fi

\makeatletter
\newcommand\geodyn@displayskips{%
  \setlength\abovedisplayskip{6pt plus 2pt minus 2pt}%
  \setlength\belowdisplayskip{6pt plus 2pt minus 2pt}%
  \setlength\abovedisplayshortskip{1pt plus 2pt}%
  \setlength\belowdisplayshortskip{3pt plus 2pt minus 1pt}%
}
\g@addto@macro\normalsize{\geodyn@displayskips}
\AtBeginDocument{\geodyn@displayskips}
\makeatother

\newcommand{\fst}[1]{\cellcolor{red!25}\textbf{#1}}
\newcommand{\snd}[1]{\cellcolor{orange!25}#1}
\newcommand{\trd}[1]{\cellcolor{yellow!15}#1}
\newcommand{\newpara}[1]{\noindent\textbf{#1}}
\newcommand{\cmark}{\textcolor{green}{\checkmark}}
\newcommand{\xmark}{\textcolor{red}{\ding{55}}}

\definecolor{cigray}{gray}{0.45}
\makeatletter
\newcommand{\cismaller}{%
  \ifdim\f@size pt>10.5pt \normalsize
  \else\ifdim\f@size pt>9.5pt \small
  \else\ifdim\f@size pt>8.5pt \footnotesize
  \else\ifdim\f@size pt>7.5pt \scriptsize
  \else \tiny\fi\fi\fi\fi}
\makeatother
\newcommand{\ci}[1]{{\cismaller\color{cigray}#1}}

\newcommand{\cblock}{\text{\textsc{C}}}
\newcommand{\bblock}{\text{\textsc{B}}}

\definecolor{green}{rgb}{0.22, 0.7, 0.22}
\definecolor{orange}{rgb}{1.0, 0.4, 0}
\definecolor{novelblue}{HTML}{1F6F8B}
\definecolor{lossred}{HTML}{C62828}

\definecolor{cvprblue}{rgb}{0.21,0.49,0.74}
\usepackage[pagebackref,breaklinks,colorlinks,allcolors=cvprblue]{hyperref}

\def\confName{CVPR}
\def\confYear{2027}

\makeatletter
\def\abstract{%
   \iftoggle{cvprpagenumbers}{}{\thispagestyle{empty}}%
   \centerline{\large\bf Abstract}%
   \vspace*{7pt}\noindent%
   \it\ignorespaces%
}

\makeatother

\makeatletter
\def\@maketitle{
   \newpage
   \null
   \vskip \dimexpr .375in-12pt\relax
   \begin{center}
      {\Large \bf \@title \par}
      \vspace*{16pt}{
        \large
        \lineskip .5em
        \begin{tabular}[t]{c}
          \@author
        \end{tabular}
        \par
      }
      \vskip .5em
      \vspace*{4pt}
   \end{center}
}
\makeatother

\title{GeoDYN: 4D Geometry-Grounded Video Diffusion for Dynamic View Synthesis}

\author{%
Minjun Kang$^{1}$\quad
Inkyu Shin$^{2\dagger}$\quad
Myungchul Kim$^{1}$\quad
Seungho Han$^{3}$\quad
In So Kweon$^{1}$\quad
Kuk-Jin Yoon$^{1}$\\[2pt]
{\normalsize $^{1}$KAIST\qquad $^{2}$Luma AI\qquad $^{3}$Hanyang University}
}

\begin{document}
\twocolumn[{%
\renewcommand\twocolumn[1][]{#1}%
\maketitle
\begin{center}
    \vspace{-6mm}
    \centering
    \captionsetup{type=figure}
    \includegraphics[width=0.98\textwidth]{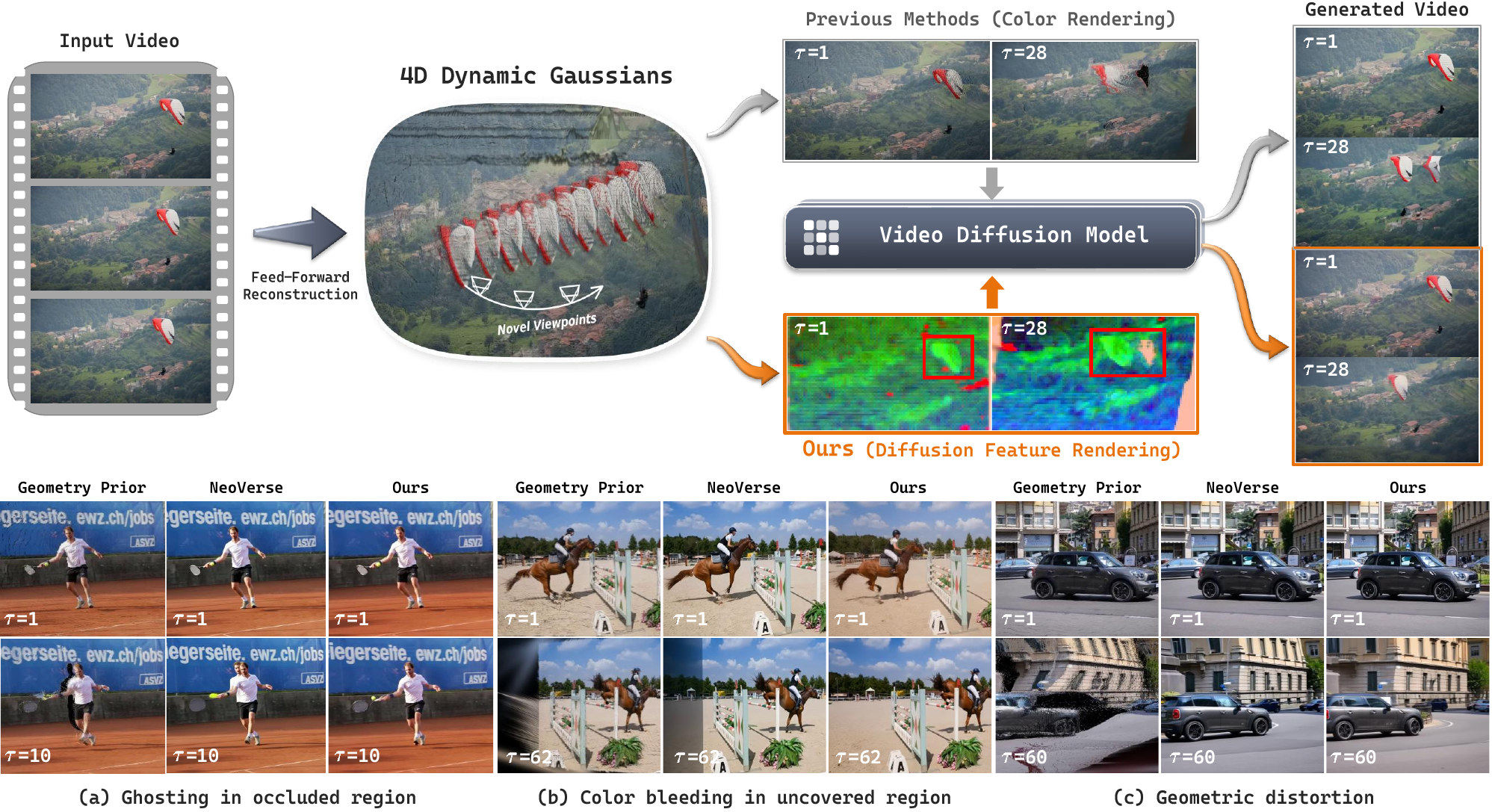}
    \vspace{-3mm}
    \captionof{figure}{\textbf{Pixel rendering versus feature transport.}
\textbf{Top:} Previous methods~\citep{yang2026neoverse,lin2026vista4d,ren2025gen3c}
condition video diffusion on rendered appearance from the geometry prior.
GeoDYN instead transports source-video features through the 4D Gaussians and
repeatedly injects them across the backbone.
\textbf{Bottom:} Compared with NeoVerse, GeoDYN reduces
\textbf{(a)} ghosting in occluded regions, \textbf{(b)} color bleeding from erroneous reconstructions in unseen
regions, and \textbf{(c)} geometric distortion inherited from the geometry prior across timestamp $\tau$.
See the \href{https://minjunkang.github.io/GeoDYN/}{project page}.}
    \label{fig:teaser}
\end{center}

}]
{\renewcommand\thefootnote{\fnsymbol{footnote}}\footnotetext[2]{Work done while at Luma AI.}}
\begin{abstract}
Dynamic novel view synthesis requires both geometric consistency with the observed video and the ability to synthesize unobserved regions.
Existing geometry-conditioned generative methods render a reconstructed 4D prior into the target view and encode the resulting incomplete view as a condition, so its holes and rendering artifacts spread into the latent features of the video diffusion backbone.
We therefore argue that how the prior is delivered can matter as much as backbone scale, and introduce \textbf{GeoDYN}, which uses a 4D Gaussian prior to transport source-video features, rather than rendered appearance, to target cameras and scene times at multiple DiT blocks of the backbone.
Each GeoDYN block refines the transported features and fuses them adaptively, reducing geometry guidance in weak-prior regions, where the geometry prior covers little of the target view.
With the same 1.3B backbone, geometry prior, and training datasets, GeoDYN reduces LPIPS by 34\% and FID by 48\% relative to a pixel-rendering baseline on the Cam$\times$Time benchmark, with a weak-prior PSNR gain more than twice the strong-prior gain (2.7 versus 1.2\,dB).
With a 14B backbone and 3.4$\times$ less training data than a 14B pixel-rendering baseline, GeoDYN achieves the lowest FID on two monocular benchmarks and outperforms that baseline in fidelity across spatial and temporal control.
\end{abstract}

\section{Introduction}
\label{sec:intro}
Dynamic novel view synthesis (NVS) aims to render a dynamic scene from arbitrary camera viewpoints and at arbitrary scene times, given a monocular video.
Such controllable 4D generation is important for video reframing, robotics simulation, and autonomous driving, and is becoming a core capability of interactive world models such as Atlas~\citep{worldlabs2026atlas}.
This requires both geometric consistency with the input video and the synthesis of unobserved regions.

Existing approaches follow two complementary directions.
\textbf{Feed-forward reconstruction}~\citep{liu2026worldmirror,xu20254dgt} provides strong geometric grounding but struggles to synthesize unobserved regions.
\textbf{Camera- and time-controlled video generation}~\citep{wang2026bullettime,huang2025spacetimepilot} synthesizes unseen content, but relies on implicit geometry, often yielding inaccurate camera control under challenging trajectories (Tab.~\ref{tab:mono}).
\textbf{Geometry-conditioned generation}~\citep{huang2025vivid4d,cao2025uni3c,
wang2025cinemaster,cao2026freeorbit4d,song2026taming,lin2026vista4d,yang2026neoverse,kim2026c4g}
bridges the two by guiding video diffusion with explicit geometry.
While this paradigm has largely advanced through better reconstruction, less attention has been paid to \emph{how} the geometry prior is delivered to the diffusion model.

Most existing methods~\citep{yang2026neoverse,lin2026vista4d}
render the geometry prior into RGB, depth, or geometric buffers and feed them to a control branch~\citep{jiang2025vace}.
We refer to this family as \textbf{pixel-rendering methods}.
Using NeoVerse~\citep{yang2026neoverse} as a representative method, we observe three characteristic failures (Fig.~\ref{fig:teaser}): ghosting from residual geometry in occluded regions, color bleeding from erroneous reconstructions in unseen regions, and geometric distortion inherited from the geometry prior.
Ghosting and color bleeding stem from how the prior is injected, and the same injection lets a distorted prior cost more fidelity. Pixel-rendering methods render the prior into the target view and encode this view with the video VAE as the condition. The rendered view is incomplete in \emph{weak-prior regions}, where the prior covers little of the target view, and its holes and artifacts spread into the latent features that the backbone receives, even when a coverage mask marks where the prior is missing.
So far, these artifacts have been absorbed by scale: re-implemented on a 1.3B backbone with the same prior and training datasets as our model, NeoVerse degrades sharply, especially in weak-prior regions (Tab.~\ref{tab:controlled}, Sec.~\ref{sec:exp_controlled}). This raises a simple question: \emph{can the prior guide the diffusion model without first being rendered into colors?}
\begin{figure}[t]
    \centering
    \includegraphics[width=\linewidth]{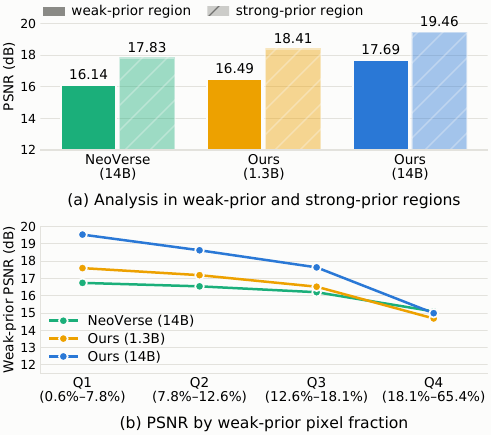}
    \vspace{-5mm}
    \caption{\textbf{Robustness in weak-prior regions.}
    We evaluate on Cam$\times$Time~\citep{huang2025spacetimepilot}.
    Weak-prior regions are target pixels where the accumulated alpha of the WorldMirror~\cite{liu2026worldmirror} prior is below $\eta=0.1$, and the rest are strong-prior regions.
    \textbf{(a)}~We report the PSNR in weak- and strong-prior regions. GeoDYN (1.3B), the final 32K-step model, is on par with the released NeoVerse (14B) in weak-prior regions and above it in strong-prior regions, and GeoDYN (14B) improves on it in both.
    \textbf{(b)}~We report the PSNR in weak-prior regions against the fraction of weak-prior pixels per clip.}
    \label{fig:coverage}
    \vspace{-5mm}
\end{figure}

We address this problem with \textbf{GeoDYN}, which repeatedly transports source-video features through the 4D geometry prior instead of passing its rendered appearance.
Each GeoDYN block, inserted between control blocks, uplifts the control features onto the 4D Gaussians at high spatial resolution, refines the Gaussian features and opacities, renders them at the target camera and time with Gaussian-indexed correspondence, and adaptively fuses the result into the DiT backbone~\citep{peebles2023scalable} (Fig.~\ref{fig:method}).
This design targets each failure in Fig.~\ref{fig:teaser}. Against \textbf{ghosting}, refinement adapts the Gaussians to the transported features and lowers the opacity of low-confidence geometry; against \textbf{color bleeding}, weak-prior regions receive little feature guidance instead of erroneous rendered colors; and against inherited \textbf{geometric distortion}, a globally distorted prior costs less fidelity than it does with pixel rendering.

In a matched comparison, where GeoDYN and a re-implemented NeoVerse share the Wan2.1-1.3B backbone~\citep{wan2025}, WorldMirror prior~\citep{liu2026worldmirror}, training datasets, and iterations, GeoDYN reduces LPIPS by 34\% and FID by 48\% on Cam$\times$Time~\citep{huang2025spacetimepilot}, gains most in weak-prior regions, and matches the target-view reconstruction of the released NeoVerse (14B), whose backbone is ten times larger (Sec.~\ref{sec:exp_controlled}).
With a 14B backbone, GeoDYN achieves the best FID on both monocular benchmarks and outperforms NeoVerse (14B) in target-view reconstruction in all temporal-control categories and in weak-prior regions (Tabs.~\ref{tab:mono} and~\ref{tab:category}, Fig.~\ref{fig:coverage}).
Ablations identify high-resolution feature transport, Gaussian-indexed correspondence, and feature refinement as the main contributors (Sec.~\ref{sec:ablation}).
Feature transport thus improves robustness to incomplete geometry without increasing backbone capacity.

In summary, our main contributions are as follows.
\begin{itemize}[leftmargin=*, itemsep=2pt, topsep=2pt]
    \item We propose \textbf{GeoDYN}, which delivers a 4D Gaussian prior to video diffusion by transporting source-video features to the target camera and time instead of rendering the prior's appearance. In a matched comparison with the same backbone, prior, and data, it outperforms pixel rendering, most of all where the prior is incomplete.

    \item We design a GeoDYN block that plugs into a control branch and consists of high-resolution feature transport, Gaussian-indexed correspondence, and 4D Gaussian refinement, which preserve source detail and improve the geometric consistency of the transported features.

    \item We introduce \textbf{BlenderObj}, a benchmark with exact ground truth for every combination of camera path and scene time, which evaluates spatial and temporal control together and, with its ground-truth depth, enables controlled experiments on the quality of the geometry prior.
\end{itemize}

\section{Related Work}
\label{sec:related}
\begin{table}[t]
\centering
\scriptsize
\setlength{\tabcolsep}{4pt}
\renewcommand{\arraystretch}{1.1}
\caption{\textbf{Methods for dynamic NVS.} We group baselines into camera- and time-controlled generation and geometry-conditioned generation. GeoDYN belongs to the latter but transports features through the 4D Gaussians instead of rendered geometry.}
\label{tab:baselines}
\vspace{-3mm}
\resizebox{\linewidth}{!}{%
\begin{tabular}{@{}llcc@{}}
\toprule
Method & Diffusion backbone & Camera control & Time control \\
\midrule
\rowcolor{blue!15}\multicolumn{4}{l}{\textbf{Camera- and Time-Controlled Generation}} \\
ReCamMaster~\citep{bai2025recammaster}                        & Wan2.1 1.3B~\citep{wan2025}         & Extrinsics            & \xmark \\
BulletTime~\citep{wang2026bullettime}                         & CogVideoX1.5 5B~\citep{yang2024cogvideox}  & Extrinsics            & \cmark \\ %
SpaceTimePilot~\citep{huang2025spacetimepilot}  & Wan2.1 1.3B~\citep{wan2025}         & Extrinsics            & \cmark \\
\midrule
\rowcolor{blue!15}\multicolumn{4}{l}{\textbf{Geometry Conditioned Generation}} \\
TrajectoryCrafter~\citep{yu2025trajectorycrafter}                  & CogVideoX-Fun 5B~\citep{aigc_apps_VideoX_Fun_2026} & Point cloud           & \xmark \\
GEN3C~\citep{ren2025gen3c}                              & Cosmos 7B~\citep{agarwal2026cosmos}        & Point cloud           & \xmark \\
Vista4D~\citep{lin2026vista4d}                  & Wan2.1 14B~\citep{wan2025}          & Point cloud           & \xmark \\
NeoVerse~\citep{yang2026neoverse}               & Wan2.1 14B~\citep{wan2025}          & 4D Gaussians (RGB)    & \cmark \\
\rowcolor{gray!15}\textbf{GeoDYN (Ours)}       & Wan2.1 14B~\citep{wan2025}          & 4D Gaussians (Feature) & \cmark \\
\bottomrule
\end{tabular}}
\vspace{-4mm}
\end{table}

\subsection{Generative Dynamic Novel View Synthesis}
\label{sec:related_geocond}

Reconstruction-based dynamic NVS methods explicitly model scene geometry and motion using dynamic NeRFs, 4D Gaussians, or monocular reconstruction priors~\citep{pumarola2021dnerf,park2021hypernerf,wu2024_4dgs,wang2025shapeofmotion,lei2025mosca,zhang2025monst3r}, but remain limited in synthesizing unobserved regions.
Generative dynamic NVS addresses this through two paradigms.
\textbf{Camera- and time-controlled generation} directly conditions video diffusion
on camera trajectories~\citep{bai2025recammaster,li2026cameraanything}, with
BulletTime~\citep{wang2026bullettime} and
SpaceTimePilot~\citep{huang2025spacetimepilot} additionally enabling temporal
control, but relies on implicitly learned geometry.
\textbf{Geometry-conditioned generation} instead combines reconstruction with
video diffusion using point cloud
priors~\citep{yu2025trajectorycrafter,ren2025gen3c,lin2026vista4d,
wizadwongsa2026sierpinskicam,cao2026freeorbit4d} or Gaussian representations~\citep{zhu2026worldfrommotion,liu2026worldmirror,yang2026neoverse,kim2026c4g}.
These priors are typically rendered into RGB or geometric buffers and injected through ControlNet~\citep{zhang2023controlnet,jiang2025vace}, allowing video diffusion to correct reconstruction artifacts~\citep{yang2026neoverse,lin2026vista4d,zhu2026worldfrommotion,kim2026c4g}.
\textbf{GeoDYN} follows this setting with the feed-forward 4D reconstruction model WorldMirror~\citep{liu2026worldmirror,yang2026neoverse} but uses the geometry to transport source-video features instead of injecting its rendered appearance.

\subsection{Feature Lifting onto Gaussian Representations}
\label{sec:related_lifting}
Feature 3DGS~\citep{zhou2024feature3dgs} and
LangSplat~\citep{qin2024langsplat} distill 2D foundation-model features into 3D Gaussians for open-vocabulary scene understanding, while
Dr.Splat~\citep{junseong2025drsplat} and
LUDVIG~\citep{marrie2025ludvig} directly associate 2D features with Gaussians
without per-scene feature-field optimization.
Feature4X~\citep{zhou2025feature4x} extends feature fields to dynamic scenes,
and C4G~\citep{kim2026c4g} lifts foundation features onto feed-forward 4D
Gaussians for tracking and scene understanding.
These methods primarily use lifted features for understanding rather than
generation.
GeoNVS~\citep{kang2026geonvs} extends feature lifting to generative NVS by projecting diffusion features onto static 3D Gaussians and fusing their renderings into a camera-controlled U-Net backbone.
GeoDYN addresses dynamic scenes and temporal control with a frozen DiT backbone~\citep{wan2025} that takes no trajectory input; this setting requires a camera and time control branch, high-resolution feature transport, and source space--time correspondence.

\section{Method}
\label{sec:method}

\begin{figure*}[t]
    \centering
    \includegraphics[width=\linewidth]{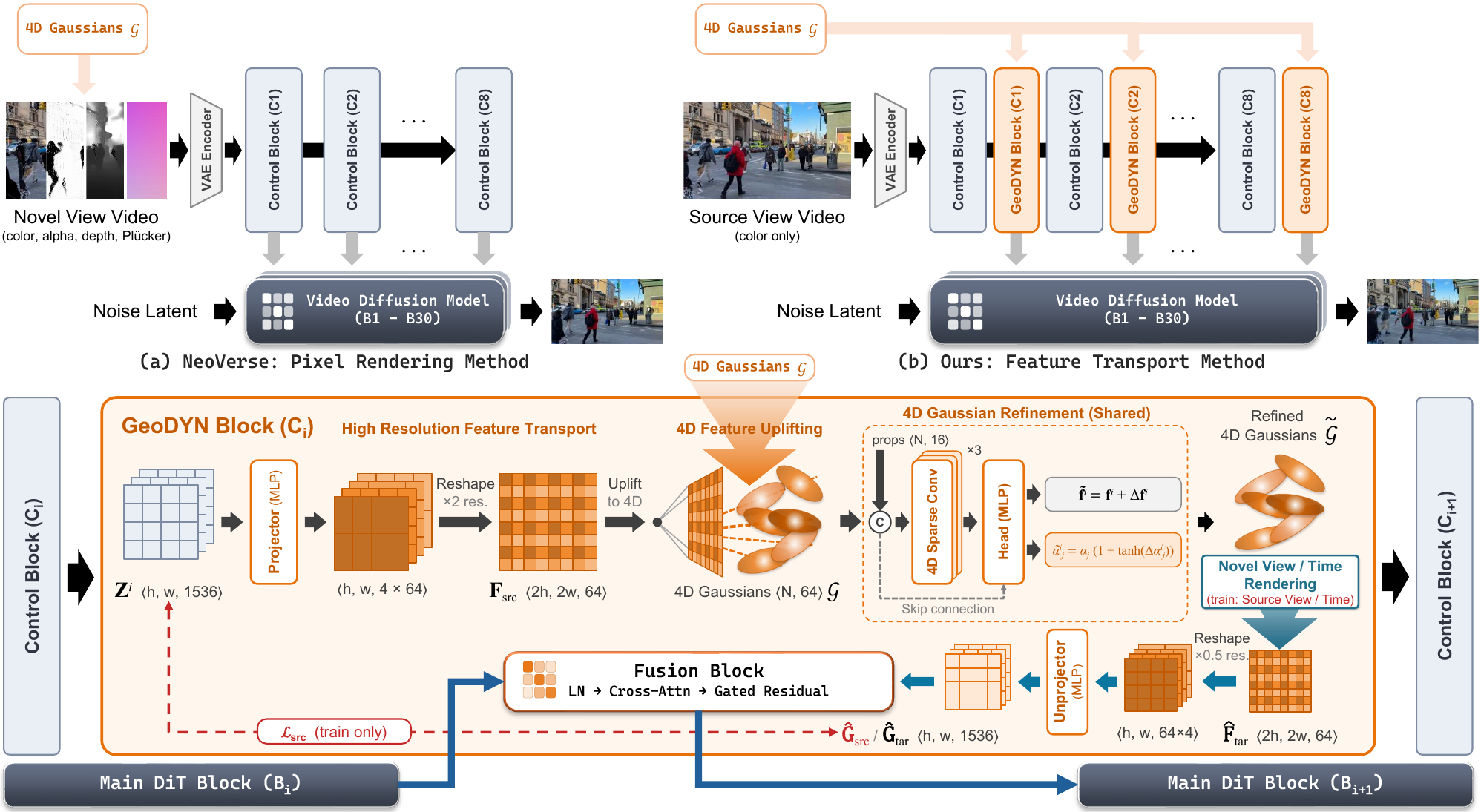}
    \vspace{-6mm}
    \caption{\textbf{Overview of GeoDYN.}
    \textbf{(a) Pixel rendering (NeoVerse~\citep{yang2026neoverse}).} The 4D Gaussian prior is rendered into the target view and encoded as the condition, so the holes and artifacts of the rendered view propagate into generation.
    \textbf{(b) Feature transport (Ours).} GeoDYN instead transports source-video features through the 4D Gaussians and repeatedly injects them into the main DiT backbone.
    \textbf{Bottom: GeoDYN block.} $\mathbf{Z}^i$ from control block $\textsc{C}_i$ is projected to a high-resolution feature map and uplifted onto the 4D Gaussians $\mathcal{G}$, whose features and opacities are then refined. The refined Gaussians $\mathcal{G}'$ are rendered at the requested camera and time, mapped back to token space, and fused into the DiT backbone. During training, source-view rendering is additionally supervised by $\mathcal{L}_{\mathrm{src}}$ (\textcolor{lossred}{dashed red line}) to preserve the stage-wise control features. The \textcolor{novelblue}{blue path} in the GeoDYN block denotes the flow of the target-view and target-time tokens.}
    \label{fig:method}
    \vspace{-4mm}
\end{figure*}

\subsection{Preliminaries and Overview}
\label{sec:method_overview}
Given a monocular source video
$V_{\mathrm{src}}=\{I_t^{\mathrm{src}}\}_{t=1}^{T_c}$,
we synthesize a target video $\widehat V_{\mathrm{tar}}$ following a requested
camera--time trajectory
$\mathcal Q_{\mathrm{tar}}=\{(\pi_t,\tau_t)\}_{t=1}^{T_o}$,
where $\pi_t$ and $\tau_t$ specify the target camera and scene time.
We first obtain a 4D Gaussian representation
$\mathcal G=\{g_j\}_{j=1}^{N}$
from the source video with the feed-forward reconstruction model
WorldMirror~\citep{liu2026worldmirror,yang2026neoverse}, which serves as the geometry prior.

\newpara{From pixel rendering to feature transport.}
Pixel-rendering methods~\citep{yang2026neoverse,lin2026vista4d,yu2025trajectorycrafter,ren2025gen3c,kim2026c4g} render $\mathcal G$ at the target camera and time and encode the rendered RGB and geometric buffers as the condition of the diffusion model, typically through a ControlNet~\citep{jiang2025vace}, so the holes and artifacts of the rendered view enter the conditioning directly.
\textbf{GeoDYN} instead uses $\mathcal G$ as a geometric carrier for transporting features extracted from the source video.
The control branch consists of $L$ blocks $\{\cblock_i\}_{i=1}^{L}$ attached to the blocks $\{\bblock_j\}$ of the frozen DiT backbone, and $\mathbf Z^i\in\mathbb R^{T_z\times h\times w\times d}$ denotes the output feature map of the $i$-th control block $\cblock_i$.

\subsection{GeoDYN: Transporting Features, Not Pixels}
\label{sec:geodyn}

\newpara{Pipeline of a GeoDYN block.}
Each GeoDYN block (Fig.~\ref{fig:method}) projects $\mathbf Z^i$ to a higher-resolution feature map, uplifts it onto the 4D Gaussians, refines their features and opacities, renders them at the target camera and time with Gaussian-indexed correspondence cues, and maps the result back to the token grid.
The resulting target-aligned tokens are fused into backbone block $\bblock_{\kappa(i)}$ through gated cross-attention, where $\kappa(i)$ denotes the control-to-backbone mapping.

\newpara{High-resolution feature transport.}
One token covers a large image patch, so transporting one feature per token loses detail, and
uplifting high-dimensional DiT tokens into 4D Gaussians instead incurs substantial
memory and inference costs as the per-Gaussian feature dimension
grows~\citep{zhou2024feature3dgs,li2026langsplatv2}.
We therefore keep the per-Gaussian feature dimension small and transport features at
a higher spatial resolution.
Given source video tokens $\mathbf Z^i$ from the stage-$i$ control block, a
projector $\phi_i$ predicts $r^2$ feature vectors per token, which are spatially
rearranged as
\begin{equation}
    \mathbf F_{\mathrm{src}}^i
    =
    \operatorname{Shuffle}_{r}
    \bigl(\phi_i(\mathbf Z^i)\bigr)
    \in
    \mathbb R^{T_z\times rh\times rw\times c}.
    \label{eq:highres_projection}
\end{equation}
Both uplifting and rendering use this higher resolution.

\newpara{Uplifting control features to 4D Gaussians.}
For each source timestamp $\tau$, let
$\mathcal G_{\tau}=\{g_j^{\tau}\}_{j=1}^{N_\tau}$
denote the active 3D Gaussian slice of the 4D representation $\mathcal G$.
Let $\mathbf F_{\mathrm{src}}^i(\tau,p)\in\mathbb R^c$ denote the
high-resolution feature at source pixel $p$.
We uplift the 2D features to each Gaussian by a rendering-weighted average:
\begin{equation}
    \mathbf f_{j}^{i,\tau}
    =
    \frac{
        \sum_{p}
        W_{pj}^{\mathrm{src},\tau}
        \mathbf F_{\mathrm{src}}^i(\tau,p)
    }{
        \sum_{p} W_{pj}^{\mathrm{src},\tau}
    },
    \quad
    g_j^\tau\in\mathcal G_\tau,
    \label{eq:feature_uplift}
\end{equation}
where $W_{pj}^{\mathrm{src},\tau}$ is the alpha-compositing contribution of
Gaussian $g_j^\tau$ to source pixel $p$, including its projected footprint, opacity, and front-to-back transmittance.
Gaussians with zero accumulated weight are assigned zero features.
Because uplifting is fully feed-forward and needs no per-scene optimization, it can be applied to evolving control features throughout denoising.
Features are uplifted from one source view per latent frame, and a target time $\tau_t$ between two views is rendered by interpolation.
GeoDYN (14B) uses \emph{target} view selection, which moves each view toward the frames bracketing the requested times within the training view jitter.

\newpara{4D Gaussian refinement.}
Gaussian opacity is originally estimated for RGB reconstruction, whereas our transport path operates on learned features.
We therefore introduce a lightweight 4D Gaussian refinement network $\mathcal A_\theta$, based on 4D sparse convolutions~\citep{choy20194d}, that jointly adapts uplifted features and opacities:
\begin{equation}
\begin{gathered}
    (\Delta\mathbf f^i,\Delta\boldsymbol\alpha^i)
    =
    \mathcal A_\theta(\mathbf f^i,\mathcal G), \\
    \widetilde{\mathbf f}^{i}
    =
    \mathbf f^i+\Delta\mathbf f^i,
    \quad
    \widetilde{\alpha}_{j}^{i}
    =
    \alpha_j\left(1+\tanh(\Delta\alpha_j^i)\right).
\end{gathered}
\label{eq:gaussian_refinement}
\end{equation}
We denote the resulting feature-augmented representation by $\mathcal G'^i$; the architecture of $\mathcal A_\theta$ is given in Sec.~\ref{sec:supp_refinement}.

\newpara{Target rendering and source correspondence.}
At control block $i$, we render the refined 4D Gaussians $\mathcal G'^i$ at the target camera and time:
\begin{equation}
    \widehat{\mathbf F}_{\mathrm{tar}}^i
    =
    \widetilde{\mathbf W}^{\mathrm{tar}}_i
    \widetilde{\mathbf f}^{i},
    \label{eq:target_rendering}
\end{equation}
where $\widetilde{\mathbf W}^{\mathrm{tar}}_i$ denotes alpha-compositing weights
from the refined opacities.
Target pixels that the Gaussians barely cover receive near-zero transported features and are left to the backbone through weak fusion (Sec.~\ref{sec:ablation}), so surfaces that no source frame observes are synthesized by the diffusion prior rather than transported.
To trace each target feature to the source video, we also render a soft source-correspondence map: each Gaussian stores the weighted-average normalized space--time coordinate of the source pixels it contributes to, and rendering these coordinates at the target gives $\mathbf Q_{\mathrm{tar},p}$, the source location of target pixel $p$ and its support.
With the normalized target depth $\widehat D_p$, the binary coverage mask $m_p$, and the six-dimensional target Pl\"ucker ray $\boldsymbol\rho_p$, it forms the geometric cues
$\mathbf D_{\mathrm{tar},p}
=[\widehat D_p;m_p;\boldsymbol\rho_p;\mathbf Q_{\mathrm{tar},p}]$.
We concatenate $\mathbf D_{\mathrm{tar}}$ with the rendered feature
$\widehat{\mathbf F}_{\mathrm{tar}}^i$ on the high-resolution grid, spatially
unshuffle the result, and map it with $\psi_i$ to the diffusion
dimension $d$ to obtain the target-aligned geometry feature
$\widehat{\mathbf G}_{\mathrm{tar}}^i$:
\begin{equation}
    \widehat{\mathbf G}_{\mathrm{tar}}^i
    =
    \psi_i\!\left(
        \operatorname{Unshuffle}_{r}
        [\widehat{\mathbf F}_{\mathrm{tar}}^i
        \Vert
        \mathbf D_{\mathrm{tar}}]
    \right).
    \label{eq:target_unprojection}
\end{equation}

\newpara{Adaptive feature fusion.}
We integrate the target-aligned geometry feature $\widehat{\mathbf G}_{\mathrm{tar}}^i$ into the feature $\mathbf H^{\kappa(i)}$ of backbone block
$\bblock_{\kappa(i)}$ with an adaptive fusion module as in GeoNVS~\citep{kang2026geonvs}.
We first obtain a geometry-attended feature by cross-attending from the backbone feature to the transported geometry feature:
\begin{equation}
    \mathbf A_i
    =
    \operatorname{CrossAttn}_i
    \left(
        \operatorname{LN}(\mathbf H^{\kappa(i)}),
        \operatorname{LN}(\widehat{\mathbf G}_{\mathrm{tar}}^i)
    \right).
\end{equation}
A gating MLP predicts fusion weight
$\boldsymbol\gamma_i\in[-1,1]$ from diffusion and geometry-attended features:
\begin{equation}
\begin{gathered}
    \widehat{\mathbf H}^{\kappa(i)}
    =
    \mathbf H^{\kappa(i)}
    +
    \boldsymbol\gamma_i \odot \mathbf A_i,
    \\
    \boldsymbol\gamma_i
    =
    \tanh\!\left(
        \operatorname{MLP}_i
        [\mathbf H^{\kappa(i)} \Vert \mathbf A_i]
    \right).
\end{gathered}
\label{eq:feature_fusion}
\end{equation}
The gate thus sets, for each token, how strongly the transported geometry enters the backbone.

\subsection{Training Objective}
\label{sec:training_objective}
To preserve the stage-wise control representation $\mathbf Z^i$, we additionally render $\mathcal G'^i$ back to the source views and unproject it to $\widehat{\mathbf G}_{\mathrm{src}}^i$ through the same path as the target branch, and enforce
\begin{equation}
    \mathcal L_{\mathrm{src}}
    =
    \frac{1}{L P_{\mathrm{tok}}}
    \sum_{i,p}
    \bigl[
        1-
        \cos\bigl(
            \mathcal C(\widehat{\mathbf G}_{\mathrm{src}}^i)_p,
            \operatorname{sg}[\mathcal C(\mathbf Z^i)_p]
        \bigr)
    \bigr],
    \label{eq:source_loss}
\end{equation}
where the sum runs over the $L$ GeoDYN blocks $i$ and the $P_{\mathrm{tok}}=T_z h w$ tokens $p$ of each feature map, $\mathcal C$ removes the token-wise mean, and $\operatorname{sg}$ denotes stop-gradient.
The total loss is $\mathcal L = \mathcal L_{\mathrm{FM}} + \lambda_{\mathrm{src}}\mathcal L_{\mathrm{src}}$, where $\mathcal L_{\mathrm{FM}}$ is the standard flow-matching objective~\citep{wan2025}.
The control branch, the per-block projection, unprojection, and fusion modules, and a shared Gaussian refinement network are trained; the reconstruction model, VAE, and backbone remain frozen.

\section{Experiments}
\label{sec:exp}

\newlength{\ctrlmonogap}\setlength{\ctrlmonogap}{5pt}
\newlength{\monocatgap}\setlength{\monocatgap}{0pt}
\newlength{\ablfiggap}\setlength{\ablfiggap}{11pt}
\begin{table*}[t]
{\centering
\scriptsize
\setlength{\tabcolsep}{2pt}
\caption{\textbf{Pixel rendering versus feature transport.}
WorldMirror~\citep{liu2026worldmirror} denotes the reconstruction prior alone, and Training Data is the approximate size of the training set. Camera errors are averaged over all 186 Cam$\times$Time and all 300 SpatialVID cases.}
\label{tab:controlled}
\vspace{-3mm}
\begin{tabularx}{\linewidth}{@{}lcYYYYYYY|YYYY@{}}
\toprule
& & \multicolumn{7}{c|}{Temporal Control (Cam$\times$Time Dataset~\citep{huang2025spacetimepilot})} & \multicolumn{4}{c}{Spatial Control (SpatialVID Dataset~\citep{wang2026spatialvid})} \\
\cmidrule(lr){3-9} \cmidrule(lr){10-13}

Method
& \makecell{Training\\Data}
& \makecell{PSNR\\$\Uparrow$}
& \makecell{SSIM\\$\Uparrow$}
& \makecell{LPIPS\\$\Downarrow$}
& \makecell{FID\\$\Downarrow$}
& \makecell{FVD\\$\Downarrow$}
& \makecell{Translation\\error $\Downarrow$}
& \makecell{Rotation\\error $\Downarrow$}
& \makecell{FID\\$\Downarrow$}
& \makecell{FVD\\$\Downarrow$}
& \makecell{Translation\\error $\Downarrow$}
& \makecell{Rotation\\error $\Downarrow$} \\

\midrule
\rowcolor{blue!15}\multicolumn{13}{l}{\textbf{Geometry Prior}} \\
WorldMirror~\citep{liu2026worldmirror} & -- & 12.87 & 0.463 & 0.613 & 128.96 & 860.37 & 6.17 & 7.45 & 34.03 & 456.54 & \trd{5.97} & 1.57 \\
\midrule
\rowcolor{blue!15}\multicolumn{13}{l}{\textbf{Pixel Rendering Method}} \\
NeoVerse~\citep{yang2026neoverse} (1.3B)$^{\dagger}$ & $\sim$150K & 16.15 & 0.565 & 0.529 & 100.63 & 715.91 & 6.50 & 6.19 & 42.20 & 484.64 & 6.04 & 2.38 \\
NeoVerse~\citep{yang2026neoverse} (14B) & $\sim$1.3M & \trd{17.35} & \trd{0.644} & \snd{0.345} & \snd{35.35} & \snd{349.52} & \snd{4.13} & \fst{3.19} & \snd{23.98} & \snd{361.05} & \fst{4.33} & \fst{0.84} \\
\midrule
\rowcolor{blue!15}\multicolumn{13}{l}{\textbf{Feature Transport Method}} \\
\rowcolor{gray!15}\textbf{GeoDYN (Ours, 1.3B)} & $\sim$150K & \snd{17.45} & \snd{0.683} & \trd{0.347} & \trd{52.42} & \trd{379.61} & \trd{5.22} & \trd{4.57} & \trd{28.27} & \trd{393.22} & \snd{5.54} & \trd{1.52} \\
\rowcolor{gray!15}\textbf{GeoDYN (Ours, 14B)} & $\sim$380K & \fst{18.91} & \fst{0.737} & \fst{0.227} & \fst{19.90} & \fst{253.86} & \fst{3.76} & \snd{3.35} & \fst{13.69} & \fst{336.30} & 6.18 & \snd{1.42} \\
\bottomrule
\end{tabularx}

{\scriptsize
$^{\dagger}$ NeoVerse (1.3B) is our re-implementation of NeoVerse on the 1.3B backbone.
}
\par}
\vspace{\ctrlmonogap}
{\captionsetup{position=top}\centering
\scriptsize
\setlength{\tabcolsep}{2pt}
\caption{\textbf{Spatial control on monocular videos.}
On DynPose~\citep{rockwell2025dynpose} and SpatialVID~\citep{wang2026spatialvid}, each source video is generated along a novel camera trajectory while the scene time follows that of the source video. GeoDYN uses the 14B backbone, as in Tab.~\ref{tab:category}. Time is the mean generation time per output frame, measured for all methods under the same conditions and at the same output resolution.}
\label{tab:mono}
\vspace{-2mm}

\begin{tabularx}{\linewidth}{@{}lYY|YYYY|YYYY@{}}
\toprule
& \multicolumn{2}{c|}{Efficiency}
& \multicolumn{4}{c|}{DynPose Dataset~\citep{rockwell2025dynpose}}
& \multicolumn{4}{c}{SpatialVID Dataset~\citep{wang2026spatialvid}} \\
\cmidrule(lr){2-3}
\cmidrule(lr){4-7}
\cmidrule(lr){8-11}

Method
& \makecell{Time per\\frame (s) $\Downarrow$}
& \makecell{Parameters\\(B) $\Downarrow$}
& \makecell{FID\\$\Downarrow$}
& \makecell{FVD\\$\Downarrow$}
& \makecell{Translation\\error $\Downarrow$}
& \makecell{Rotation\\error $\Downarrow$}
& \makecell{FID\\$\Downarrow$}
& \makecell{FVD\\$\Downarrow$}
& \makecell{Translation\\error $\Downarrow$}
& \makecell{Rotation\\error $\Downarrow$} \\

\midrule
\rowcolor{blue!15}\multicolumn{11}{l}{\textbf{Camera- and Time-Controlled Generation}} \\
ReCamMaster~\citep{bai2025recammaster}
& 3.586 & \fst{\textbf{1.49}}
& 46.001 & 626.087 & 16.06 & 11.15
& 36.916 & 584.276 & 19.37 & 5.26 \\

BulletTime~\citep{wang2026bullettime}
& 4.651 & 5.67
& 39.262 & 499.337 & 14.11 & 9.68
& 38.884 & 698.522 & 15.81 & 4.71 \\

SpaceTimePilot~\citep{huang2025spacetimepilot}
& 1.746 & \snd{2.00}
& 22.517 & 388.860 & 11.30 & 8.31
& \trd{19.375} & 382.947 & 6.80 & 3.70 \\

\midrule
\rowcolor{blue!15}\multicolumn{11}{l}{\textbf{Geometry Conditioned Generation}} \\
TrajectoryCrafter~\citep{yu2025trajectorycrafter}
& 3.546 & \trd{5.65}
& \trd{21.501} & 342.554 & 8.48 & 5.78
& 26.433 & 430.180 & \trd{5.21} & \trd{1.40} \\

GEN3C~\citep{ren2025gen3c}
& \trd{1.235} & 7.24
& 25.804 & 339.139 & 9.10 & 6.12
& 22.649 & \trd{350.642} & \snd{4.84} & \snd{1.01} \\

Vista4D~\citep{lin2026vista4d}
& 29.16 & 19.56
& \snd{13.155} & \snd{293.725} & \snd{7.72} & \fst{\textbf{4.93}}
& \snd{13.743} & \fst{\textbf{322.695}} & 5.35 & \snd{1.01} \\

NeoVerse~\citep{yang2026neoverse}
& \fst{\textbf{0.376}} & 17.65
& 22.450 & \trd{303.456} & \trd{7.73} & \trd{5.14}
& 23.977 & 361.054 & \fst{\textbf{4.33}} & \fst{\textbf{0.84}} \\

\rowcolor{gray!15}\textbf{GeoDYN (Ours)}
& \snd{0.411} & 18.54
& \fst{\textbf{11.672}} & \fst{\textbf{268.501}} & \fst{\textbf{7.57}} & \snd{5.01}
& \fst{\textbf{13.689}} & \snd{336.298} & 6.18 & 1.42 \\

\bottomrule
\end{tabularx}
\vspace{-2mm}
\par}
\vspace{\monocatgap}
{\centering
\scriptsize
\setlength{\tabcolsep}{2pt}
\caption{\textbf{Spatial and temporal control on Cam$\times$Time~\citep{huang2025spacetimepilot} and BlenderObj.} Each query specifies both a camera path and a scene time for every output frame, and the columns report the three types of temporal control and their average over all clips of each dataset. BlenderObj is our synthetic evaluation set (Sec.~\ref{sec:supp_blenderobj}), which varies the camera path as well as the temporal control; on BlenderObj, NeoVerse and GeoDYN build the WorldMirror~\cite{liu2026worldmirror} prior with the ground-truth intrinsics and depth of the source frames.}
\label{tab:category}

\begin{tabularx}{\linewidth}{@{}l|YYY|Y|YYY|Y|YYY|Y@{}}
\toprule
\multirow{2}{*}{Method}
& \multicolumn{4}{c|}{PSNR$\uparrow$}
& \multicolumn{4}{c|}{SSIM$\uparrow$}
& \multicolumn{4}{c}{LPIPS$\downarrow$} \\
\cmidrule(lr){2-5}\cmidrule(lr){6-9}\cmidrule(lr){10-13}
& Direction & Speed & Bullet time & Average
& Direction & Speed & Bullet time & Average
& Direction & Speed & Bullet time & Average \\
\midrule
\multicolumn{13}{l}{\textbf{Temporal Control (Cam$\times$Time Dataset~\citep{huang2025spacetimepilot})}} \\
\midrule
\rowcolor{blue!15}\multicolumn{13}{l}{\textbf{Camera- and Time-Controlled Generation}} \\
BulletTime~\citep{wang2026bullettime} & 17.08 & 17.01 & 16.33 & 16.69 & \trd{0.674} & 0.667 & \trd{0.666} & \trd{0.669} & 0.355 & 0.347 & 0.417 & 0.384 \\
SpaceTimePilot~\citep{huang2025spacetimepilot} & \fst{\textbf{19.79}} & \fst{\textbf{19.51}} & \fst{\textbf{20.49}} & \fst{\textbf{20.09}} & \snd{0.732} & \fst{\textbf{0.730}} & \fst{\textbf{0.748}} & \fst{\textbf{0.740}} & \snd{0.231} & \snd{0.235} & \fst{\textbf{0.218}} & \fst{\textbf{0.226}} \\
\midrule
\rowcolor{blue!15}\multicolumn{13}{l}{\textbf{Geometry Conditioned Generation}} \\
NeoVerse~\citep{yang2026neoverse} & \trd{17.77} & \trd{18.64} & \trd{16.64} & \trd{17.35} & 0.661 & \trd{0.688} & 0.618 & 0.644 & \trd{0.316} & \trd{0.252} & \trd{0.395} & \trd{0.345} \\
\rowcolor{gray!15}\textbf{GeoDYN (Ours)} & \snd{19.29} & \snd{19.02} & \snd{18.63} & \snd{18.91} & \fst{\textbf{0.761}} & \snd{0.721} & \snd{0.727} & \snd{0.737} & \fst{\textbf{0.210}} & \fst{\textbf{0.224}} & \snd{0.238} & \snd{0.227} \\

\midrule
\multicolumn{13}{l}{\textbf{Spatial $\cdot$ Temporal Control (BlenderObj Dataset)}} \\
\midrule
\rowcolor{blue!15}\multicolumn{13}{l}{\textbf{Camera- and Time-Controlled Generation}} \\
BulletTime~\citep{wang2026bullettime} & 15.75 & 15.26 & \snd{15.32} & \trd{15.45} & \trd{0.639} & \trd{0.620} & \snd{0.629} & \trd{0.631} & 0.558 & 0.559 & 0.598 & 0.578 \\
SpaceTimePilot~\citep{huang2025spacetimepilot} & \snd{15.92} & \trd{15.95} & \fst{\textbf{15.73}} & \fst{\textbf{15.83}} & \snd{0.645} & \snd{0.648} & \fst{\textbf{0.640}} & \snd{0.643} & \trd{0.550} & \trd{0.547} & \snd{0.564} & \trd{0.556} \\
\midrule
\rowcolor{blue!15}\multicolumn{13}{l}{\textbf{Geometry Conditioned Generation}} \\
NeoVerse~\citep{yang2026neoverse} & \trd{15.76} & \snd{16.04} & 13.81 & 14.83 & 0.578 & 0.587 & \trd{0.499} & 0.540 & \snd{0.487} & \snd{0.476} & \trd{0.578} & \snd{0.531} \\
\rowcolor{gray!15}\textbf{GeoDYN (Ours)} & \fst{\textbf{16.09}} & \fst{\textbf{16.47}} & \trd{15.19} & \snd{15.70} & \fst{\textbf{0.658}} & \fst{\textbf{0.663}} & \fst{\textbf{0.640}} & \fst{\textbf{0.650}} & \fst{\textbf{0.448}} & \fst{\textbf{0.419}} & \fst{\textbf{0.490}} & \fst{\textbf{0.464}} \\
\bottomrule
\end{tabularx}

\par}
\vspace{-2mm}
\end{table*}
\begin{table*}[t]
{\centering \scriptsize
\setlength{\tabcolsep}{2pt}
\renewcommand{\arraystretch}{0.98}
\caption{\textbf{Component ablation on Cam$\times$Time~\citep{huang2025spacetimepilot}.}
GeoDYN variants are trained for 8K steps on Cam$\times$Time only, so absolute values differ from Tab.~\ref{tab:controlled}; the NeoVerse row is the 15K-step model of Tab.~\ref{tab:controlled}. Camera errors are averaged over all 186 clips.}
\label{tab:ablation}
\vspace{-3mm}

\begin{tabularx}{\linewidth}{@{}l cccc YYYYY cc@{}}
\toprule
& \multicolumn{4}{c}{Model components}
& \multicolumn{5}{c}{Visual fidelity}
& \multicolumn{2}{c}{Camera control} \\
\cmidrule(lr){2-5}\cmidrule(lr){6-10}\cmidrule(lr){11-12}

Variants
& \makecell{Opacity\\refinement}
& \makecell{Feature\\refinement}
& \makecell{High\\resolution}
& \makecell{Indexed\\correspondence}
& PSNR$\uparrow$
& SSIM$\uparrow$
& LPIPS$\downarrow$
& FID$\downarrow$
& FVD$\downarrow$
& \makecell{Translation\\error $\downarrow$}
& \makecell{Rotation\\error $\downarrow$} \\

\midrule
\rowcolor{blue!15}\multicolumn{12}{l}{\textbf{Pixel Rendering Method}} \\
NeoVerse~\citep{yang2026neoverse} (1.3B, 15K steps)
& -- & -- & -- & --
& 16.15 & 0.565 & 0.529 & 100.6 & 715.9 & 6.50 & 6.19 \\

\midrule

\textbf{GeoDYN} Baseline (1.3B, 8K steps)
& \cmark & \cmark & \xmark & \xmark
& 16.66 & 0.634 & 0.430 & 72.4 & 544.7 & 6.19 & 6.47 \\

+ high-resolution feature transport
& \cmark & \cmark & \cmark & \xmark
& 16.46 & 0.646 & \textbf{0.387} & 54.6 & \textbf{444.0} & 5.82 & 5.59 \\

\rowcolor{gray!15}
+ Gaussian-indexed correspondence \textbf{(final)}
& \cmark & \cmark & \cmark & \cmark
& \textbf{16.76} & \textbf{0.663} & 0.389 & \textbf{53.8} & 467.3 & 5.56 & \textbf{4.93} \\

\midrule
\rowcolor{blue!15}
\multicolumn{12}{l}{\textbf{Ablations of Gaussian Refinement}} \\

Without opacity refinement
& \xmark & \cmark & \cmark & \cmark
& 16.75 & \textbf{0.663} & 0.390 & 54.0 & 467.4 & \textbf{5.44} & 5.24 \\

Without refinement
& \xmark & \xmark & \cmark & \cmark
& 16.63 & 0.657 & 0.400 & 58.8 & 501.8 & 5.70 & 5.34 \\

\bottomrule
\end{tabularx}
\vspace{-2mm}
\par}
\vspace{\ablfiggap}
{\noindent
\begin{minipage}[t]{0.3769\linewidth}
    \centering
    \includegraphics[width=\linewidth]{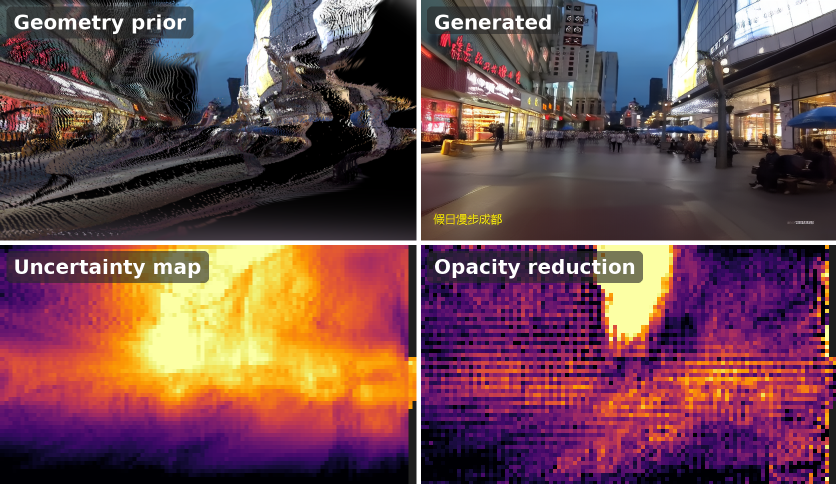}\\[2pt]
    {\footnotesize (a) Prior uncertainty and opacity reduction}
\end{minipage}\hfill
\begin{minipage}[t]{0.2996\linewidth}
    \centering
    \includegraphics[width=\linewidth]{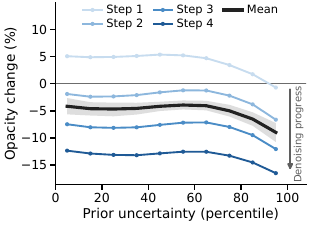}\\[2pt]
    {\footnotesize (b) Opacity change by prior uncertainty}
\end{minipage}\hfill
\begin{minipage}[t]{0.2938\linewidth}
    \centering
    \includegraphics[width=\linewidth]{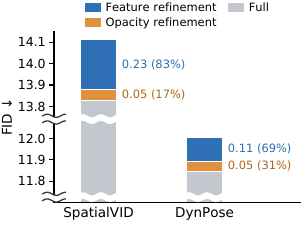}\\[2pt]
    {\footnotesize (c) FID improvement from refinement}
\end{minipage}
\vspace{-1mm}
\captionof{figure}{\textbf{Analysis of 4D Gaussian refinement in GeoDYN.}
\textbf{(a)}~For a SpatialVID clip, the geometry prior rendered at the target view, the generated frame, the uncertainty of the prior, and the opacity reduction by refinement at the last denoising step.
\textbf{(b)}~Opacity change by refinement, $\alpha'/\alpha-1$, of the prior Gaussians visible in the target views of 300 SpatialVID clips, against the within-clip uncertainty percentile of the prior, at each denoising step and on average; the band is the 95\% scene-level bootstrap interval of the average.
\textbf{(c)}~FID of the full model (gray) and its increase when opacity refinement (orange) and then feature refinement (blue) are removed at inference, on SpatialVID and DynPose; percentages give the share of each. All variants share the checkpoint and seed, and the y-axis is truncated.}
\label{fig:refinement_analysis}

\par}
\vspace{-4mm}
\end{table*}

\subsection{Experimental Setup}
\label{sec:exp_setup}

\newpara{Benchmarks.}
We evaluate two kinds of control on three existing benchmarks and a synthetic evaluation set we build.
SpatialVID~\citep{wang2026spatialvid} and DynPose~\citep{rockwell2025dynpose} are monocular benchmarks for \emph{spatial control}: each source video is generated along a novel camera trajectory, while the scene time follows the source video.
Cam$\times$Time~\citep{huang2025spacetimepilot} provides ground-truth target videos for queries that specify both a camera path and a scene time for every output frame, but its queries vary only the temporal control (direction changes, bullet time, and motion speed) and do not cover diverse camera control.
To measure \emph{spatial and temporal control} together, we therefore render BlenderObj with BlenderProc~\citep{Denninger2023}; its queries vary both the camera path and the scene time with the same three types of temporal control and have ground-truth target videos (Sec.~\ref{sec:supp_blenderobj}).
All methods are evaluated at 81 frames and $480\times832$ with their default settings.

\newpara{Metrics.}
We report PSNR, SSIM, and LPIPS against the ground-truth target videos of Cam$\times$Time and BlenderObj, and FID and FVD on SpatialVID and DynPose, which have no ground-truth target views.
To measure camera controllability, we estimate the generated camera trajectory with ViPE~\citep{huang2025vipe} using Depth Anything 3~\citep{lin2025depthanything3} depth, align it to the target trajectory using Sim(3)
Umeyama alignment, and report the translation and rotation errors (Sec.~\ref{sec:supp_mono_eval}).

\newpara{Compared methods.}
As summarized in Tab.~\ref{tab:baselines}, we compare camera- and time-controlled generation~\citep{wang2026bullettime,huang2025spacetimepilot,bai2025recammaster} and geometry-conditioned generation~\citep{yang2026neoverse,ren2025gen3c,lin2026vista4d,yu2025trajectorycrafter}, including NeoVerse as the closest pixel-rendering baseline. All baselines in Tabs.~\ref{tab:mono} and~\ref{tab:category} use officially released checkpoints.

\newpara{Implementation.}
GeoDYN uses WorldMirror~\citep{liu2026worldmirror} as the 4D Gaussian prior estimator, a frozen Wan2.1 backbone~\citep{wan2025} with $L=8$ control blocks, and $\lambda_{\mathrm{src}}=0.03$, and it transports features at $r=2$ (1.3B) and $r=4$ (14B) times the token resolution.
GeoDYN (1.3B) and GeoDYN (14B) are trained for 32K and 39K steps on six and five datasets~\citep{grauman2024ego,ling2024dl3dv,wang2026spatialvid,huang2025spacetimepilot,jin2025stereo4d,Denninger2023,bai2025recammaster}, respectively, all disjoint from the evaluation data. GeoDYN (14B) and NeoVerse (14B) sample with four steps distilled with LightX2V~\citep{lightx2v2025}.
Training and inference details are given in Sec.~\ref{sec:supp_training}.

\newpara{Comparison at two scales.}
The only released NeoVerse model, NeoVerse (14B), was trained on about 3.4 times as much data as GeoDYN (14B) (Tab.~\ref{tab:controlled}).
For a matched comparison of pixel rendering and feature transport, we therefore re-implement NeoVerse on the same frozen Wan2.1-1.3B backbone and WorldMirror prior as GeoDYN and train NeoVerse (1.3B) and GeoDYN (1.3B) on the same training datasets for 15K steps; training NeoVerse (1.3B) for 5K more steps does not close its gap to GeoDYN (1.3B) (Sec.~\ref{app:reimpl}). The 14B comparison then tests whether the gains persist at a larger scale.
Tab.~\ref{tab:controlled} uses these 15K-step models, and Fig.~\ref{fig:coverage} uses the final 32K-step GeoDYN (1.3B).

\subsection{Pixel Rendering versus Feature Transport}
\label{sec:exp_controlled}

Tab.~\ref{tab:controlled} compares the two ways of delivering the geometry prior, with WorldMirror as the reconstruction reference.

\newpara{Matched 1.3B comparison.}
GeoDYN (1.3B) outperforms NeoVerse (1.3B) in reconstruction fidelity on Cam$\times$Time and in FID, FVD, and camera control on both benchmarks, reducing LPIPS by 34\% and FID by 48\% on Cam$\times$Time, at a 39\% higher cost per denoising step (Sec.~\ref{sec:supp_cost}).

\newpara{Robustness in weak-prior regions.}
We split target pixels at an accumulated prior alpha of 0.1 into \emph{weak-prior} and \emph{strong-prior regions} (Fig.~\ref{fig:coverage}).
Shrinking the backbone hurts pixel rendering mostly where the prior is weak: NeoVerse (1.3B) falls 2.6\,dB below NeoVerse (14B) in weak-prior regions but only 1.0\,dB in strong-prior regions, and even 3.0\,dB below BulletTime, which uses no geometry prior (Sec.~\ref{app:coverage}).
Feature transport removes this loss: GeoDYN (1.3B) improves on NeoVerse (1.3B) by 2.7\,dB in weak-prior and 1.2\,dB in strong-prior regions; Sec.~\ref{sec:ablation} analyzes why.
The gain holds across scene motion and prior quality (Secs.~\ref{sec:supp_motion} and~\ref{sec:supp_coverage_error}).

\newpara{Comparison with a larger backbone.}
Despite a backbone ten times smaller and less training data, GeoDYN (1.3B) matches NeoVerse (14B) in target-view reconstruction, although the larger model retains an advantage in distributional quality and camera control.
With the same 14B backbone, GeoDYN (14B) surpasses NeoVerse (14B) in reconstruction and distributional quality, whereas NeoVerse (14B) keeps an advantage in camera control on SpatialVID and in rotation on Cam$\times$Time.
Feature transport thus recovers much of the gain of backbone and data scaling.

\subsection{Comparison with Existing Methods}
\label{sec:exp_sota}

Tabs.~\ref{tab:mono} and~\ref{tab:category} compare GeoDYN with the methods in Tab.~\ref{tab:baselines}.

\newpara{Spatial control.}
Among camera- and time-controlled methods, the strongest is SpaceTimePilot; GeoDYN surpasses it in
perceptual fidelity and camera control on both benchmarks.
GeoDYN achieves the best FID of all methods on both datasets. Among geometry-conditioned methods, it improves on NeoVerse (14B) in FID and FVD at a similar generation time per frame, measured at the same resolution, and surpasses Vista4D, the strongest baseline in fidelity, in FID on both datasets while generating a frame about 70 times faster.
In camera control, it is among the most accurate methods on DynPose but trails the other geometry-conditioned methods on SpatialVID (Tab.~\ref{tab:mono}).

\newpara{Spatial and temporal control.}
On both Cam$\times$Time and BlenderObj, GeoDYN outperforms NeoVerse (14B) in PSNR, SSIM, and LPIPS in every category, with the largest margin for bullet time, and it outperforms BulletTime in all but bullet-time PSNR on BlenderObj.
On Cam$\times$Time, whose queries keep the source camera path, SpaceTimePilot achieves the best average, ahead of GeoDYN in PSNR and on par in SSIM and LPIPS; on BlenderObj, where the camera path also changes, it falls below GeoDYN in SSIM and LPIPS, though not in PSNR.
Both methods are trained on Cam$\times$Time, whose training and test paths are generated in the same way~\citep{huang2025spacetimepilot}.
On new camera paths for the same scenes, SpaceTimePilot follows the requested camera less accurately than GeoDYN, unlike on the official paths (Sec.~\ref{sec:supp_newpaths}).
Fig.~\ref{fig:vdpm_qual} shows examples in which NeoVerse (14B) adds artifacts to regions that the source video observes and GeoDYN does not.
Synchronized video comparisons are on the \href{https://minjunkang.github.io/GeoDYN/}{project page}.

\subsection{Ablation Study}
\label{sec:ablation}
\newcommand{\vdpmcaption}{%
\caption{\textbf{Qualitative comparison of spatial and temporal control.}
Both use 14B backbones; red boxes mark NeoVerse artifacts.}%
\label{fig:vdpm_qual}}
\newif\ifvdpmwide
\vdpmwidetrue
\ifvdpmwide
\begin{figure*}[t]
\centering
\includegraphics[width=\linewidth,trim=0 47.9584 0 0,clip]{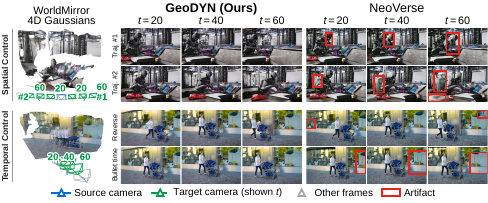}\\[-1pt]
\includegraphics[width=\linewidth,trim=0 0 0 52.3,clip]{figure/fig_vdpm_qual.pdf}
\vspace{-6mm}
\vdpmcaption
\vspace{-6mm}
\end{figure*}
\else
\begin{figure}[t]
\centering
\includegraphics[width=\linewidth]{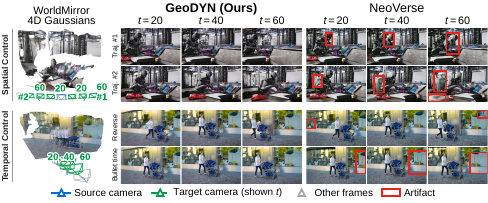}
\vspace{-4mm}
\vdpmcaption
\vspace{-4mm}
\end{figure}
\fi

\newpara{Component ablation.}
Tab.~\ref{tab:ablation} evaluates the components of Sec.~\ref{sec:geodyn} on Cam$\times$Time.
The base feature-transport model already improves most metrics over the
backbone-matched pixel-rendering baseline.
High-resolution transport mainly improves perceptual fidelity, while
Gaussian-indexed correspondence further benefits reconstruction and camera control, at a small cost in FVD.
Removing refinement degrades LPIPS, FID, and FVD, showing the value of adapting the Gaussians to the uplifted control features, whereas removing only the learned opacity has a smaller effect.

\newpara{Role of 4D Gaussian refinement.}
Fig.~\ref{fig:refinement_analysis} analyzes the refinement of GeoDYN (14B).
Opacity refinement suppresses low-confidence parts of the prior, such as the sky, more strongly than confident ones, and this suppression grows with each denoising step (a, b).
Feature refinement, which updates the features of every Gaussian, accounts for most of the FID improvement from refinement (c), consistent with the smaller effect of removing the learned opacity in Tab.~\ref{tab:ablation}.

\begin{figure}[t]
\centering
\includegraphics[width=\linewidth]{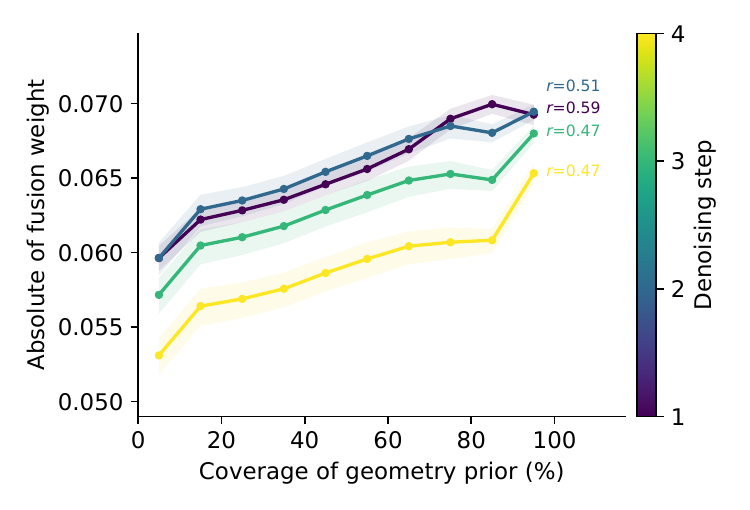}
\vspace{-8mm}
\caption{\textbf{Where GeoDYN draws on the geometry prior.} Mean fusion weight $\mathbb E[|\boldsymbol\gamma_i|]$ of GeoDYN (14B) against prior coverage on SpatialVID per denoising step, with 95\% bootstrap bands.}
\label{fig:fusion_weight}
\vspace{-5mm}
\end{figure}

\newpara{Why is GeoDYN robust in weak-prior regions?}
Target pixels that the prior barely covers receive near-zero transported features (Eq.~\eqref{eq:target_rendering}), and the adaptive fusion of Eq.~\eqref{eq:feature_fusion} lets GeoDYN set, for each token, how strongly the transported features enter the backbone.
At every denoising step, the fusion weight of GeoDYN (14B) grows with prior coverage (Fig.~\ref{fig:fusion_weight}), so GeoDYN draws more on the prior where it covers the target and leaves weak-prior regions more to the backbone.
Unlike in pixel rendering, weak-prior regions never receive the encoded holes and colors of a rendered view, consistent with the robustness of GeoDYN in these regions (Fig.~\ref{fig:coverage}).
The fusion weight follows the coverage of the prior rather than its correctness, however: when we corrupt the depth prior on BlenderObj without changing its coverage, the output of GeoDYN (14B) follows the corruption while its fusion weight changes by less than 2\%, so this robustness concerns missing rather than wrong geometry.
With the backbone, prior, and training datasets shared at 1.3B, GeoDYN loses less fidelity than pixel rendering under a global distortion that exaggerates the depth relief, although its output follows the corruption equally (Sec.~\ref{sec:supp_wrong_geometry}).
Better geometry still helps: replacing the estimated depth with the ground truth improves the fidelity of GeoDYN (14B) on BlenderObj.

\section{Conclusion}
\label{sec:conclusion}
We presented \textbf{GeoDYN}, which replaces pixel-rendered geometry conditioning with repeated feature transport through a 4D Gaussian prior for
dynamic novel view synthesis.
This reduces color bleeding in weak-prior regions and visible ghosting in occluded regions (Fig.~\ref{fig:teaser}).
In a matched 1.3B comparison, GeoDYN outperforms pixel rendering, most of all where the prior is incomplete, and matches the target-view reconstruction of a 14B pixel-rendering model; with a 14B backbone, it surpasses that model in target-view reconstruction.
Improving \emph{how} geometry is delivered to video diffusion can thus matter as much as scaling the backbone.

\newpara{Limitations.}
The 4D Gaussians determine where transported features are placed, but the features themselves depend on viewpoint and context and can mix surfaces at occlusion boundaries.
Surfaces that no source frame observes are synthesized by the diffusion prior rather than transported, and GeoDYN still inherits errors where the prior is confident but wrong, since its fusion follows the coverage of the prior rather than its correctness (Sec.~\ref{sec:ablation}); feeding the confidence of the prior into the fusion is a natural next step.
While GeoDYN is among the most accurate methods in camera control on DynPose, on SpatialVID its camera accuracy stays close to that of the reconstruction prior (Tabs.~\ref{tab:controlled} and~\ref{tab:mono}).
Advances in 4D reconstruction and in feature transport therefore remain complementary directions for controllable dynamic generation, as ground-truth depth already improves the fidelity of GeoDYN on BlenderObj (Sec.~\ref{sec:ablation}).

\par
{
    \small
    \bibliographystyle{ieeenat_fullname}
    \bibliography{main}
}

\clearpage

\setcounter{section}{0}
\renewcommand{\thesection}{\Alph{section}}
\renewcommand{\theHsection}{supp.\Alph{section}}
\setcounter{table}{0}
\renewcommand{\thetable}{S\arabic{table}}
\renewcommand{\theHtable}{supp.\arabic{table}}
\setcounter{figure}{0}
\renewcommand{\thefigure}{S\arabic{figure}}
\renewcommand{\theHfigure}{supp.\arabic{figure}}
\setcounter{equation}{0}
\renewcommand{\theequation}{S\arabic{equation}}
\renewcommand{\theHequation}{supp.\arabic{equation}}

\newcommand{\ovsec}[2]{\item \textbf{Section~\ref{#1}.\ #2}}
\newcommand{\ovsub}[2]{\item Section~\ref{#1}.\ #2}
\twocolumn[{%
\centering
\Large
\textbf{\thetitle}\\
\vspace{0.5em}Supplementary Material \\
\vspace{1.0em}
\raggedright\normalsize
{\large\bf Overview\par}
\vspace{4pt}
\small
\begin{minipage}[t]{0.52\textwidth}\raggedright
\begin{itemize}
\ovsec{app:coverage}{Weak- and Strong-Prior Region Analysis}
\ovsec{sec:supp_results}{Additional Results}
\begin{itemize}[leftmargin=1.5em]
\ovsub{app:category}{Results by Control Category}
\ovsub{sec:supp_vbench}{VBench Scores}
\end{itemize}
\ovsec{sec:supp_additional}{Additional Analyses}
\begin{itemize}[leftmargin=1.5em]
\ovsub{sec:supp_cost}{Computational Cost}
\ovsub{sec:supp_opacity}{Opacity Refinement under Prior Uncertainty}
\ovsub{sec:supp_temporal}{Temporal Components}
\ovsub{sec:supp_newpaths}{New Camera Paths on Cam$\times$Time}
\ovsub{sec:supp_motion}{Gains across Scene Motion}
\ovsub{sec:supp_coverage_error}{Prior Coverage, Error, and Camera Accuracy}
\ovsub{sec:supp_gaussview}{Gaussian View Selection for Uplifting}
\ovsub{sec:supp_videos}{Video Results}
\end{itemize}
\ovsec{app:reimpl}{Re-implementation of the Matched Baseline}
\ovsec{sec:supp_analysis}{Ablation and Analysis Details}
\begin{itemize}[leftmargin=1.5em]
\ovsub{sec:supp_ablation_settings}{Component Ablation}
\ovsub{sec:supp_refinement_probe}{Refinement Analysis}
\ovsub{sec:supp_fusion_probe}{Fusion Analysis}
\ovsub{sec:supp_wrong_geometry}{Fusion under Wrong Geometry}
\end{itemize}
\ovsec{app:qualitative}{Additional Qualitative Results}
\end{itemize}
\end{minipage}\hfill\begin{minipage}[t]{\columnwidth}\raggedright
\begin{itemize}
\ovsec{sec:supp_method}{Architecture and Implementation Details}
\begin{itemize}[leftmargin=1.5em]
\ovsub{sec:supp_refinement}{4D Gaussian Refinement}
\ovsub{sec:supp_routing}{Control Routing, Projectors, and Fusion}
\ovsub{sec:supp_transport}{4D Slicing and Feature Transport}
\ovsub{sec:supp_source_corr}{Source Correspondence}
\ovsub{sec:supp_alignment}{Camera Conventions and Descriptors}
\ovsub{sec:supp_objective}{Source Objective}
\end{itemize}
\ovsec{sec:supp_training}{Training, Inference, and Parameters}
\begin{itemize}[leftmargin=1.5em]
\ovsub{sec:supp_data}{Data and Training Stages}
\ovsub{sec:supp_checkpoints}{Models Used for Each Result}
\ovsub{sec:supp_inference}{Inference}
\ovsub{sec:supp_baseline_eval}{Baseline Evaluation}
\ovsub{sec:supp_efficiency}{Parameters}
\end{itemize}
\ovsec{sec:supp_benchmarks}{Benchmark and Evaluation Details}
\begin{itemize}[leftmargin=1.5em]
\ovsub{sec:supp_benchmark_sets}{Benchmarks}
\ovsub{sec:supp_blenderobj}{BlenderObj Benchmark}
\ovsub{sec:supp_queries}{Camera and Time Queries}
\ovsub{sec:supp_metrics}{Metrics}
\ovsub{sec:supp_mono_eval}{Camera Evaluation}
\end{itemize}
\ovsec{sec:supp_geonvs}{Differences from GeoNVS}
\ovsec{sec:supp_copy}{What the Backbone Can Copy}
\end{itemize}
\end{minipage}\par
\vspace{10pt}
}]

\section{Weak- and Strong-Prior Region Analysis}
\label{app:coverage}

\newpara{Weak- and strong-prior regions.}
Coverage is defined by the Gaussian prior~\citep{kerbl20233d} that
WorldMirror~\citep{liu2026worldmirror} reconstructs from the source video. We render the accumulated
alpha of this base prior at each target view on the $480\times832$ evaluation plane. Pixels with an
alpha below $\eta=0.1$ form \emph{weak-prior regions}, and all other pixels form \emph{strong-prior
regions}. NeoVerse (1.3B) shares this base prior, and the same mask is applied to every method,
including NeoVerse (14B), which builds its own prior. All methods receive the same target camera,
target time, and caption; on Cam$\times$Time, the requested camera path is the source path, so only
the scene time changes. The ground-truth target RGB is used only for evaluation. No method sees it
during generation, and no output is color-corrected or aligned to it.

\newpara{Related terms.}
\emph{Prior coverage} is this accumulated alpha as a continuous quantity
(Fig.~\ref{fig:fusion_weight}), and \emph{weak-prior} and \emph{strong-prior tokens} use a threshold
of 0.125 on the token grid (Sec.~\ref{sec:supp_fusion_probe}). The binary coverage mask $m_p$ given to
the model is a separate input that thresholds the alpha at 0.05 at the transport resolution
(Sec.~\ref{sec:supp_alignment}). The analyses of Secs.~\ref{sec:supp_refinement_probe}
and~\ref{sec:supp_wrong_geometry} keep tokens whose coverage exceeds 0.5.

\newpara{Masked PSNR.}
For each clip and region, we average the squared error over the selected pixels, frames, and RGB
channels, convert it to PSNR, and average these clip values over the 186 Cam$\times$Time clips.

\newpara{Models.}
Fig.~\ref{fig:coverage} compares the released NeoVerse~\citep{yang2026neoverse} (14B), the final
GeoDYN (1.3B), and GeoDYN (14B). Table~\ref{tab:supp_region_psnr} uses the matched 15K-step
GeoDYN (1.3B) instead of the final one and adds NeoVerse (1.3B) and the released BulletTime
(Sec.~\ref{sec:supp_checkpoints}), which uses no geometry prior and serves as a reference. In
weak-prior regions, pixel rendering at 1.3B is worse than no prior at all: NeoVerse (1.3B) falls
3.0\,dB below BulletTime (13.49 versus 16.48\,dB), whereas GeoDYN (1.3B) and NeoVerse (14B) stay at
its level (16.20 and 16.14\,dB; the 95\% interval of GeoDYN (1.3B) minus BulletTime is
\ci{$[-1.00,0.42]$\,dB}). In strong-prior regions, GeoDYN (1.3B) exceeds BulletTime, and GeoDYN (14B)
is the highest in both regions.
\begin{table}[t]\centering\small
\caption{\textbf{PSNR in weak- and strong-prior regions on Cam$\times$Time.} Values are in dB, and NeoVerse (1.3B) and GeoDYN (1.3B) are the matched 15K-step models of Tab.~\ref{tab:controlled}.}
\label{tab:supp_region_psnr}
\vspace{-3mm}
\begin{tabular}{@{}lcc@{}}\toprule
Model & Weak-prior & Strong-prior\\\midrule
BulletTime~\citep{wang2026bullettime} & 16.48 & 16.86\\
NeoVerse~\citep{yang2026neoverse} (14B) & 16.14 & 17.83\\ %
NeoVerse~\citep{yang2026neoverse} (1.3B) & 13.49 & 16.80\\
GeoDYN (1.3B, 15K) & 16.20 & 18.01\\
GeoDYN (14B) & 17.69 & 19.46\\\bottomrule
\end{tabular}
\end{table}

\newpara{Uncertainty.}
Confidence intervals are paired 95\% intervals from a scene-level bootstrap with 20,000 replicates,
which resamples the 31 scenes with all of their queries. Against NeoVerse (1.3B), GeoDYN (1.3B)
improves the weak-prior PSNR by 2.7\,dB \ci{$[1.90,3.48]$}, on 151 of 186 clips, and this gain exceeds
the strong-prior gain by 1.5\,dB \ci{$[0.74,2.24]$}. Despite its smaller backbone, GeoDYN (1.3B) is
on par with NeoVerse (14B), with differences of $+0.06$\,dB \ci{$[-0.61,0.66]$} in weak-prior regions and
$+0.18$\,dB \ci{$[-0.13,0.48]$} in strong-prior regions. GeoDYN (14B) improves on NeoVerse (14B) by
1.55\,dB \ci{$[0.82,2.22]$} in weak-prior regions, on 134 of 186 clips, and by 1.63\,dB
\ci{$[1.15,2.15]$} in strong-prior regions.

\newpara{Coverage bins.}
For Fig.~\ref{fig:coverage}b, the clips are sorted by their fraction of weak-prior pixels and split
into four bins of equal size (Table~\ref{tab:supp_coverage_bins}), and each point is the mean
weak-prior PSNR of a bin. PSNR drops for all three models as this fraction grows. GeoDYN (14B) is the
highest in the first three bins, and in the last bin, where 18.1--65.4\% of the target pixels are
weak-prior, all three reach about 15\,dB.

\section{Additional Results}
\label{sec:supp_results}
\subsection{Results by Control Category}
\label{app:category}
Tab.~\ref{tab:category} groups the queries by the type of temporal control: direction (backward
and zigzag), bullet time (frozen scene time), and motion speed (slow motion). The three categories
hold 62, 93, and 31 clips on Cam$\times$Time (Sec.~\ref{sec:supp_queries}) and 200, 300, and 100
cases on BlenderObj, where bullet time freezes $\tau$ at 10, 40, or 70
(Sec.~\ref{sec:supp_blenderobj}). The Average columns weight the categories by these counts and are
thus the means over all 186 Cam$\times$Time clips and all 600 BlenderObj cases. On Cam$\times$Time,
they equal the overall values of NeoVerse (14B) and GeoDYN (14B) in Tab.~\ref{tab:controlled}.

\subsection{VBench Scores}
\label{sec:supp_vbench}
\begin{table*}[t]
\centering
\scriptsize
\setlength{\tabcolsep}{2pt}
\caption{\textbf{VBench scores on the monocular benchmarks.} The table reports five VBench~1.0~\citep{huang2024vbench} dimensions for the methods of Tab.~\ref{tab:mono}, and higher is better for all of them. GeoDYN uses the 14B backbone, and Sec.~\ref{sec:supp_metrics} describes the five dimensions.}
\label{tab:supp_vbench}
\vspace{-3mm}
\begin{tabularx}{\linewidth}{@{}lYYYYY|YYYYY@{}}
\toprule
& \multicolumn{5}{c|}{DynPose Dataset~\citep{rockwell2025dynpose}}
& \multicolumn{5}{c}{SpatialVID Dataset~\citep{wang2026spatialvid}} \\
\cmidrule(lr){2-6}\cmidrule(lr){7-11}

Method
& \makecell{Subject\\consistency\\$\Uparrow$}
& \makecell{Background\\consistency\\$\Uparrow$}
& \makecell{Aesthetic\\quality $\Uparrow$}
& \makecell{Imaging\\quality $\Uparrow$}
& \makecell{Temporal\\flickering $\Uparrow$}
& \makecell{Subject\\consistency\\$\Uparrow$}
& \makecell{Background\\consistency\\$\Uparrow$}
& \makecell{Aesthetic\\quality $\Uparrow$}
& \makecell{Imaging\\quality $\Uparrow$}
& \makecell{Temporal\\flickering $\Uparrow$} \\

\midrule
\rowcolor{blue!15}\multicolumn{11}{l}{\textbf{Camera- and Time-Controlled Generation}} \\
ReCamMaster~\citep{bai2025recammaster}
& 0.830 & 0.872 & \trd{0.448} & 0.550 & \fst{\textbf{0.948}}
& \snd{0.885} & 0.890 & \snd{0.500} & 0.632 & \snd{0.948} \\

BulletTime~\citep{wang2026bullettime}
& \snd{0.841} & 0.896 & 0.440 & 0.532 & \snd{0.944}
& \fst{\textbf{0.892}} & 0.903 & 0.484 & 0.582 & \fst{\textbf{0.954}} \\

SpaceTimePilot~\citep{huang2025spacetimepilot}
& 0.837 & 0.881 & \fst{\textbf{0.461}} & 0.577 & 0.933
& \trd{0.868} & 0.892 & \fst{\textbf{0.501}} & 0.651 & 0.932 \\

\midrule
\rowcolor{blue!15}\multicolumn{11}{l}{\textbf{Geometry Conditioned Generation}} \\
TrajectoryCrafter~\citep{yu2025trajectorycrafter}
& 0.837 & \snd{0.904} & 0.437 & 0.582 & \trd{0.942}
& 0.850 & \snd{0.911} & 0.476 & 0.605 & 0.937 \\

GEN3C~\citep{ren2025gen3c}
& 0.824 & \trd{0.897} & 0.441 & 0.576 & 0.938
& 0.854 & 0.908 & 0.482 & 0.591 & 0.940 \\

Vista4D~\citep{lin2026vista4d}
& \trd{0.840} & \fst{\textbf{0.906}} & 0.439 & \snd{0.605} & 0.941
& \trd{0.868} & \fst{\textbf{0.920}} & 0.476 & \snd{0.672} & \trd{0.941} \\

NeoVerse~\citep{yang2026neoverse}
& \fst{\textbf{0.844}} & 0.893 & \snd{0.451} & \fst{\textbf{0.625}} & 0.922
& 0.865 & 0.900 & 0.488 & \fst{\textbf{0.683}} & 0.922 \\

\rowcolor{gray!15}\textbf{GeoDYN (Ours)}
& 0.835 & 0.893 & 0.447 & \trd{0.596} & 0.922
& 0.858 & \trd{0.909} & \trd{0.490} & \trd{0.659} & 0.919 \\

\bottomrule
\end{tabularx}
\end{table*}

Table~\ref{tab:supp_vbench} reports five VBench dimensions (Sec.~\ref{sec:supp_metrics}) on both
benchmarks of Tab.~\ref{tab:mono}. GeoDYN scores comparably to the other geometry-conditioned methods
in subject consistency, background consistency, and aesthetic quality, and on SpatialVID it has the
highest aesthetic quality among them.

\section{Additional Analyses}
\label{sec:supp_additional}

\subsection{Computational Cost}
\label{sec:supp_cost}
Table~\ref{tab:supp_cost} compares the cost of GeoDYN (1.3B) and NeoVerse (1.3B) on the same NVIDIA
H200 GPU. A denoising step of GeoDYN (1.3B) takes 0.99\,s, 39\% longer than the 0.71\,s of NeoVerse
(1.3B). Almost all
of the difference comes from uplifting, refinement, and rendering in the eight GeoDYN blocks, which
GeoDYN repeats at every step (0.05, 0.18, and 0.03\,s per step), while NeoVerse renders and encodes
the prior once per clip (about 3.0\,s). A 50-step clip takes 49.4\,s versus 35.6\,s, and WorldMirror
adds 3.5--3.9\,s per clip for both models. A training update takes 23.6\,s for GeoDYN (1.3B) and
25.0\,s for NeoVerse (1.3B).
\begin{table}[t]\centering\small
\caption{\textbf{Computational cost.} Inference runs on one H200 GPU with 50 steps and generates 81 frames at $480\times832$. Training uses four H200 GPUs with an effective batch size of 16, and its time per update excludes validation and checkpointing.}
\label{tab:supp_cost}
\vspace{-3mm}
\resizebox{\linewidth}{!}{%
\begin{tabular}{@{}lcc@{}}\toprule
 & NeoVerse~\citep{yang2026neoverse} (1.3B) & GeoDYN (1.3B)\\\midrule
Denoising time per step (s) & 0.71 & 0.99\\
\quad uplifting, refinement, and rendering (s) & -- & 0.05\,/\,0.18\,/\,0.03\\
Denoising time per clip (s) & 35.6 & 49.4\\
WorldMirror~\citep{liu2026worldmirror}, once per clip (s) & 3.9 & 3.5\\
Training time per update (s) & 25.0 & 23.6\\\bottomrule
\end{tabular}}
\end{table}

\subsection{Opacity Refinement under Prior Uncertainty}
\label{sec:supp_opacity}
Opacity refinement lowers opacity more strongly where the prior is less confident
(Fig.~\ref{fig:refinement_analysis}b; see Sec.~\ref{sec:supp_refinement_probe} for the protocol). In GeoDYN
(14B), averaged over the four denoising steps, the opacity change is $-4.2\%$ in the most confident
decile of the prior and $-9.0\%$ in the least confident one, and opacity refinement accounts for
17\% and 31\% of the FID gain of refinement on SpatialVID and DynPose
(Fig.~\ref{fig:refinement_analysis}c).

\subsection{Temporal Components}
\label{sec:supp_temporal}
To isolate the temporal components, we train two controls under the 8K-step,
Cam$\times$Time-only setting of Tab.~\ref{tab:ablation}, keeping everything else as in the full
model. \emph{Per-frame 3D refinement} replaces the 4D sparse convolutions with 3D ones
applied to each timestamp group separately, with weights shared across frames.
\emph{Spatial-only correspondence} fixes the source-time coordinate $\bar\tau_p$ of
$\mathbf q^{\mathrm{src}}_p$ to 0, so that $\mathbf Q_{\mathrm{tar}}$
(Eq.~\eqref{eq:target_correspondence}) carries only spatial correspondence and support.
We evaluate both controls and the full model of Tab.~\ref{tab:ablation} on the 600 view-time
cases of BlenderObj (Sec.~\ref{sec:supp_blenderobj}), whose queries change both the camera path
and the scene time. Table~\ref{tab:supp_temporal} reports the parameter counts and, for each type
of temporal control (Sec.~\ref{app:category}), FID and FVD (Sec.~\ref{sec:supp_metrics}). FID
compares frame distributions, whereas FVD compares whole videos and also reflects temporal
consistency.
\begin{table*}[t]\centering\small
\caption{\textbf{Temporal components on BlenderObj.} The full model of Tab.~\ref{tab:ablation} and the two controls are evaluated on the 600 view-time cases, grouped by the type of temporal control as in Tab.~\ref{tab:category}. The Parameters column counts trainable parameters.}
\label{tab:supp_temporal}
\vspace{-3mm}
\setlength{\tabcolsep}{4pt}
\begin{tabularx}{\linewidth}{@{}lcYYY|YYY@{}}\toprule
& & \multicolumn{3}{c|}{FID$\downarrow$} & \multicolumn{3}{c}{FVD$\downarrow$}\\
Variant & Parameters & Direction & Bullet time & Speed & Direction & Bullet time & Speed\\\midrule
Full & 499.63M & 151.6 & 142.0 & 163.1 & \textbf{953.5} & \textbf{891.9} & 1130.2\\
Per-frame 3D refinement & 498.91M & \textbf{140.6} & \textbf{132.3} & \textbf{155.8} & 1034.1 & 944.5 & 1170.7\\
Spatial-only correspondence & 499.63M & 157.0 & 143.5 & 165.1 & 1019.9 & 907.6 & \textbf{1113.3}\\\bottomrule
\end{tabularx}
\end{table*}

Per-frame 3D refinement has a lower FID than the full model in every category, by 7.3--11.0,
but a higher FVD in every category, by 40.5--80.6. Since its frames match the reference frames at
least as well, the lower FVD of the full model is hard to attribute to frame quality and points to
a difference along the time axis. Because it
refines each timestamp group separately, the per-frame variant lacks the temporal consistency that
the 4D convolutions provide by sharing information across timestamps. Spatial-only correspondence
raises FID in every category, by 1.5--5.4, and FVD for direction and bullet time, by 66.4 and
15.7, whereas its FVD for motion speed is 16.9 lower. The increases in FID and FVD are both largest
for direction, whose scene time runs backward in all or half of the video, so the source-time
coordinate helps most when the requested time reverses direction.

\subsection{New Camera Paths on \texorpdfstring{Cam$\times$Time}{CamxTime}}
\label{sec:supp_newpaths}
The official Cam$\times$Time queries keep the source camera path and change only the scene time
(Sec.~\ref{app:coverage}), and SpaceTimePilot leads on them (Tab.~\ref{tab:category}). To test other
camera paths, we keep the 31 held-out scenes and their source videos, let the scene time follow the
source video, and replace the official target paths with the six spatial-control trajectories of
Sec.~\ref{sec:supp_queries} (pan, tilt, lateral, vertical, and forward translation, and orbit),
composed with the source camera path of each scene as on SpatialVID and DynPose
($\mathbf P_t^{\rm desired}=\mathbf P_t^{\rm src}\mathbf C_t$). Each scene uses one direction per
trajectory family, alternating across scenes, which gives 186 clips, and GeoDYN (14B) and
SpaceTimePilot run from their existing checkpoints. The new paths have no ground-truth targets, so
FID and FVD (Sec.~\ref{sec:supp_metrics}) compare the videos of both path sets with one shared
reference, the 186 official ground-truth videos of the same scenes, as unpaired distributions; FID
uses all 15,066 frames of each set. Camera errors are measured against the requested paths as in
Tab.~\ref{tab:controlled}, and Table~\ref{tab:supp_newpaths} gives the results.

On the new paths, GeoDYN (14B) follows the requested cameras more closely than SpaceTimePilot, with
translation and rotation errors of 4.86 and 2.32 against 5.66 and 3.47, although SpaceTimePilot is
more accurate on the official paths. From the official to the new paths, the two errors of
SpaceTimePilot rise by 2.51 and 1.06, while those of GeoDYN (14B) change by $+1.10$ and $-1.03$. The
camera accuracy of SpaceTimePilot on the official paths does not carry over to other paths,
even though these leave the scene time unchanged. FID and FVD of the two methods stay within 1.2 and 14
of each other on both path sets.
\begin{table*}[t]\centering\small
\caption{\textbf{Official versus new camera paths on the held-out Cam$\times$Time scenes.} The $\Delta$ columns give the change in each camera error from the official to the new paths, and FID and FVD use the official ground-truth videos as a shared reference.}
\label{tab:supp_newpaths}
\vspace{-3mm}
\resizebox{\linewidth}{!}{%
\begin{tabular}{@{}lcccc|cccc|cc@{}}\toprule
& \multicolumn{4}{c|}{Official paths} & \multicolumn{4}{c|}{New paths} & \multicolumn{2}{c}{$\Delta$}\\
Method & FID$\downarrow$ & FVD$\downarrow$ & \makecell{Translation\\error$\downarrow$} & \makecell{Rotation\\error$\downarrow$} & FID$\downarrow$ & FVD$\downarrow$ & \makecell{Translation\\error$\downarrow$} & \makecell{Rotation\\error$\downarrow$} & \makecell{Translation\\error} & \makecell{Rotation\\error}\\\midrule
SpaceTimePilot~\citep{huang2025spacetimepilot} & 20.24 & 240.00 & 3.15 & 2.41 & 24.36 & 366.49 & 5.66 & 3.47 & $+2.51$ & $+1.06$\\
GeoDYN (14B) & 19.90 & 253.86 & 3.76 & 3.35 & 25.51 & 378.41 & 4.86 & 2.32 & $+1.10$ & $-1.03$\\\bottomrule
\end{tabular}}
\end{table*}

\subsection{Gains across Scene Motion}
\label{sec:supp_motion}
We split the matched comparison of Tab.~\ref{tab:controlled}, in which GeoDYN (1.3B) and NeoVerse
(1.3B) share the WorldMirror prior and training datasets, by the motion in the source video.
Motion is measured by the fraction of dynamic pixels, which also ranks the benchmark candidates
(Sec.~\ref{sec:supp_benchmarks}). On RAFT~\citep{teed2020raft} optical flow over 16 source frame pairs,
we fit a fundamental matrix with RANSAC~\citep{fischler1981random} and count moving
pixels (flow above 0.5 pixels) whose Sampson error exceeds 1.5 pixels, that is, whose flow is not
explained by the camera motion. All clips of a scene share its source video, so we split the scenes
of each benchmark into terciles of this fraction and resample scenes for the confidence intervals.

\begin{figure*}[t]\centering
\includegraphics[width=\linewidth]{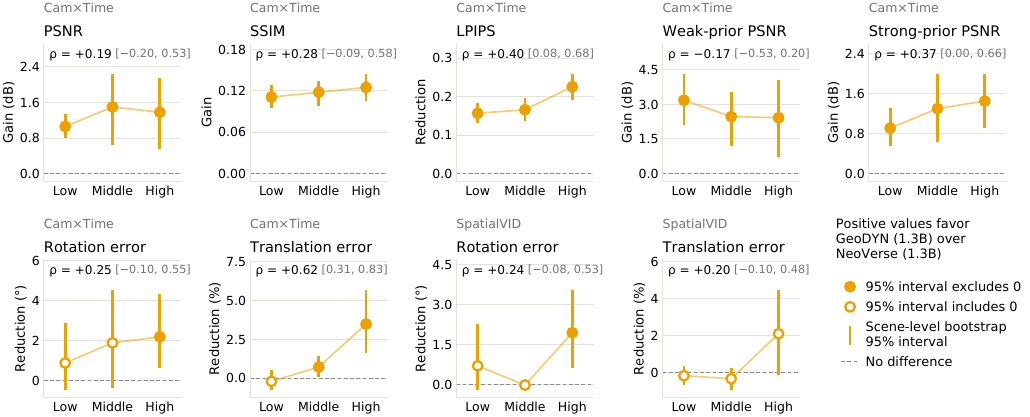}
\vspace{-4mm}
\caption{\textbf{Improvement of GeoDYN (1.3B) over NeoVerse (1.3B) across scene motion.} Each panel plots Table~\ref{tab:supp_motion} in the low-, middle-, and high-motion terciles, signed so that a positive value favors GeoDYN (1.3B): the gain in PSNR and SSIM and the reduction in LPIPS and camera errors. Points are means over the clips of a tercile, and $\rho$ is the Spearman correlation of motion and improvement.}
\label{fig:supp_motion}
\end{figure*}

The gain does not shrink with scene motion. Fig.~\ref{fig:supp_motion} plots the improvement per tercile, and Table~\ref{tab:supp_motion}
lists the values. On Cam$\times$Time, GeoDYN (1.3B) improves PSNR, SSIM, LPIPS, and the weak- and
strong-prior PSNR in every tercile, with intervals that exclude zero, and none of these
gains decreases significantly from low to high motion. The LPIPS gain grows with motion, both from
the low- to the high-motion tercile and in its correlation with motion, and the weak-prior gain stays
above 2.4\,dB in every tercile. For camera control, the rotation-error gain is largest at high motion
on both benchmarks, where its interval excludes zero, and on Cam$\times$Time the translation-error
gain is significant in the middle and high terciles.
\begin{table*}[t]
\centering
\small
\setlength{\tabcolsep}{3pt}
\newcommand{\motionci}[2]{\makecell{$#1$\\[-1pt]\ci{$[#2]$}}}
\caption{\textbf{Gain of GeoDYN (1.3B) over NeoVerse (1.3B) by scene motion.} The two models share the WorldMirror prior and the training datasets. The scenes of each benchmark are split into terciles of the fraction of dynamic pixels: 0.007--0.017, 0.021--0.041, and 0.049--0.193 on Cam$\times$Time (11, 10, and 10 scenes; 66, 60, and 60 clips) and 0.054--0.077, 0.077--0.137, and 0.137--0.388 on SpatialVID (17, 17, and 16 scenes; 102, 102, and 96 clips). Each entry is the mean difference GeoDYN (1.3B) minus NeoVerse (1.3B) over the clips of a tercile, so a positive PSNR or SSIM and a negative LPIPS or camera error favor GeoDYN (1.3B); below it is the 95\% interval of a scene-level bootstrap with 20,000 replicates. High$-$Low is the difference between the high- and low-motion terciles, $\rho$ is the Spearman correlation over scenes between motion and improvement, and Clips improved is the share of clips on which GeoDYN (1.3B) is better. Camera errors follow the protocol of Tab.~\ref{tab:controlled} over all clips (Sec.~\ref{sec:supp_mono_eval}).}
\label{tab:supp_motion}
\vspace{-3mm}
\begin{tabular*}{\textwidth}{@{\extracolsep{\fill}}lcccccccc@{}}
\toprule
& \multicolumn{3}{c}{Scene motion} & \multicolumn{2}{c}{Trend} & \multicolumn{3}{c}{Clips improved (\%)}\\
\cmidrule(lr){2-4}\cmidrule(lr){5-6}\cmidrule(l){7-9}
Metric & Low & Middle & High & High$-$Low & $\rho$ & Low & Middle & High\\
\midrule
\multicolumn{9}{@{}l}{\textit{Cam$\times$Time}}\\
PSNR (dB) & \motionci{+1.06}{0.79, 1.33} & \motionci{+1.50}{0.65, 2.25} & \motionci{+1.38}{0.56, 2.16} & \motionci{+0.32}{-0.54, 1.15} & \motionci{+0.19}{-0.20, 0.53} & 73 & 88 & 78\\
SSIM & \motionci{+0.111}{0.095, 0.129} & \motionci{+0.118}{0.098, 0.135} & \motionci{+0.125}{0.106, 0.145} & \motionci{+0.013}{-0.013, 0.039} & \motionci{+0.28}{-0.09, 0.58} & 98 & 100 & 98\\
LPIPS & \motionci{-0.157}{-0.184, -0.131} & \motionci{-0.166}{-0.197, -0.136} & \motionci{-0.226}{-0.260, -0.191} & \motionci{-0.069}{-0.112, -0.024} & \motionci{+0.40}{0.08, 0.68} & 100 & 97 & 100\\
Weak-prior PSNR (dB) & \motionci{+3.18}{2.11, 4.33} & \motionci{+2.47}{1.21, 3.55} & \motionci{+2.42}{0.73, 4.04} & \motionci{-0.76}{-2.79, 1.18} & \motionci{-0.17}{-0.53, 0.20} & 82 & 82 & 80\\
Strong-prior PSNR (dB) & \motionci{+0.91}{0.55, 1.31} & \motionci{+1.30}{0.63, 1.99} & \motionci{+1.45}{0.92, 2.00} & \motionci{+0.53}{-0.13, 1.20} & \motionci{+0.37}{0.00, 0.66} & 67 & 87 & 83\\
Rotation error ($^\circ$) & \motionci{-0.88}{-2.87, 0.45} & \motionci{-1.89}{-4.55, 0.39} & \motionci{-2.19}{-4.31, -0.65} & \motionci{-1.31}{-3.91, 1.27} & \motionci{+0.25}{-0.10, 0.55} & 55 & 67 & 70\\
Translation error (\%) & \motionci{+0.20}{-0.51, 0.73} & \motionci{-0.72}{-1.43, -0.10} & \motionci{-3.48}{-5.69, -1.64} & \motionci{-3.68}{-5.94, -1.72} & \motionci{+0.62}{0.31, 0.83} & 33 & 77 & 69\\
\midrule
\multicolumn{9}{@{}l}{\textit{SpatialVID}}\\
Rotation error ($^\circ$) & \motionci{-0.71}{-2.28, 0.18} & \motionci{+0.01}{-0.15, 0.16} & \motionci{-1.95}{-3.56, -0.61} & \motionci{-1.24}{-3.24, 0.93} & \motionci{+0.24}{-0.08, 0.53} & 43 & 38 & 61\\
Translation error (\%) & \motionci{+0.17}{-0.34, 0.66} & \motionci{+0.33}{-0.26, 0.92} & \motionci{-2.10}{-4.48, 0.15} & \motionci{-2.27}{-4.72, 0.04} & \motionci{+0.20}{-0.10, 0.48} & 38 & 35 & 56\\
\bottomrule
\end{tabular*}
\end{table*}

\subsection{Prior Coverage, Error, and Camera Accuracy}
\label{sec:supp_coverage_error}
\begin{figure*}[t]\centering
\includegraphics[width=\linewidth]{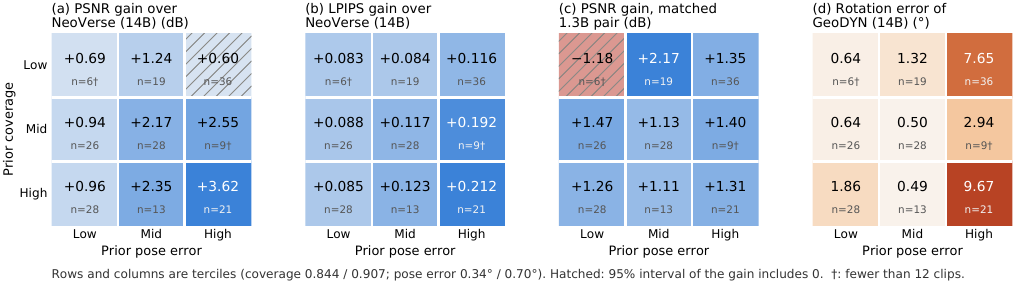}
\vspace{-4mm}
\caption{\textbf{Gains and camera error by prior coverage and prior pose error on Cam$\times$Time.} The 186 clips are split into terciles of the coverage of the WorldMirror prior (rows) and of the rotation error of its source cameras (columns). (a, b) Gain of GeoDYN (14B) over NeoVerse (14B), which use their own priors, with the clips binned by the prior of GeoDYN. (c) Gain of the matched 1.3B pair, which shares the prior. (d) Camera rotation error of GeoDYN (14B). Each cell gives the mean over its clips.}
\label{fig:supp_coverage_error}
\end{figure*}

Here we split the clips by the quality of the prior instead of the scene motion
(Sec.~\ref{sec:supp_motion}) and relate both fidelity and camera accuracy to it. Cam$\times$Time has no
ground-truth depth, so we measure the coverage of the prior as the fraction of target pixels outside
weak-prior regions and its error as the rotation error of the WorldMirror source cameras against the
ground truth. Fig.~\ref{fig:supp_coverage_error} splits the 186 clips into terciles of both, and
Table~\ref{tab:supp_coverage_error_reg} gives the corresponding regressions.
\begin{table*}[t]
\centering
\small
\newcommand{\regci}[2]{\makecell{$#1$\\[-1pt]\ci{$[#2]$}}}
\caption{\textbf{Fidelity, gain, and camera error against prior coverage and prior error.} Standardized coefficients of a linear regression on the coverage of the prior, its error, and their interaction, per standard deviation of each predictor, with 95\% scene-level bootstrap intervals below. On Cam$\times$Time (186 clips), the prior error is the rotation error of the WorldMirror source cameras; on BlenderObj (150 cases with a prior built from the ground-truth intrinsics and WorldMirror's own depth), it is the depth error of WorldMirror (AbsRel after median scaling). Gains are signed so that a positive value favors GeoDYN.}
\label{tab:supp_coverage_error_reg}
\vspace{-3mm}
\begin{tabularx}{\textwidth}{@{}>{\raggedright\arraybackslash}Xcccc@{}}\toprule
Outcome & Coverage & Prior error & Coverage $\times$ prior error & $R^2$\\\midrule
\multicolumn{5}{@{}l}{\textit{Cam$\times$Time, prior error = pose error of the prior}}\\
PSNR of GeoDYN (14B) (dB) & \regci{+0.96}{0.27, 1.73} & \regci{-0.69}{-1.11, -0.19} & \regci{+0.42}{-0.13, 1.03} & 0.34\\
PSNR gain over NeoVerse (14B) (dB) & \regci{+0.48}{-0.01, 1.23} & \regci{+0.43}{-0.06, 1.01} & \regci{+0.46}{0.06, 1.40} & 0.13\\
LPIPS gain over NeoVerse (14B) & \regci{+0.022}{0.005, 0.045} & \regci{+0.039}{0.022, 0.055} & \regci{+0.020}{0.002, 0.043} & 0.23\\
PSNR gain of the matched 1.3B pair (dB) & \regci{-0.02}{-0.56, 0.46} & \regci{+0.17}{-0.38, 0.68} & \regci{0.00}{-0.69, 0.44} & 0.01\\
Rotation error of GeoDYN (14B) ($^\circ$) & \regci{-0.24}{-3.01, 1.86} & \regci{+2.42}{0.82, 4.33} & \regci{-0.44}{-2.87, 1.63} & 0.07\\
Translation error of GeoDYN (14B) (\%) & \regci{-2.19}{-5.75, 0.57} & \regci{+1.55}{0.32, 3.23} & \regci{-0.95}{-4.13, 0.57} & 0.22\\
\midrule
\multicolumn{5}{@{}l}{\textit{BlenderObj, prior error = depth error of the prior}}\\
PSNR of GeoDYN (14B) (dB) & \regci{+1.06}{0.52, 1.50} & \regci{-0.86}{-1.54, -0.33} & \regci{-0.47}{-0.81, -0.14} & 0.32\\
PSNR gain over NeoVerse (14B) (dB) & \regci{+0.54}{-0.03, 1.04} & \regci{+0.01}{-0.54, 0.51} & \regci{-0.03}{-0.32, 0.29} & 0.08\\
LPIPS gain over NeoVerse (14B) & \regci{+0.043}{0.023, 0.063} & \regci{+0.005}{-0.021, 0.035} & \regci{-0.010}{-0.026, 0.006} & 0.20\\
PSNR gain of GeoDYN (14B) from ground-truth depth (dB) & \regci{+0.06}{-0.08, 0.21} & \regci{+0.01}{-0.18, 0.18} & \regci{+0.02}{-0.13, 0.16} & 0.01\\\bottomrule
\end{tabularx}
\end{table*}
Against NeoVerse (14B), the PSNR and LPIPS gains of GeoDYN (14B) are positive in all nine cells, and
their intervals exclude zero in eight cells for PSNR and in all nine for LPIPS
(Fig.~\ref{fig:supp_coverage_error}a, b). The LPIPS gain grows with both the coverage and the pose
error of the prior, and the PSNR gain is largest where both are high
(Table~\ref{tab:supp_coverage_error_reg}). The two 14B models do not share the prior; for the matched
1.3B pair, which does, the gain shows no systematic variation across the cells ($R^2=0.01$) and lies
between 1.1 and 2.2\,dB in eight of the nine cells; the remaining cell holds only six clips
(Fig.~\ref{fig:supp_coverage_error}c). This split by clip complements the split by pixel of
Sec.~\ref{app:coverage}: within a clip, the gain of the matched pair is larger in weak-prior regions,
but across clips it does not grow with the weak-prior fraction.

The rotation error of GeoDYN (14B) grows with the pose error of the prior ($+2.42^\circ$ per standard
deviation) and does not depend significantly on its coverage. It stays below $2^\circ$ wherever the
pose of the prior is accurate and reaches 3--10$^\circ$ where it is not
(Fig.~\ref{fig:supp_coverage_error}d). The fidelity gain, in contrast, is not explained by camera
accuracy: it is at most weakly related to the camera gap between the two 14B models (Spearman $\rho$
of 0.07 and 0.16 between the rotation and translation gaps and the PSNR gain, and 0.24 between the
translation gap and the LPIPS gain).

BlenderObj provides ground-truth depth, so we repeat the analysis with the depth error of the prior on
150 cases, the backward, slow-motion, and middle bullet-time queries of the 50 scenes, with the prior of
both models built from the ground-truth intrinsics and WorldMirror's own depth
(Table~\ref{tab:supp_coverage_error_reg}, bottom). The fidelity of both models falls with the depth
error (Spearman $\rho$ of $-0.48$ and $-0.41$), but the gain of GeoDYN (14B) over NeoVerse (14B) does
not depend on it. Replacing WorldMirror's depth with the ground truth raises the PSNR of GeoDYN (14B) by
0.21\,dB, again without a significant dependence on the depth error. As on Cam$\times$Time,
the fidelity gain is unrelated to the per-case camera gap between the models ($\rho$ of $0.06$ and
$-0.08$).

On the real videos of SpatialVID, the per-clip rotation error of every model correlates with that of
WorldMirror rendered alone ($\rho$ from 0.64 to 0.79; Table~\ref{tab:supp_camera_prior}). GeoDYN keeps
the camera accuracy of its prior at both scales, whereas the matched NeoVerse (1.3B) adds
$0.81^\circ$ of rotation error.
\begin{table}[t]\centering\small
\newcommand{\camci}[2]{\makecell{$#1$\\[-1pt]\ci{$[#2]$}}}
\caption{\textbf{Camera error relative to the prior on SpatialVID.} Rotation error over the 300 clips of Tab.~\ref{tab:mono}, Spearman correlation $\rho$ of the per-clip rotation error with that of the WorldMirror prior rendered alone, and the mean change from WorldMirror in rotation and translation error with its 95\% scene-level bootstrap interval; a negative change improves on the prior.}
\label{tab:supp_camera_prior}
\vspace{-3mm}
\setlength{\tabcolsep}{3pt}
\begin{tabularx}{\linewidth}{@{}>{\raggedright\arraybackslash}Xcccc@{}}\toprule
Model & \makecell{Rotation\\error ($^\circ$)} & $\rho$ & \makecell{Change in\\rotation ($^\circ$)} & \makecell{Change in\\translation (pp)}\\\midrule
WorldMirror & 1.57 & -- & -- & --\\
NeoVerse (1.3B) & 2.38 & 0.64 & \camci{+0.81}{0.06, 1.67} & \camci{+0.07}{-1.28, 1.41}\\
GeoDYN (1.3B) & 1.52 & 0.66 & \camci{-0.05}{-0.51, 0.35} & \camci{-0.44}{-1.41, 0.48}\\
NeoVerse (14B) & 0.84 & 0.79 & \camci{-0.73}{-1.28, -0.30} & \camci{-1.64}{-2.52, -0.86}\\
GeoDYN (14B) & 1.42 & 0.66 & \camci{-0.15}{-0.66, 0.30} & \camci{+0.20}{-1.09, 1.45}\\\bottomrule
\end{tabularx}
\end{table}

\subsection{Gaussian View Selection for Uplifting}
\label{sec:supp_gaussview}
\begin{figure*}[t]
\centering
\includegraphics[width=\linewidth]{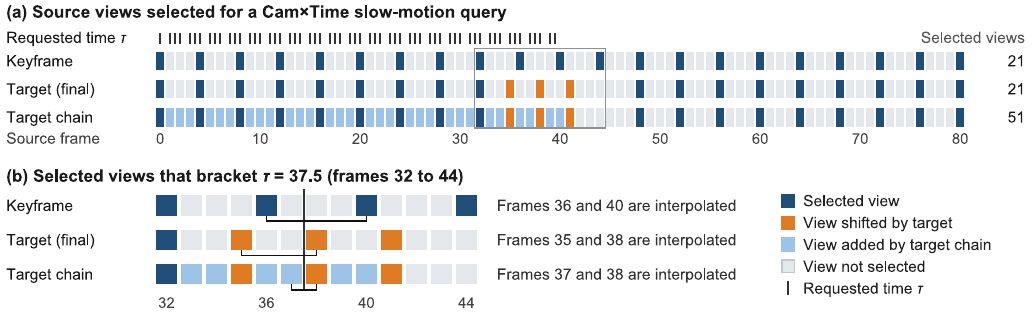}
\vspace{-4mm}
\caption{\textbf{Gaussian view selection for uplifting.} The example is a Cam$\times$Time slow-motion query whose requested times, marked by ticks, run from 0 to 39.5. Panel~\textbf{(a)} shows the source views selected by the three uplifting methods, and the dashed box marks the frames enlarged in panel~\textbf{(b)}. The keyframe and target methods select 21 views, one per latent frame, and the target method shifts three of them by at most three frames, whereas the target chain method adds the exact bracketing frames and selects 51 views. Panel~\textbf{(b)} shows the selected views that bracket $\tau=37.5$, which each method interpolates.}
\label{fig:supp_gaussview}
\end{figure*}

\begin{table}[t]
\centering
\scriptsize
\setlength{\tabcolsep}{4pt}
\caption{\textbf{Comparison of uplifting methods.} We compare the three methods with GeoDYN (14B), changing only the training-free view selection at inference with the same checkpoint, inputs, and sampler (Fig.~\ref{fig:supp_gaussview}). Camera errors are as in Tab.~\ref{tab:controlled}.}
\label{tab:gaussview}
\vspace{-3mm}
\begin{tabularx}{\linewidth}{@{}lYYYY@{}}
\toprule
& \multicolumn{2}{c}{Visual fidelity} & \multicolumn{2}{c}{Camera control} \\
\cmidrule(lr){2-3} \cmidrule(lr){4-5}
Uplifting Method & FID$\downarrow$ & FVD$\downarrow$ & \makecell{Translation\\error $\downarrow$} & \makecell{Rotation\\error $\downarrow$} \\
\midrule
\multicolumn{5}{l}{\textbf{Spatial Control}} \\
\midrule
\rowcolor{blue!15}\multicolumn{5}{l}{\textbf{DynPose}} \\
Keyframe       & 11.70 & 269.61 & 7.80 & 5.26 \\
Target chain   & 11.69 & 269.48 & 7.71 & 5.22 \\
\rowcolor{gray!15}\textbf{Target (final)} & \textbf{11.67} & \textbf{268.50} & \textbf{7.57} & \textbf{5.01} \\
\rowcolor{blue!15}\multicolumn{5}{l}{\textbf{SpatialVID}} \\
Keyframe       & 13.73 & 337.27 & \textbf{6.12} & 1.56 \\
Target chain   & \textbf{13.61} & 338.64 & 6.66 & 1.54 \\
\rowcolor{gray!15}\textbf{Target (final)} & 13.69 & \textbf{336.30} & 6.18 & \textbf{1.42} \\
\midrule
\multicolumn{5}{l}{\textbf{Temporal Control}} \\
\midrule
\rowcolor{blue!15}\multicolumn{5}{l}{\textbf{Cam$\times$Time: direction (62 clips)}} \\
Keyframe       & 25.89 & \textbf{370.42} & \textbf{3.99} & 2.83 \\
Target chain   & \textbf{25.70} & 384.66 & 4.19 & 2.82 \\
\rowcolor{gray!15}\textbf{Target (final)} & 25.74 & 373.25 & 4.09 & \textbf{2.58} \\
\rowcolor{blue!15}\multicolumn{5}{l}{\textbf{Cam$\times$Time: bullet time (93 clips)}} \\
Keyframe       & \textbf{28.80} & \textbf{361.27} & \textbf{3.49} & 2.88 \\
Target chain   & 31.09 & 374.19 & 3.57 & \textbf{2.66} \\
\rowcolor{gray!15}\textbf{Target (final)} & 29.32 & 363.34 & 3.83 & 4.14 \\
\rowcolor{blue!15}\multicolumn{5}{l}{\textbf{Cam$\times$Time: motion speed (slow, 31 clips)}} \\
Keyframe       & 37.10 & 472.51 & 3.02 & 2.51 \\
Target chain   & 38.44 & 471.13 & \textbf{2.33} & \textbf{2.08} \\
\rowcolor{gray!15}\textbf{Target (final)} & \textbf{34.70} & \textbf{447.00} & 2.89 & 2.51 \\
\bottomrule
\end{tabularx}
\end{table}

WorldMirror reconstructs the prior from all 81 source frames, and GeoDYN uplifts features onto the
Gaussians of 21 selected source views, one per latent frame; a target time between two selected
views is rendered by interpolating them. We compare three training-free uplifting methods that
differ only in the selected views (Fig.~\ref{fig:supp_gaussview}). \emph{Keyframe} selects frames
$0,4,\dots,80$, so a target time can lie up to two frames from the nearest selected view.
\emph{Target} also selects one view per latent slot, but within $\pm3$ frames of the slot's keyframe,
the view jitter used in training, so that the views bracketing each target time move closer to its
nearest integer frames; a slot is moved only when this lowers a proxy of the interpolation error. On
the query of Fig.~\ref{fig:supp_gaussview}, it moves three slots (frames 36, 40, and 44 to 35, 38, and
41), so $\tau=37.5$ is interpolated from frames 35 and 38 instead of 36 and 40. \emph{Target chain}
adds the exact bracketing frames to the target selection, 51 views on this query. The source tokens
keep their 21 latent slots, and each inserted view takes its features from the adjacent slot, with
correspondences along a motion chain built from the source video alone.

\newpara{Results.}
GeoDYN (14B) uses target, which keeps the number of views fixed and stays within the view jitter of
training. Table~\ref{tab:gaussview} compares the three methods. For spatial control,
they differ little (at most 0.12 in FID and 2.4 in FVD), and target has the lowest rotation error on
both benchmarks. For motion speed, whose requested times include fractional instants, target lowers
FID from 37.10 to 34.70 and FVD from 472.51 to 447.00 relative to keyframe. For motion speed and
bullet time, target chain lowers the camera errors but raises FID and FVD relative to target.

\subsection{Video Results}
\label{sec:supp_videos}
The \href{https://minjunkang.github.io/GeoDYN/}{project page} shows the source video, GeoDYN (14B), SpaceTimePilot, and the ground truth
side by side for six Cam$\times$Time clips, together with the requested scene time of each output
frame. They include four clips of Fig.~\ref{fig:supp_qual_camxtime} (Videos 01--04; the first three
share one scene), a backward clip (Video 05), and a slow-motion clip (Video 06). The page also
compares GeoDYN (14B) with NeoVerse (14B) on videos outside both training sets: robot manipulation
(DROID~\citep{khazatsky2024droid}, AgiBot World~\citep{bu2025agibot}, Galaxea
Open-World~\citep{jiang2025galaxea}), game-engine scenes (HM-World~\citep{chen2026out}), and the
Vista4D evaluation videos~\citep{lin2026vista4d}. We also observe two failure cases on robot
videos~\citep{jiang2025galaxea,bu2025agibot}. In both, the 4D prior of a fast-moving robot arm is
fragmented or sparse, and GeoDYN regenerates the arm rather than preserving it, although the source
video observes it: one output drops most of the arm, and the other turns it into a smooth blob.

\section{Re-implementation of the Matched Baseline}
\label{app:reimpl}

\newpara{Architecture.}
We re-implement NeoVerse on the frozen Wan2.1-T2V-1.3B~\citep{wan2025} backbone and the WorldMirror
prior of GeoDYN (1.3B). Following the released architecture, the controller VAE-encodes the rendered
RGB and depth of the prior (16 latent channels each), with the depth normalized by its 98th
percentile and replicated to three channels. A binary coverage mask and six Pl\"ucker-ray channels
are embedded into 64 channels by a Conv3D (kernel and stride $(4,8,8)$), GroupNorm, and SiLU. The
resulting 96 channels are patch-embedded to width 1536 and processed by eight
DiT~\citep{peebles2023scalable} control blocks attached to backbone layers $0,4,\dots,28$, which add
their outputs to the backbone through zero-initialized projections as in
ControlNet~\citep{zhang2023controlnet}. The control branch has 393.5M trainable parameters and is
trained from scratch with the official initialization (Kaiming-uniform weights and zero-initialized
output projections); the control blocks of GeoDYN are instead initialized from
VACE-1.3B~\citep{jiang2025vace}.

\newpara{Training.}
The baseline is trained on Cam$\times$Time and SpatialVID~\citep{wang2026spatialvid} with the
mixing ratio ($1{:}2$), effective batch size (16), and 97,999 SpatialVID clips of Stage~1 of GeoDYN
(1.3B) (Sec.~\ref{sec:supp_data}). It follows the official recipe: AdamW with a constant learning rate
of $10^{-5}$, no warm-up, 15K steps, and BF16 precision. As in NeoVerse, training applies an opacity
mask, masks non-context frames for non-cross-view pairs, and applies a color-consistency mask when
ground-truth frames are available. The text, mask, and full-condition dropout probabilities are 0.1,
0.2, and 0.05, and reconstruction degradation is applied to SpatialVID. Unless stated otherwise,
tables report this 15K-step model.

\newpara{Longer training.}
Longer training does not close the gap. Training the baseline for 5K more steps, with the learning rate decayed to $10^{-6}$ by a cosine
schedule, raises PSNR and SSIM on Cam$\times$Time (from 16.15 to 16.35\,dB and from 0.565 to 0.636)
but worsens LPIPS, FID, FVD, and both camera errors there, as well as FID and FVD on SpatialVID
(Table~\ref{tab:supp_reimpl_convergence}). After 20K steps, NeoVerse (1.3B) is still worse than the
15K-step GeoDYN (1.3B) of Tab.~\ref{tab:controlled} in every metric of the table.
\begin{table}[t]\centering\small
\caption{\textbf{Longer training of NeoVerse (1.3B).} The 20K-step model continues the 15K-step model for 5K steps with the learning rate decayed to $10^{-6}$. Camera errors are computed as in Tab.~\ref{tab:controlled}.}
\label{tab:supp_reimpl_convergence}
\vspace{-3mm}
\begin{tabular}{@{}llcc@{}}\toprule
Benchmark & Metric & 15K steps & 20K steps\\\midrule
\multirow{7}{*}{Cam$\times$Time} & PSNR$\uparrow$ & 16.15 & \textbf{16.35}\\
 & SSIM$\uparrow$ & 0.565 & \textbf{0.636}\\
 & LPIPS$\downarrow$ & \textbf{0.529} & 0.535\\
 & FID$\downarrow$ & \textbf{100.63} & 106.84\\
 & FVD$\downarrow$ & \textbf{715.91} & 735.56\\
 & Translation error$\downarrow$ & \textbf{6.50} & 7.08\\
 & Rotation error$\downarrow$ & \textbf{6.19} & 7.51\\\midrule
\multirow{2}{*}{SpatialVID} & FID$\downarrow$ & \textbf{42.20} & 48.06\\
 & FVD$\downarrow$ & \textbf{484.64} & 562.80\\\bottomrule
\end{tabular}
\end{table}

\newpara{Fusion-matched baseline.}
NeoVerse (1.3B) adds its control signal to the backbone through zero-initialized projections, whereas
GeoDYN (1.3B) uses the adaptive fusion of Eq.~\eqref{eq:feature_fusion}. To compare the two
conditioning representations under the same fusion, we also train NeoVerse (1.3B) with the adaptive
fusion of GeoDYN in place of its additive injection and compare it with GeoDYN (1.3B) on
Cam$\times$Time (Table~\ref{tab:supp_fusion_matched}). The fusion module of Sec.~\ref{sec:supp_fusion}
(eight heads and 14.16M parameters per module) follows each of
the eight backbone blocks that receive control and takes the output of the corresponding control
block, which NeoVerse would add to the backbone, as keys and values. Since the gate is
zero-initialized, the output projections of the control blocks use the same Kaiming-uniform
initialization as the other weights instead of zeros; if both were zero-initialized, neither would
receive a gradient. All other weights are initialized as in the baseline, and the model is trained
from scratch with the data, learning rate ($10^{-5}$, constant), batch size, and number of steps of
the baseline.

The fusion improves NeoVerse (1.3B) in PSNR, SSIM, LPIPS, FID, and FVD; FID falls from 100.63 to
65.89 and FVD from 715.91 to 534.21. GeoDYN (1.3B) is still better in all five, with fewer trainable
parameters than NeoVerse (1.3B) + adaptive fusion, so the fusion alone does not explain its advantage. By region, the
fusion raises the weak-prior PSNR by 2.51\,dB, to 0.20\,dB below GeoDYN (1.3B), in line with the role
of the fusion in weak-prior regions (Sec.~\ref{sec:ablation}). It lowers the strong-prior PSNR by
0.26\,dB, which leaves NeoVerse (1.3B) 1.47\,dB below GeoDYN (1.3B) where the prior covers the target.
\begin{table*}[t]\centering\small
\caption{\textbf{Matched comparison with the same fusion.} NeoVerse (1.3B) + adaptive fusion replaces the additive control injection of NeoVerse (1.3B) with the adaptive fusion of GeoDYN. All models are trained for 15K steps on the same training datasets and evaluated on Cam$\times$Time; the weak-prior and strong-prior columns give the PSNR in the regions of Fig.~\ref{fig:coverage}.}
\label{tab:supp_fusion_matched}
\vspace{-3mm}
\resizebox{\linewidth}{!}{%
\begin{tabular}{@{}lc|ccccccc|cc@{}}\toprule
& & \multicolumn{7}{c|}{Cam$\times$Time} & \multicolumn{2}{c}{Cam$\times$Time PSNR by region}\\
Model & \makecell{Trainable\\parameters} & PSNR$\uparrow$ & SSIM$\uparrow$ & LPIPS$\downarrow$ & FID$\downarrow$ & FVD$\downarrow$ & \makecell{Translation\\error$\downarrow$} & \makecell{Rotation\\error$\downarrow$} & Weak-prior$\uparrow$ & Strong-prior$\uparrow$\\\midrule
NeoVerse~\citep{yang2026neoverse} (1.3B) & 393.5M & 16.15 & 0.565 & 0.529 & 100.63 & 715.91 & 6.50 & 6.19 & 13.49 & 16.80\\
NeoVerse~\citep{yang2026neoverse} (1.3B) + adaptive fusion~\citep{kang2026geonvs} & 506.8M & 16.39 & 0.646 & 0.450 & 65.89 & 534.21 & 6.55 & 6.01 & 16.00 & 16.54\\ %
\rowcolor{gray!15}GeoDYN (1.3B) & 499.63M & \textbf{17.45} & \textbf{0.683} & \textbf{0.347} & \textbf{52.42} & \textbf{379.61} & \textbf{5.22} & \textbf{4.57} & \textbf{16.20} & \textbf{18.01}\\\bottomrule
\end{tabular}}
\end{table*}

\section{Ablation and Analysis Details}
\label{app:refinenet}\label{sec:supp_analysis}
\subsection{Component Ablation}
\label{sec:supp_ablation_settings}
Table~\ref{tab:supp_ablation_recipe} describes each variant of
Tab.~\ref{tab:ablation}. All variants are trained for 8K steps on Cam$\times$Time with the
optimization settings of GeoDYN (1.3B) (Table~\ref{tab:supp_optimization}).
\begin{table*}[t]
\centering\small
\caption{\textbf{Variants in the component ablation.} Each row describes how one variant of Tab.~\ref{tab:ablation} is implemented.}
\label{tab:supp_ablation_recipe}
\vspace{-3mm}
\begin{tabular}{@{}p{\dimexpr.27\linewidth-\tabcolsep\relax}p{\dimexpr.73\linewidth-\tabcolsep\relax}@{}}\toprule
Variant & Implementation\tabularnewline\midrule
\raggedright GeoDYN baseline & Feature transport at the token resolution ($30\times52$), without correspondence channels.\tabularnewline
\raggedright + high-resolution feature transport & Transport at $60\times104$ ($r=2$); the projector outputs $r^2c=256$ channels per token.\tabularnewline
\raggedright + Gaussian-indexed correspondence (final) & Adds the four source-correspondence channels, giving the full model.\tabularnewline
\raggedright Without refinement & Removes the refinement network; uplifted features are rendered with the prior's opacity.\tabularnewline
\raggedright Without opacity refinement & Keeps feature refinement and uses the prior's opacity.\tabularnewline\bottomrule
\end{tabular}
\end{table*}

\begin{table}[H]
\centering\small
\caption{\textbf{Coverage bins.} The bins group the Cam$\times$Time clips of Fig.~\ref{fig:coverage}b into quartiles of their weak-prior fraction.}
\label{tab:supp_coverage_bins}
\vspace{-3mm}
\begin{tabular}{@{}lrrr@{}}\toprule
Bin & \shortstack{Weak-prior\\fraction (\%)} & Clips & Scenes\\\midrule
Quartile 1 & 0.6--7.8 & 46 & 17\\
Quartile 2 & 7.8--12.6 & 47 & 13\\
Quartile 3 & 12.6--18.1 & 46 & 14\\
Quartile 4 & 18.1--65.4 & 47 & 13\\\bottomrule
\end{tabular}
\end{table}

\subsection{Refinement Analysis}
\label{sec:supp_refinement_probe}
\newpara{Opacity refinement versus prior uncertainty.}
For Fig.~\ref{fig:refinement_analysis}(b), we run GeoDYN (14B) on the 300 SpatialVID test clips (50
scenes with six camera trajectories each) with the inputs and settings of Tab.~\ref{tab:controlled}.
For every Gaussian $j$ of the geometry prior, we record the refined opacity $\alpha'_j$ relative to
the prior opacity $\alpha_j$, $\Delta\alpha_j=\alpha'_j/\alpha_j-1$, averaged over the eight control
blocks, separately for each of the four denoising steps. As uncertainty, we take the depth confidence
that WorldMirror assigns to the Gaussian, converted to a within-clip rank $u_j\in[0,1]$ with $u_j=1$
the least confident. To restrict the analysis to the geometry that conditions the generation, we
rasterize $u_j$ and $\Delta\alpha_j$ with the Gaussian renderer of the prior at the target cameras of
the 21 latent keyframes and normalize the alpha-composited result by the accumulated alpha, which
gives the compositing-weighted mean over the visible Gaussians at each pixel. These images are
average-pooled to the $30\times52$ token grid, and tokens whose coverage, the mean accumulated alpha, is
below 0.5 are discarded. Within each clip, the remaining tokens are split into deciles of $u$, and
$\Delta\alpha$ is averaged per decile. The curves average these per-clip profiles over clips, and the
band is the 95\% interval of the four-step mean from a scene-level bootstrap with 3,000 resamples of
the 50 scenes. Panel (a) shows one SpatialVID clip with an orbit trajectory; its uncertainty and
opacity-reduction maps show the last denoising step, averaged over all Gaussians that project to each
pixel.

The opacity change decreases with every denoising step and is lowest in the least confident decile at
every step. Averaged over the four steps, it is $-4.2\%$ in the most confident decile, stays between
$-3.9\%$ and $-4.7\%$ up to the 70th percentile, and falls to $-5.0\%$, $-6.5\%$, and $-9.0\%$ in the
three least confident deciles, so opacity refinement suppresses low-confidence geometry the most.

\newpara{Removing the refinement.}
For Fig.~\ref{fig:refinement_analysis}(c), we remove the refinement from the trained GeoDYN (14B) at
inference, without retraining, by replacing the outputs of the refinement network with its inputs at
every control block and denoising step. \emph{No refinement} passes the uplifted
features and the prior opacities unchanged ($\mathbf F'\leftarrow\mathbf F$, $\alpha'\leftarrow\alpha$),
\emph{only feature} keeps the refined features but restores the prior opacities
($\alpha'\leftarrow\alpha$), and \emph{full} is the unmodified model. The opacity segment of each
bar is the FID of only feature minus that of full, and the feature segment is the FID of no
refinement minus that of only feature. All variants share the checkpoint, inputs, camera
trajectories, prompts, sampler (4 steps with a classifier-free guidance scale of 1), random seed,
and hardware and software environment, and FID is computed as in Tab.~\ref{tab:mono}.
Regenerating the full model three times with the same seed changes its SpatialVID FID by at most
0.013 (standard deviation 0.008), an order of magnitude below the effect of removing the refinement
(0.28).

\subsection{Fusion Analysis}
\label{sec:supp_fusion_probe}
\begin{figure}[t]
\centering
\includegraphics[width=\linewidth]{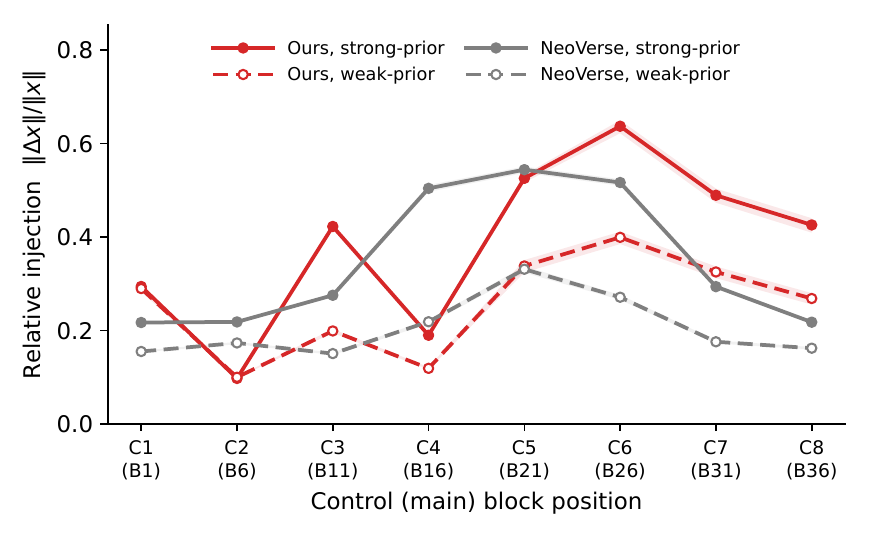}
\vspace{-4mm}
\caption{\textbf{Control injection across network depth.} We plot the relative control injection $\|\Delta x\|/\|x\|$ of GeoDYN and NeoVerse, both at 14B, across depth for strong-prior and weak-prior tokens, split at a prior alpha of 0.125 on the token grid; shaded bands are 95\% scene-level bootstrap intervals. GeoDYN injects most into strong-prior tokens deep in the network, whereas the injection of NeoVerse falls back to its initial level in the last block.}
\label{fig:supp_injection}
\end{figure}
The fusion analyses of Figs.~\ref{fig:fusion_weight} and~\ref{fig:supp_injection} use the 300
SpatialVID test clips of Tabs.~\ref{tab:controlled} and~\ref{tab:mono} (50 scenes with six camera
trajectories each). Fig.~\ref{fig:fusion_weight} reports the gate magnitude
$\mathbb E[|\boldsymbol\gamma_i|]$ of GeoDYN (14B) per denoising step, averaged within deciles of prior
coverage (NeoVerse has no gate). For Fig.~\ref{fig:supp_injection}, we measure the relative injection
$\|\Delta\mathbf x\|/\|\mathbf x\|$ of GeoDYN (14B) and NeoVerse (14B) at each fusion point, where
$\mathbf x$ is the backbone feature before fusion and $\Delta\mathbf x$ is the added feature, the
additive control signal for NeoVerse (14B). The two models inject control through different modules,
so we compare how this ratio varies with depth and coverage, not its absolute value. The injection is
averaged over all denoising steps, separately for strong-prior and weak-prior tokens; a token is a
weak-prior token when the prior's alpha, rendered at the target cameras and downsampled to the token
grid, is below 0.125. A clip enters a group's mean only when at least 1\% of its tokens belong to
it. The bands in both figures are 95\% intervals from a scene-level bootstrap with 5,000
resamples of the 50 scenes.

\subsection{Fusion under Wrong Geometry}
\label{sec:supp_wrong_geometry}
The fusion weight follows the coverage of the prior (Fig.~\ref{fig:fusion_weight}). To test whether it
also responds to errors in a prior that does cover the target, we corrupt the depth prior of GeoDYN
(14B) on BlenderObj without removing any part of it. The prior is built from the ground-truth
intrinsics and depth of the source frames, as in Tab.~\ref{tab:category}. We use one query in each of
the first 24 scenes by index, all in the same direction and with the six temporal patterns assigned in
turn (four per pattern), the 4-step sampler (Sec.~\ref{sec:supp_inference}), and seed 0. For a clip
with depth $d$ and median depth $m$, the four corruptions are $m\,(d/m)^{0.6}$, which flattens the
depth relief everywhere; $m\,(d/m)^{1.6}$, which exaggerates it; a local error that scales the depth
by 1.5 inside the central $50\%\times50\%$ region of each frame; and a natural prior error, the depth
that WorldMirror predicts from the ground-truth intrinsics. The first three change the depth by 19,
33, and 13\% on average. We do not scale the whole depth, because the WorldMirror cameras would follow
the scale and the similarity alignment of the target cameras would absorb it. Each corrupted run is
compared with the clean run of the same query, and a rerun of the clean query gives the run-to-run
variation of the sampler, which is not deterministic. On the tokens that the prior covers by more than
half in both runs, we measure the mean absolute change of the rendered prior (the geometry error), of
the output, and of the fusion weight $\mathbb E[|\boldsymbol\gamma_i|]$ over the eight fusion modules
and four steps, together with the change of the full-frame PSNR against the ground truth. Intervals
are 95\% bootstrap intervals over the 24 queries.
\begin{table}[t]\centering\small
\newcommand{\wgci}[2]{\makecell{$#1$\\[-1pt]\ci{$[#2]$}}}
\caption{\textbf{GeoDYN (14B) under a corrupted depth prior on BlenderObj.} Each run is compared with the clean run of the same query over 24 queries; the clean rerun gives the run-to-run variation. The output and fusion-weight changes are averaged over the tokens that the prior covers by more than half in both runs, and $\Delta$PSNR is the change of the full-frame PSNR against the ground truth. Below each value is its 95\% bootstrap interval.}
\label{tab:supp_wrong_geometry}
\vspace{-3mm}
\begin{tabularx}{\linewidth}{@{}>{\raggedright\arraybackslash}Xccc@{}}\toprule
Depth prior & \makecell{Output change\\(covered tokens)} & \makecell{Fusion weight\\change ($10^{-3}$)} & \makecell{$\Delta$PSNR\\(dB)}\\\midrule
Clean rerun & \wgci{0.031}{0.025, 0.037} & \wgci{-0.01}{-0.07, 0.05} & \wgci{+0.02}{-0.08, 0.12}\\
Flattened relief & \wgci{0.050}{0.043, 0.058} & \wgci{+0.19}{0.06, 0.32} & \wgci{-0.02}{-0.15, 0.10}\\
Exaggerated relief & \wgci{0.064}{0.055, 0.074} & \wgci{-0.68}{-1.30, -0.25} & \wgci{-0.36}{-0.67, -0.10}\\
Local scale $\times1.5$ & \wgci{0.091}{0.077, 0.105} & \wgci{+0.04}{-0.21, 0.28} & \wgci{-0.72}{-1.16, -0.28}\\
WorldMirror depth & \wgci{0.058}{0.048, 0.069} & \wgci{+0.08}{-0.11, 0.26} & \wgci{-0.19}{-0.47, 0.06}\\\bottomrule
\end{tabularx}
\end{table}
\begin{figure}[t]
\centering
\includegraphics[width=\linewidth]{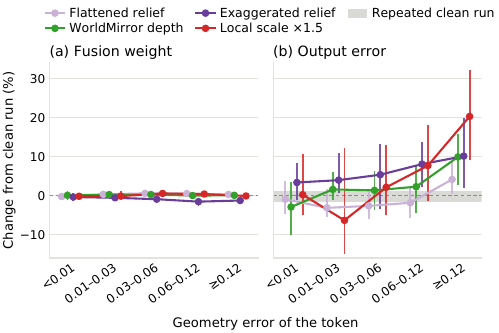}
\vspace{-4mm}
\caption{\textbf{Fusion weight and output error under a corrupted depth prior.} For the tokens of Table~\ref{tab:supp_wrong_geometry}, binned by their geometry error, the mean absolute change of the rendered prior (RGB in $[0,1]$), we plot the change of the fusion weight of GeoDYN (14B) (a) and of its output error (b), relative to the clean run; bars are 95\% bootstrap intervals, and the gray band is the change between two clean runs. The output error grows with the geometry error, whereas the fusion weight stays within 2\% of its clean value.}
\label{fig:supp_wrong_geometry}
\end{figure}
The output follows the corrupted prior, while the fusion weight barely changes
(Table~\ref{tab:supp_wrong_geometry}). The output changes 1.6--2.9 times as much as between two clean
runs, and its PSNR drops by 0.72\,dB under the local scale and by 0.36\,dB under the exaggerated
relief. The fusion weight changes by at most $0.7\times10^{-3}$, less than 1.5\% of its mean of 0.045,
in no consistent direction, and its change in a token is unrelated to that token's geometry error
(Spearman $\rho$ from $-0.013$ to $0.000$). In tokens with the largest geometry error, the output
error grows by up to 20\%, while the fusion weight stays within 1.3\% of its clean value
(Fig.~\ref{fig:supp_wrong_geometry}). On BlenderObj, the fusion weight is small overall (median 0.023)
and rises from 0.040 on uncovered tokens to 0.047 on fully covered ones, mainly in the third
to sixth fusion modules. It depends modestly on the prior's coverage but not on its correctness.

Switching modules off at inference traces the path of the error. The prior reaches the backbone only
through the fusion, so without the fusion the output no longer depends on the prior, and the clean PSNR
drops from 16.43 to 11.26\,dB. Without opacity refinement, the ratio of the output change to the change
of the rendered prior on the same tokens stays the same in a separate rerun (0.56 and 0.53 under the
local scale and the exaggerated relief, against 0.56 and 0.51 with all modules), and so does the PSNR
loss; the refined opacities barely respond to the corruptions (mean changes of $-0.006$ and
$-0.0003$). WorldMirror's depth confidence drops under these corruptions, by about 80\% under the local
scale and 50\% under the exaggerated relief, but almost equally inside and outside the corrupted region,
and GeoDYN does not use it. Giving the fusion a local confidence input would let it respond to such errors.

\newpara{Comparison with pixel rendering.}
We apply the same corruptions to the depth prior of NeoVerse, with the local region placed in its own
prior input, and compare the net change of the output over the 21 keyframes, its change from the clean
run minus the run-to-run variation of the model (Table~\ref{tab:supp_wrong_geometry_nv}); the 1.3B
models sample with 50 steps and seed 0. In the matched 15K pair of Tab.~\ref{tab:controlled}, which
shares the backbone, the prior, the training datasets, and the number of steps, feature transport passes
about as much of the corruption to the output as pixel rendering (1.02 and 1.10 times as much). So do
the last checkpoints of the two runs, with 1.07 and 1.05 times as much: 32K steps for GeoDYN (1.3B),
whose second stage adds four datasets including synthetic BlenderProc data (Sec.~\ref{sec:supp_data}),
and 20K steps for NeoVerse (1.3B) (Sec.~\ref{app:reimpl}). None of the four paired differences in the output change is
significant. Under
the exaggerated relief, however, GeoDYN loses significantly less PSNR than NeoVerse in both pairs: its
PSNR changes by $+0.19$ and $-0.01$\,dB against $-0.40$ and $-0.29$\,dB, differences of 0.58\,dB
\ci{$[0.10,1.35]$} and 0.29\,dB \ci{$[0.07,0.55]$}; under the local scale the losses do not differ. At
14B, the output of GeoDYN (14B) changes 0.73 and 0.72 times as much as that of NeoVerse (14B), or 0.46
and 0.36 times once its run-to-run variation is subtracted, and the net output change of NeoVerse (14B)
is 2.4--2.9 times those of the four 1.3B models. GeoDYN (14B) again loses less PSNR under the
exaggerated relief and as much under the local scale.

GeoDYN (14B) also benefits from correct geometry. Replacing WorldMirror's depth with the ground truth on
150 BlenderObj queries improves its PSNR, SSIM, and LPIPS significantly (by 0.21\,dB, 0.004, and
0.024), whereas NeoVerse (14B) improves in none of the three, and the difference between the two models
is significant in SSIM. Since no input of GeoDYN marks wrong geometry and no module responds to it, its
robustness concerns regions where the prior is missing rather than wrong (Sec.~\ref{sec:conclusion}).
\begin{table*}[t]\centering\small
\newcommand{\wgci}[2]{\makecell{$#1$\\[-1pt]\ci{$[#2]$}}}
\newcommand{\wgcid}[2]{\makecell{$#1$\\[-1pt]\ci{$\Delta\,[#2]$}}}
\caption{\textbf{Feature transport and pixel rendering under the same corrupted depth.} Every model builds its prior from the ground-truth intrinsics and depth of the 24 BlenderObj queries of Table~\ref{tab:supp_wrong_geometry}, corrupted in the same way. The two 1.3B pairs share the backbone and the WorldMirror prior: the 15K pair is the matched pair of Tab.~\ref{tab:controlled}, which also shares the training datasets and the number of steps, and the final pair compares the last checkpoint of each run (32K steps for GeoDYN (1.3B), trained on four more datasets in its second stage, and 20K for NeoVerse (1.3B)). Net output change is the mean absolute change of the 21 keyframes from the clean run minus the model's run-to-run variation (0.004 and 0.005 for the two GeoDYN (1.3B) models and 0.032 for GeoDYN (14B); NeoVerse is deterministic). Each comparison column gives the ratio GeoDYN/NeoVerse for the net output change and the difference GeoDYN $-$ NeoVerse otherwise, with its 95\% bootstrap interval below; for the net output change of the 1.3B pairs, the interval is that of the paired difference ($\Delta$).}
\label{tab:supp_wrong_geometry_nv}
\vspace{-3mm}
\resizebox{\linewidth}{!}{%
\begin{tabular}{@{}lccc|ccc|ccc@{}}\toprule
& \multicolumn{3}{c|}{15K pair (1.3B)} & \multicolumn{3}{c|}{Final pair (1.3B)} & \multicolumn{3}{c}{14B pair}\\
& GeoDYN & NeoVerse & Comparison & GeoDYN & NeoVerse & Comparison & GeoDYN & NeoVerse & Comparison\\\midrule
Clean PSNR (dB) & 15.30 & 16.25 & \wgci{-0.95}{-1.49, -0.41} & 16.12 & 16.04 & \wgci{+0.08}{-0.37, 0.58} & 16.43 & 15.63 & \wgci{+0.80}{-0.15, 1.80}\\
\multicolumn{10}{@{}l}{\textit{Local scale $\times1.5$}}\\
\quad Net output change & 0.048 & 0.047 & \wgcid{\times1.02}{-0.006, 0.008} & 0.048 & 0.045 & \wgcid{\times1.07}{-0.003, 0.010} & 0.055 & 0.120 & \wgci{\times0.46}{0.36, 0.56}\\
\quad $\Delta$PSNR (dB) & $-0.33$ & $-0.38$ & \wgci{+0.05}{-0.23, 0.33} & $-0.35$ & $-0.38$ & \wgci{+0.03}{-0.21, 0.25} & $-0.72$ & $-0.48$ & \wgci{-0.24}{-0.79, 0.25}\\
\multicolumn{10}{@{}l}{\textit{Exaggerated relief}}\\
\quad Net output change & 0.037 & 0.034 & \wgcid{\times1.10}{-0.006, 0.018} & 0.032 & 0.031 & \wgcid{\times1.05}{-0.005, 0.008} & 0.033 & 0.090 & \wgci{\times0.36}{0.29, 0.47}\\
\quad $\Delta$PSNR (dB) & $+0.19$ & $-0.40$ & \wgci{+0.58}{0.10, 1.35} & $-0.01$ & $-0.29$ & \wgci{+0.29}{0.07, 0.55} & $-0.36$ & $-0.89$ & \wgci{+0.53}{0.01, 1.11}\\\bottomrule
\end{tabular}}
\end{table*}

\section{Additional Qualitative Results}
\label{app:qualitative}
\begin{figure*}[t]\centering
\includegraphics[width=\linewidth]{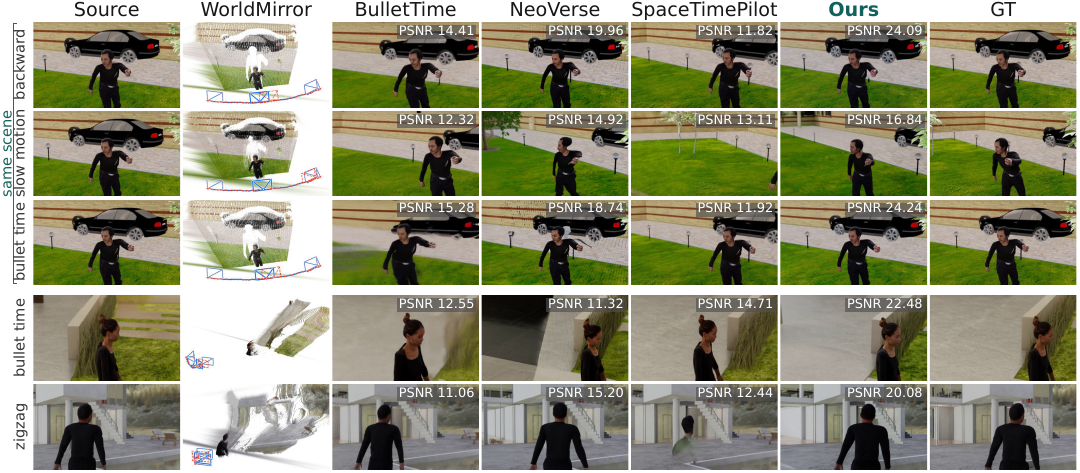}
\vspace{-4mm}
\caption{\textbf{Qualitative results on Cam$\times$Time~\citep{huang2025spacetimepilot}.} Each example shows the
source video, the WorldMirror prior, the results of the compared methods and GeoDYN (14B) with their
PSNR, and the ground-truth target. The first three rows
show one scene under three temporal controls; GeoDYN achieves higher PSNR and lower LPIPS than all
compared methods on all six queries of this scene.}
\label{fig:supp_qual_camxtime}
\end{figure*}

\begin{figure*}[t]\centering
\includegraphics[width=\linewidth]{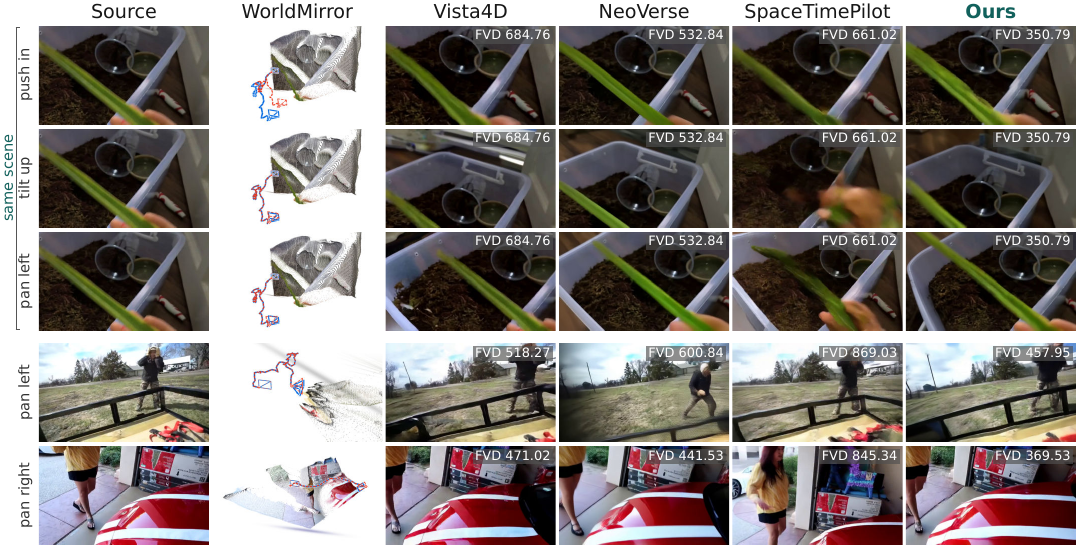}
\vspace{-4mm}
\caption{\textbf{Qualitative results on DynPose~\citep{rockwell2025dynpose}.} Each example shows the source
video, the WorldMirror prior, and the results of the compared methods and GeoDYN (14B) along a novel
camera trajectory. The first three rows show one video under three camera trajectories, and GeoDYN
has the lowest FVD on this video; FVD is computed per video over its six trajectories with the source
video as reference, so the first three rows show the same value.}
\label{fig:supp_qual_dynpose}
\end{figure*}

\begin{figure*}[t]\centering
\includegraphics[width=\linewidth]{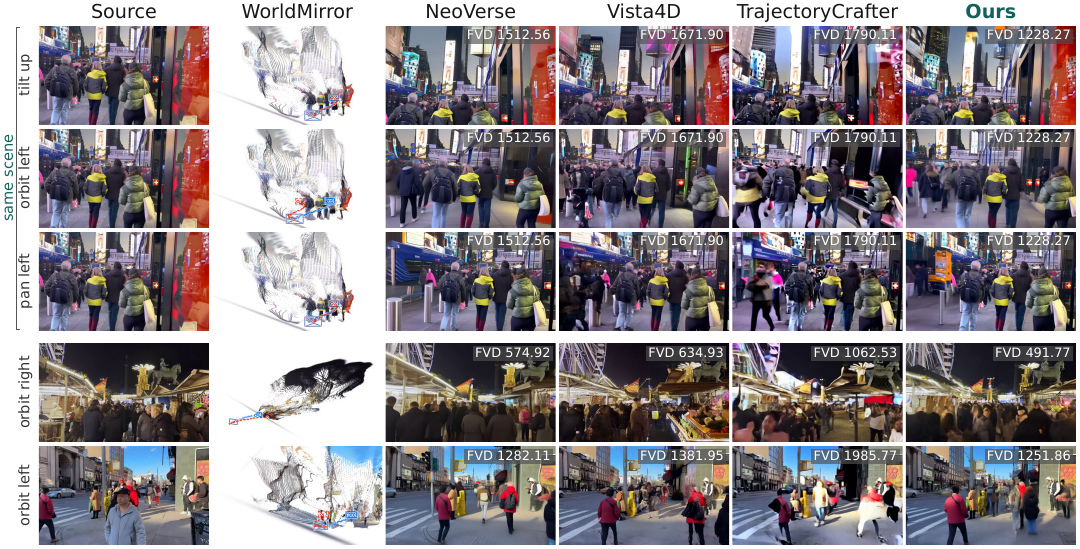}
\vspace{-4mm}
\caption{\textbf{Qualitative results on SpatialVID~\citep{wang2026spatialvid}.} Each example shows the source
video, the WorldMirror prior, and the results of the compared methods and GeoDYN (14B) along a novel
camera trajectory. The first three rows show one video under three camera trajectories, and GeoDYN
has the lowest FVD on this video; FVD is computed per video over its six trajectories with the source
video as reference, so the first three rows show the same value.}
\label{fig:supp_qual_spatialvid}
\end{figure*}

\begin{figure*}[t]\centering
\includegraphics[width=\linewidth]{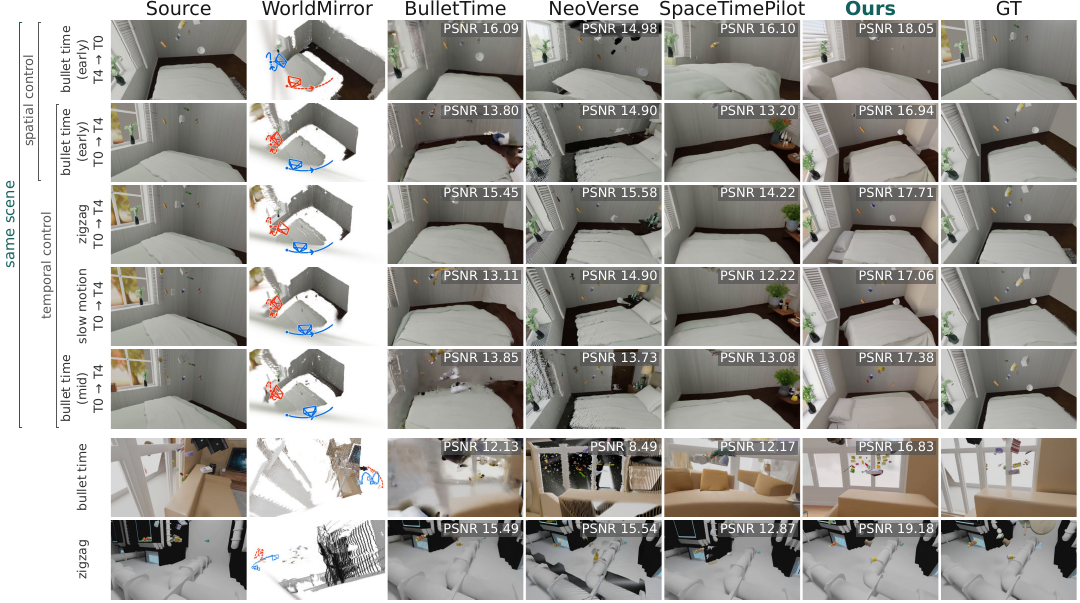}
\vspace{-4mm}
\caption{\textbf{Qualitative comparison on BlenderObj.} The first five rows show one scene: rows 1
and 2 change only the camera path (T4$\to$T0 and T0$\to$T4) under the same bullet-time control, and
rows 2--5 change only the temporal control along T0$\to$T4. GeoDYN achieves higher PSNR and lower
LPIPS than all compared methods on all five queries. The last two rows show two other
scenes. All videos are those of the BlenderObj results in Tab.~\ref{tab:category}: NeoVerse and
GeoDYN use the WorldMirror prior with the ground-truth intrinsics and depth, and the WorldMirror
column shows this reconstruction with the source cameras (blue) and the requested path (red). Each
row shows one frame selected to highlight the differences, and each badge gives
the PSNR of that frame against the ground-truth render.}
\label{fig:supp_qual_blenderobj}
\end{figure*}

We show additional qualitative results of GeoDYN (14B) on
Cam$\times$Time (Fig.~\ref{fig:supp_qual_camxtime}), DynPose
(Fig.~\ref{fig:supp_qual_dynpose}), SpatialVID
(Fig.~\ref{fig:supp_qual_spatialvid}), and BlenderObj (Fig.~\ref{fig:supp_qual_blenderobj}).

\section{Architecture and Implementation Details}
\label{sec:supp_method}
Unless noted, the details below are for GeoDYN (1.3B).

\subsection{4D Gaussian Refinement}
\label{sec:supp_refinement}

\begin{figure*}[t]
\centering
\includegraphics[width=\linewidth,trim=29 0 29 0,clip]{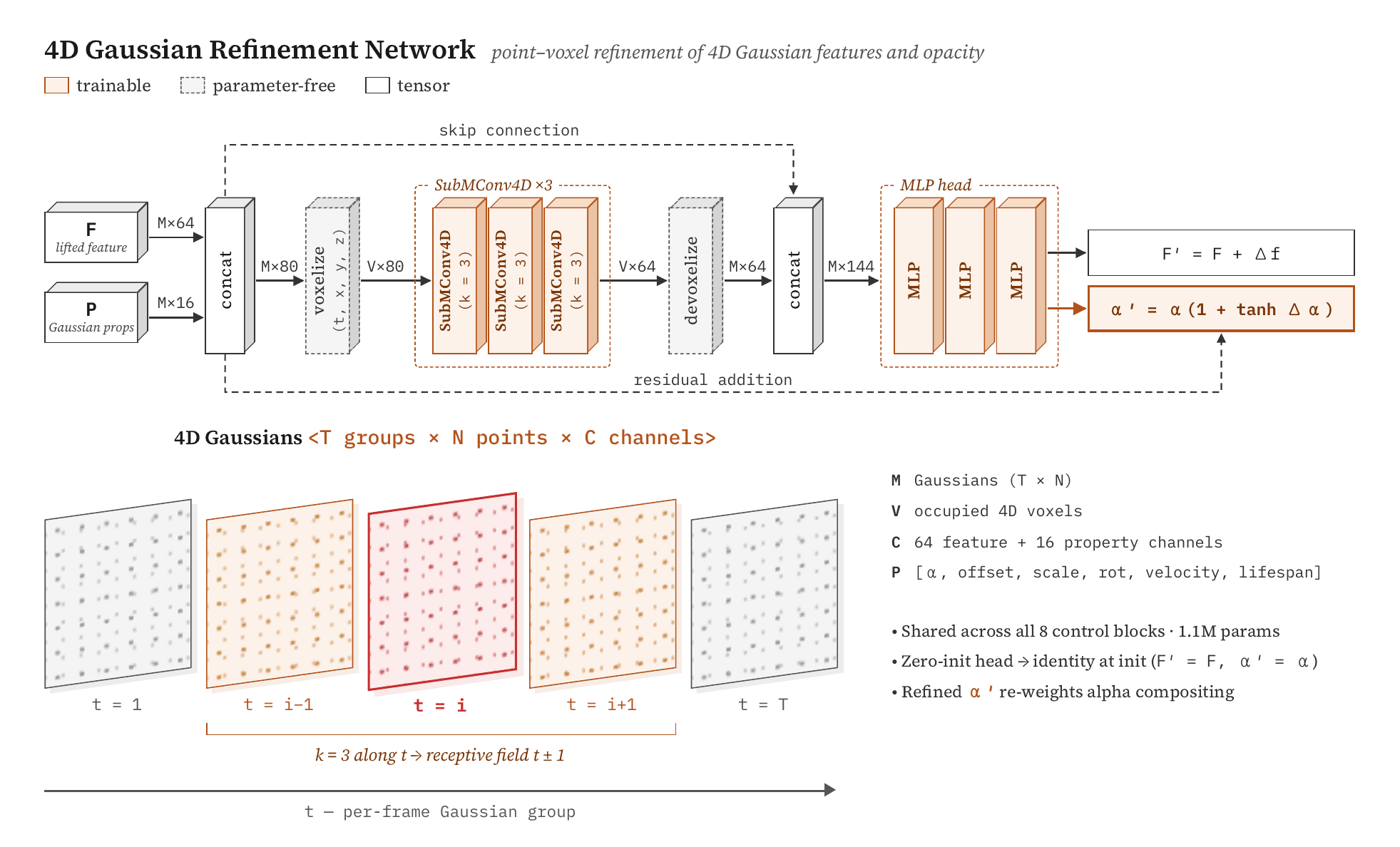}
\vspace{-4mm}
\caption{\textbf{4D Gaussian refinement.}
Each of the $M$ Gaussians carries its uplifted feature $\mathbf F$ (64 channels)
and 16 prior properties $\mathbf P$ (Table~\ref{tab:supp_gs_properties}).
The inputs are averaged into the $V$ occupied sites of a sparse 4D grid indexed by
timestamp group and voxelized position, processed by three submanifold 4D
convolutions~\citep{choy20194d}, and gathered back to each Gaussian, where a skip
connection concatenates them with the Gaussian's own input ($M\times144$). A pointwise
MLP head then predicts a feature residual $\Delta\mathbf f$ and an opacity update
$\Delta\alpha$, giving $\mathbf F'=\mathbf F+\Delta\mathbf f$ and
$\alpha'=\alpha(1+\tanh\Delta\alpha)$.}
\label{fig:supp_gs_refinement}
\end{figure*}

\newpara{Gaussian input attributes.}
For each Gaussian, the refinement network (Fig.~\ref{fig:supp_gs_refinement}) concatenates the
uplifted 64-channel feature with the 16 properties in Table~\ref{tab:supp_gs_properties}. Let $\boldsymbol\sigma$ be
the per-axis standard deviation of the Gaussian centers in a scene and
$\bar\sigma$ its mean.
\begin{table}[t]\centering\small
\caption{\textbf{Gaussian properties.} The refinement network receives these properties for each Gaussian.}
\label{tab:supp_gs_properties}
\vspace{-3mm}
\begin{tabular}{@{}p{.20\linewidth}p{.10\linewidth}p{\dimexpr.70\linewidth-4\tabcolsep\relax}@{}}\toprule
Property & Width & Parameterization\\\midrule
Opacity & 1 & Opacity of the prior.\\
Subvoxel offset & 3 & Offset from the voxel center, scaled to $[-1,1]$.\\
Scale & 3 & $\log s-\log\bar\sigma$ per axis.\\
Rotation & 4 & Quaternion with non-negative real part.\\
Motion & 3 & Forward-motion vector of the prior divided by $\bar\sigma$.\\
Temporal support & 2 & $(t-t_{\rm back})/n_{\rm frames}$ and $(t_{\rm forward}-t)/n_{\rm frames}$.\\\bottomrule
\end{tabular}\end{table}
Position and timestamp determine the sparse coordinates, and diffusion-time
information enters through the uplifted features.

\newpara{Sparse coordinates.}
Gaussian centers are normalized as
$\mathbf z=(\mathbf x-\boldsymbol\mu)/\boldsymbol\sigma$ and voxelized on a
$256^3$ grid with voxel width $\sigma_k/32$, covering $\pm4\sigma$ around the
scene center. The temporal coordinate is the index of the Gaussian's timestamp
group. Gaussians that fall into the same 4D site are averaged, and only occupied
sites are stored.

\newpara{Sparse backbone and head.}
Three submanifold 4D convolutions (Table~\ref{tab:supp_sparse_layers}) give a
receptive field of seven sites along each axis. The output is gathered back to
each Gaussian and concatenated with its 80-channel input ($M\times144$), then passed
through a pointwise MLP ($144\to128$, SiLU, $128\to65$) whose first 64 outputs are
feature residuals and whose last output controls opacity. The skip connection
(Fig.~\ref{fig:supp_gs_refinement}) preserves differences between Gaussians in
the same voxel. The last layer is zero-initialized, so refinement starts as the
identity.
\begin{table}[t]\centering\small
\caption{\textbf{Refinement backbone.} Kernel sizes are given in $(t,x,y,z)$ order.}
\label{tab:supp_sparse_layers}
\vspace{-3mm}
\begin{tabular}{@{}p{.25\linewidth}p{.19\linewidth}p{\dimexpr.56\linewidth-4\tabcolsep\relax}@{}}\toprule
Layer & Width & Operator\\\midrule
Convolution 1 & $80\to64$ & Submanifold convolution, $(3,3,3,3)$, SiLU\\
Convolution 2 & $64\to64$ & Submanifold convolution, $(3,3,3,3)$, SiLU\\
Convolution 3 & $64\to64$ & Submanifold convolution, $(3,3,3,3)$\\\bottomrule
\end{tabular}\end{table}

\newpara{Sharing and opacity range.}
One refinement network (1.1M parameters) is shared across the eight GeoDYN blocks. In each
block it receives the features uplifted in that block, and its opacity update is
applied to the prior's opacity rather than accumulated across blocks. Gaussian
positions, shapes, and motion are left unchanged, and the sparse coordinates are
computed once per prior and reused across blocks. The refined opacity lies in
$(0,2\alpha_j)$ and is clipped at 0.99 per Gaussian--pixel contribution during
compositing.

\subsection{Control Routing, Projectors, and Fusion}
\label{sec:supp_routing}\label{sec:supp_modules}\label{sec:supp_fusion}
\newpara{Control branch.}
The control branch receives the clean source-video latents, the text context, and
the backbone's timestep embedding. In GeoDYN (14B), the backbone's current noisy latent, warped back
to the source views, is also added to the patch-embedded source latents before the first control
block (noise-inverse mixing, Sec.~\ref{sec:supp_inference}). Each control block updates the source-aligned
stream, whose output is uplifted, refined, and rendered into a target-aligned
stream; the next block continues from the source-aligned
output. Both streams have 21 latent frames and a $30\times52$ token grid, and
transport operates at $60\times104$ ($r=2$) in GeoDYN (1.3B) and at $120\times208$ ($r=4$)
in GeoDYN (14B).

\newpara{Projection and unprojection.}
Each GeoDYN block has its own projector,
LayerNorm--Linear($1536,256$)--SiLU--Linear($256,256$), where $256=r^2c$ with $r=2$
and $c=64$, and its own unprojector,
LayerNorm--Linear($304,512$)--SiLU--Linear($512,1536$).
At each transport location, the rendered feature (64 channels) is concatenated with
normalized depth (1), binary coverage (1), the Pl\"ucker ray (6), and source
correspondence (4), and folding the $r\times r$ locations of a token yields $76r^2$
channels, which is 304 for $r=2$. In GeoDYN (14B), $r=4$, so the projector outputs
$r^2c=1{,}024$ channels per token and the unprojector receives 1{,}216 channels per token.
The same unprojector is used for source reconstruction and target conditioning.

\newpara{Gated fusion.}
Each fusion module applies eight-head cross-attention with backbone tokens as
queries and target-aligned control tokens as keys and values, both normalized by
LayerNorm. Attention is computed within each latent frame, with 2D rotary position
embeddings. The gate takes the backbone feature and the attention output and applies
Linear($3072,1536$), SiLU, Linear($1536,1$), and tanh, producing one scalar per
token. The final gate layer is zero-initialized so that fusion starts inactive.
Fusion is inserted after each selected backbone block.

\subsection{4D Slicing and Feature Transport}
\label{sec:supp_transport}\label{sec:supp_highres}
Each Gaussian is indexed by its timestamp group and its index within the group. At a
query time, groups are activated by their temporal support, and positions, opacity,
scale, and rotation are evaluated with the prior's motion model; the geometry
itself is not learned. Because features are stored per Gaussian, features uplifted
from the source frames are shared across all target times. Latent frame $k$
corresponds to video frame $4k$. For DL3DV, precomputed static Gaussians are
assigned to the nearest source keyframe with zero motion.

Rasterization returns sparse pixel--Gaussian weights (up to 256 per pixel) rather
than a dense transport matrix, and features are accumulated in FP32. The base
geometry, correspondence, and rays are computed without gradients, while the
compositing weights are recomputed from the refined opacity so that gradients flow
to both the features and the opacity updates. At each target time, GeoDYN renders the
Gaussians of the views selected for that time (Sec.~\ref{sec:supp_gaussview}).

\subsection{Source Correspondence}
\label{sec:supp_source_corr}
To trace each target feature to the source video, GeoDYN renders a soft
source-correspondence map.
Let $\mathbf q_p^{\mathrm{src}}=(\bar\tau_p,\bar u_p,\bar v_p)\in[-1,1]^3$
denote the normalized space--time coordinate of source location $p$, and
$W_{pj}^{\mathrm{src}}$ its base-prior rendering weight for Gaussian $j$.
Each Gaussian is assigned the weighted-average source coordinate
\begin{equation}
\begin{gathered}
    d_j = \sum_p W^{\mathrm{src}}_{pj},
    \\
    \bar{\mathbf q}_j
    =
    \begin{cases}
    \frac{\sum_p W^{\mathrm{src}}_{pj}\mathbf q_p^{\mathrm{src}}}{d_j},
    & d_j>0,\\
    \mathbf 0, & \text{otherwise},
    \end{cases}
\end{gathered}
\label{eq:source_correspondence}
\end{equation}
which is rendered into the target view using the base-prior target weights:
\begin{equation}
\begin{gathered}
    s_p
    =
    \sum_j W^{\mathrm{tar}}_{pj}\mathbb{1}[d_j>0],
    \\
    \mathbf Q_{\mathrm{tar},p}
    =
    \left[
        \frac{
            \sum_j W^{\mathrm{tar}}_{pj}
            \mathbb{1}[d_j>0]\bar{\mathbf q}_j
        }{s_p}
        \,;\,
        s_p
    \right],
\end{gathered}
\label{eq:target_correspondence}
\end{equation}
with the coordinate term set to zero when $s_p=0$. $\mathbf Q_{\mathrm{tar},p}$ thus encodes the
corresponding source space--time location and its support, and it is shared across GeoDYN blocks.

\subsection{Camera Conventions and Descriptors}
\label{sec:supp_alignment}\label{sec:supp_correspondence}
\newpara{Intrinsics.}
Intrinsics are mapped from the WorldMirror image plane to the feature plane as
\begin{equation}
\mathbf K_{\mathrm f}=\mathbf S_{\mathrm f}\mathbf A_{\mathrm{vae}}
\mathbf A_{\mathrm{wm}}^{-1}\mathbf K_{\mathrm{wm}},
\label{eq:supp_intrinsics}
\end{equation}
where $\mathbf A_{\mathrm{wm}}$ and $\mathbf A_{\mathrm{vae}}$ are the image
transforms of the two inputs and $\mathbf S_{\mathrm f}$ is the feature-grid
scaling. For $832\times480$ input, WorldMirror resizes to $582\times336$ and
center-crops to $560\times336$. Rays pass through pixel centers.

\newpara{Descriptors.}
Cameras follow the OpenCV convention, and world units follow the scale of the
reconstructed scene. Source correspondence coordinates are the source frame index
and pixel location normalized to $[-1,1]$, so a target view can refer back to any
source time, including in reversed or repeated order. The fourth correspondence
channel is the accumulated prior weight of source-observed Gaussians. Depth is the
composited camera depth, normalized by its 98th percentile and clipped to $[0,1]$.
The coverage descriptor thresholds the rendered alpha at 0.05. The Pl\"ucker
channels contain the ray direction and moment.

\subsection{Source Objective}
\label{sec:supp_objective}
Source reconstruction shares the descriptor channels and block-specific
unprojector with the target path, and its loss (Eq.~\eqref{eq:source_loss}) is computed in FP32
and used only during training. The diffusion objective is flow
matching~\citep{lipman2023flow,esser2024scaling} with a timestep shift of 5, and text dropout is 0.1.

\section{Training, Inference, and Parameters}
\label{sec:supp_training}
\subsection{Data and Training Stages}
\label{sec:supp_data}
\newpara{GeoDYN (1.3B).}
GeoDYN (1.3B) is trained for 32K steps in two stages. Stage~1 (steps 0--15K) uses
Cam$\times$Time and SpatialVID, and Stage~2 (steps 15K--32K) continues on six datasets in three
phases with different mixtures (Table~\ref{tab:supp_data_recipe}).
\begin{table*}[t]\centering\small
\caption{\textbf{Training data of GeoDYN (1.3B).} The table lists the training datasets and their sampling weights in percent for each stage.}
\label{tab:supp_data_recipe}
\vspace{-3mm}
\begin{tabular}{@{}lrrrrr@{}}\toprule
Dataset & Units & Stage 1 & Stage 2a & Stage 2b & Stage 2c\\\midrule
Cam$\times$Time~\citep{huang2025spacetimepilot} & 51,708 pairs & 33 & 15 & 15 & 15\\
SpatialVID~\citep{wang2026spatialvid} & 99,799 clips & 67 & 22 & 15 & 35\\
Ego-Exo4D~\citep{grauman2024ego} & 8,614 pairs & -- & 12 & 20 & --\\
DL3DV~\citep{ling2024dl3dv} & 20,712 pairs & -- & 18 & 15 & 10\\
Stereo4D~\citep{jin2025stereo4d} & 70,515 clips & -- & 18 & 10 & 40\\
BlenderProc~\citep{Denninger2023} (synthetic) & 23,880 pairs & -- & 15 & 25 & --\\\bottomrule
\end{tabular}\\[2pt]
{\footnotesize Stage 2a covers steps 15K to 19K, Stage 2b covers steps 19K to 26K, and Stage 2c covers steps 26K to 32K. Stage 1 uses 97,999 of the SpatialVID clips.}
\end{table*}
Cam$\times$Time provides 417 training scenes with both same-trajectory and
cross-trajectory pairs. For SpatialVID and Stereo4D, where source and target
coincide, we degrade the reconstructed prior (random culling and occlusion) so that the model learns to handle incomplete geometry; the degradation
is strengthened in Stage 2c. Ego-Exo4D pairs are used in both directions, and DL3DV
uses precomputed 3D Gaussians. Training priors use 11--21 context views, and
evaluation uses 21. Within each frame, GeoDYN keeps one in four of the per-pixel WorldMirror Gaussians
(index stride four) in training and evaluation, with all frames retained, whereas NeoVerse renders the
full set.

\newpara{GeoDYN (14B).}
GeoDYN (14B) is trained for 39K steps in two stages (Table~\ref{tab:supp_data_recipe_14b}).
Steps 0--20K use Cam$\times$Time, SpatialVID, and Stereo4D. Steps 20K--39K add
MultiCamVideo~\citep{bai2025recammaster} and DL3DV, sampling all five equally.

Cam$\times$Time provides 1,668 training trajectories (417 scenes with four trajectories each), from
which we form source--target pairs on the same trajectory and across trajectories, with source,
backward, zigzag, slow-motion, fast-motion, and bullet-time targets. From step 29K, we use a revised
set of pairs in which bullet-time targets freeze time at fixed instants and fast-motion targets are
removed.

MultiCamVideo~\citep{bai2025recammaster} provides 13.6K dynamic scenes rendered with Unreal Engine 5, each captured by
10 synchronized cameras. We select four cameras per scene by farthest-point sampling of the camera
positions and use ordered camera pairs whose mean viewing directions differ by 10--60$^\circ$ as
source--target pairs at the same time (140,650 pairs from 13,557 scenes). DL3DV pairs come from
6,484 scenes. The last column of Table~\ref{tab:supp_data_recipe_14b} gives the source of the camera
parameters for each dataset, and Table~\ref{tab:supp_optimization} compares the optimization
settings of the two models.
\begin{table*}[t]\centering\small
\caption{\textbf{Training data of GeoDYN (14B).} The table lists the training datasets and their sampling weights in percent for the two stages.}
\label{tab:supp_data_recipe_14b}
\vspace{-3mm}
\begin{tabular}{@{}llrrrl@{}}\toprule
Dataset & Unit & Count & 0--20K & 20K--39K & Cameras\\\midrule
Cam$\times$Time~\citep{huang2025spacetimepilot} (until 29K) & source--target pairs & 51,708 & 20 & \multirow{2}{*}{20$^{\ast}$} & WorldMirror\\
Cam$\times$Time, revised pairs (from 29K) & source--target pairs & 46,900 & -- & & WorldMirror\\
SpatialVID~\citep{wang2026spatialvid} & clips (source = target) & 99,799 & 40 & 20 & dataset annotation\\
Stereo4D~\citep{jin2025stereo4d} & clips (source = target) & 70,515 & 40 & 20 & WorldMirror\\
MultiCamVideo~\citep{bai2025recammaster} & cross-view pairs & 140,650 & -- & 20 & ground truth\\
DL3DV~\citep{ling2024dl3dv} & pairs & 19,452 & -- & 20 & COLMAP\\\bottomrule
\end{tabular}\\[2pt]
{\footnotesize $^{\ast}$The Cam$\times$Time share uses the original pairs until step 29K and the revised pairs afterwards.}
\end{table*}

\newpara{Data separation.}
All 50 SpatialVID evaluation videos come from a 200-video holdout that is excluded
from training. Of the 2,000 SpatialVID clips held out at first, the other 1,800, which were never used
for validation, join the training set in Stage~2 of GeoDYN (1.3B) and in GeoDYN (14B) (99,799 clips,
against 97,999 in Stage~1 and for NeoVerse (1.3B)). The 31 Cam$\times$Time evaluation scenes are
disjoint from the 417 training scenes. DynPose and BlenderObj are not used for training; the BlenderProc data of
GeoDYN (1.3B) is a separate set, and GeoDYN (14B), which Tab.~\ref{tab:category} evaluates on BlenderObj, uses no
BlenderProc data.

\begin{table*}[t]\centering\small
\caption{\textbf{Optimization settings of GeoDYN (1.3B) and GeoDYN (14B).} An entry of Same means the setting of GeoDYN (1.3B).}
\label{tab:supp_optimization}
\vspace{-3mm}
\begin{tabular}{@{}p{\dimexpr.16\linewidth-\tabcolsep\relax}p{\dimexpr.42\linewidth-2\tabcolsep\relax}p{\dimexpr.42\linewidth-\tabcolsep\relax}@{}}\toprule
Setting & GeoDYN (1.3B) & GeoDYN (14B)\\\midrule
Hardware and batch & Four H200 GPUs; effective batch size 16 (4 per GPU). & Four H200 GPUs; effective batch size 16 (1 per GPU with 4 accumulation steps).\\
Optimizer & AdamW, $\beta=(0.9,0.999)$, weight decay $10^{-2}$. & Same.\\
Learning rate & $10^{-5}$ for modules initialized from VACE and $10^{-4}$ for new modules. & Same.\\
Schedule & 300 warmup steps, and 75 again when Stage~2 starts at 15K; cosine decay, restarted at 26K and ending at $0.1\times$ at 32K. & 500 warmup steps, then a constant learning rate until 39K.\\
Gradient clipping & Norm 1.0. & Norm 10, with rescaling of gradient spikes.\\
Precision & BF16 mixed precision; refinement and feature transport in FP32. & BF16 stochastic rounding from 8K steps.\\
Training time & About 101\,h for Stage~1 and 222\,h for Stage~2 (about 1,300 GPU hours). & About 753\,h (about 3,000 GPU hours).\\
Initialization & Control block $i$ is initialized from VACE~\citep{jiang2025vace} block $2i$; the gate and refinement head are zero-initialized. & Control block weights are initialized from VACE-14B.\\
Frozen modules & Diffusion backbone, VAE, text encoder, and WorldMirror. & Same.\\\bottomrule
\end{tabular}\end{table*}

\subsection{Models Used for Each Result}
\label{sec:supp_checkpoints}
GeoDYN (14B) is the final model after 39K steps in every result. GeoDYN (1.3B) is the 15K-step model
at the end of Stage~1 in the matched comparison (Tab.~\ref{tab:controlled} and
Table~\ref{tab:supp_region_psnr}), and Fig.~\ref{fig:coverage} uses the final 32K-step model. The
component ablation and the temporal analysis (Sec.~\ref{sec:supp_temporal}) use variants trained for
8K steps on Cam$\times$Time (Sec.~\ref{sec:supp_ablation_settings}), and the NeoVerse (1.3B)
re-implementation is trained for 15K steps (Sec.~\ref{app:reimpl}). Sec.~\ref{sec:supp_wrong_geometry} also compares the final GeoDYN (1.3B)
with NeoVerse (1.3B) after 20K steps. The videos on the project page use GeoDYN (14B).
For the baselines, we use the officially released checkpoints: BulletTime with
CogVideoX1.5-5B, SpaceTimePilot, ReCamMaster, GEN3C, TrajectoryCrafter with
CogVideoX-Fun-5B, Vista4D with Wan2.1-14B, and NeoVerse (14B). Code and
checkpoints will be released upon publication.

\subsection{Inference}
\label{sec:supp_inference}
GeoDYN (1.3B) samples with 50 flow-matching steps and no classifier-free guidance, generating 81
frames at $480\times832$, and uplifts features onto the Gaussians of 21 context views
(Sec.~\ref{sec:supp_gaussview}). The NeoVerse (1.3B) re-implementation uses the same number of steps
and resolution, and both models reconstruct the WorldMirror prior from all 81 source frames.
Following NeoVerse~\citep{yang2026neoverse}, GeoDYN (14B) and NeoVerse (14B) instead use 4 steps
distilled with LightX2V~\citep{lightx2v2025}, and GeoDYN (14B) uses a classifier-free guidance
scale of 1.0 and the target view selection (Sec.~\ref{sec:supp_gaussview}). Time in
Tab.~\ref{tab:mono} is the mean wall-clock generation time per output frame, measured for every
method under the same conditions on a single NVIDIA RTX A6000 GPU at a generation resolution of
$336\times560$. Because the methods use different numbers of denoising steps and generate different
numbers of frames, the time per frame compares their generation cost more directly than the time per
step.

\newpara{Noise-inverse mixing.}
In GeoDYN (14B), at every sampling step, the current noisy latent of the backbone,
$\mathbf x_t=(1-\sigma)\mathbf x_0+\sigma\boldsymbol\epsilon$ with $\sigma=t/1000$, is warped from the
target trajectory back to the source views. The warp follows the inverse of the geometric transport,
a correspondence from the target cameras to the source keyframes that is built once per sample from
the same WorldMirror Gaussians, without optical flow. Since a weighted-average warp would shrink the
noise variance, we use the noise-warping operator of Go-with-the-Flow~\citep{burgert2025gowiththeflow}:
many-to-one contributions are combined as $\sum_k w_k\boldsymbol\epsilon_k/\sqrt{\sum_k w_k^2}$,
one-to-many copies are redrawn as independent Gaussian samples, and source positions without a
correspondence receive fresh noise $\sigma\boldsymbol\epsilon'$, so the noise variance stays
$\sigma^2$ everywhere. The warped latent is patch-embedded with the frozen patch embedding of the
backbone and added, with weight 1 and no learned parameters, to the input tokens of the control
branch, the patch-embedded clean source latents, before the first control block. This follows
VACE~\citep{jiang2025vace}, which adds the noisy latent of the backbone to the control input, except
that GeoDYN first aligns it with the source views. The noise of the backbone itself is not modified,
and GeoDYN (14B) uses this input in both training and inference.

\subsection{Baseline Evaluation}
\label{sec:supp_baseline_eval}
All methods run through one evaluation harness with their public checkpoints and released inference
code. Adapters convert the inputs into the format of each method, the three point-cloud methods share
one geometry estimator (Geometry below), and Table~\ref{tab:supp_baselines} lists the settings.

\newpara{Common inputs.}
Each case provides the same inputs to every method:
\begin{itemize}
\item an 81-frame, 30\,fps, $832\times480$ source video;
\item one caption;
\item the source and requested camera trajectories, as OpenCV camera-to-world matrices;
\item the requested scene time $\tau_j$ of every output frame $j$, in source-frame units.
\end{itemize}
SpatialVID, Cam$\times$Time, and BlenderObj clips natively have 81 frames, and DynPose sources
(83--256 frames) are uniformly subsampled to 81 frames for all methods. On spatial-control
benchmarks, $\tau_j=j$; on Cam$\times$Time and BlenderObj, $\tau_j$ may decrease, repeat, or be
fractional.

\newpara{Output resolution and frame count.}
All metrics are computed on 81 frames at $832\times480$. Outputs of a different size are resized
with a Lanczos filter and are not cropped; where the working resolution of a method has a different
aspect ratio, this rescales the width by less than 5\%. BulletTime, SpaceTimePilot, ReCamMaster, and
NeoVerse generate 81 frames, so output frame $j$ is compared with reference frame $j$ without
temporal resampling. Every baseline that enters a ground-truth metric (PSNR, SSIM, and LPIPS on
Cam$\times$Time and BlenderObj) is one of them, so no frame resampling affects these numbers.

TrajectoryCrafter and Vista4D generate 49 frames, and native frame $k$ is rendered for source frame
$s_k=\mathrm{round}(80k/48)$ with the requested camera of that frame. Output position $j$ takes
native frame $\mathrm{round}(48j/80)$, by frame repetition and without interpolation, so 49 of the 81
frames show exactly the requested camera and the other 32 are one frame (1/30\,s) early or late.
GEN3C is conditioned on the same 49 reconstructed frames, mapped to 81 positions in the same way; it
generates a fixed 121-frame chunk for these 81 cameras followed by 40 copies of the last camera, and
we keep the first 81 frames. These three methods appear only in the spatial-control comparison of
Tab.~\ref{tab:mono}, which has no ground-truth video, and there a one-frame offset changes the
requested pose by at most 1/80 of the trajectory, which is $0.19^\circ$ for the $15^\circ$ rotations.

\newpara{Camera and time inputs.}
Methods that take camera poses directly receive them relative to the first source camera:
\begin{itemize}
\item \textbf{ReCamMaster} receives the requested camera relative to the first source frame, at
frames $0,4,\dots,80$.
\item \textbf{SpaceTimePilot} receives the source and requested cameras in the same way, with both
translations divided by the largest source translation unless that translation is below 0.01.
\item \textbf{BulletTime} receives them converted to its Blender camera basis, with the first source
and target intrinsics for its Pl\"ucker rays; its loader divides translations by 10 only when the
first requested camera is farther than 20 units from the origin.
\end{itemize}
Methods that reconstruct the scene (NeoVerse, TrajectoryCrafter, GEN3C, and Vista4D) render in the
gauge of their own reconstruction. For these methods, we apply the requested change of each frame,
$[\mathbf R^{\rm rel}_j\mid\mathbf t^{\rm rel}_j]=(\mathbf P^{\rm src}_j)^{-1}\mathbf P^{\rm desired}_j$
with the camera notation of Sec.~\ref{sec:supp_queries}, to the estimate $\hat{\mathbf P}^{\rm src}_j$
of the source camera made by the method:
\[
\mathbf T_j=\hat{\mathbf P}^{\rm src}_j\,[\mathbf R^{\rm rel}_j\mid s\,\mathbf t^{\rm rel}_j],
\]
where $s$ is the scale of a Sim(3) fit from the dataset source trajectory to $\hat{\mathbf P}^{\rm src}$.
GeoDYN applies the same rule to its WorldMirror estimate of the source cameras, so on Cam$\times$Time,
where the requested and source cameras coincide, it receives no ground-truth pose; there, NeoVerse
instead maps the ground-truth target cameras to its gauge with the same fit. The intrinsics are each
method's estimate:
\begin{itemize}
\item \textbf{NeoVerse:} the per-frame intrinsics of WorldMirror, sampled at $\tau_j$.
\item \textbf{Vista4D and GEN3C:} the per-frame intrinsics of Depth Anything~3~\citep{lin2025depthanything3} (DA3; see Geometry below).
\item \textbf{TrajectoryCrafter:} the first-frame intrinsics of DA3.
\end{itemize}
Time control is given as follows:
\begin{itemize}
\item \textbf{SpaceTimePilot} receives $\tau_j$ as its target time indices.
\item \textbf{NeoVerse} rasterizes its 4D reconstruction at $\tau_j$.
\item \textbf{BulletTime} receives $\tau_j/30$\,s.
\item \textbf{ReCamMaster, TrajectoryCrafter, GEN3C, and Vista4D} have no time input and are evaluated
only with $\tau_j=j$.
\end{itemize}
GeoDYN receives the same prepared inputs.

\newpara{Geometry.}
NeoVerse uses its WorldMirror reconstructor on all 81 source frames; on BlenderObj, NeoVerse and GeoDYN
give WorldMirror the ground-truth intrinsics and depth of the source frames as prior
(Sec.~\ref{sec:supp_blenderobj}). For the three point-cloud methods, we replace the default estimators
with one shared estimator, so that they differ only in how they render and refine: DA3 (DA3-LARGE-1.1),
run on 49 uniformly sampled source frames at $384\times672$, provides depth, source cameras, and
intrinsics.
\begin{itemize}
\item \textbf{TrajectoryCrafter} warps the source with this depth along the full per-frame target path;
by default, it would use DepthCrafter~\citep{hu2025depthcrafter} depth and a fixed anchor camera.
\item \textbf{GEN3C} seeds its multi-frame Cache4D with this RGB-D; by default, it would use a
single-image MoGe~\citep{wang2025moge} estimate.
\item \textbf{Vista4D} builds its point cloud with its own preprocessing in DA3 mode (its default is
Pi3X, the updated release of $\pi^3$~\citep{wang2026pi}), with dynamic masks from
SAM~3~\citep{carion2026sam3} and sky masks from DA3.
\end{itemize}
The other three methods take no explicit geometry.

\newpara{Prompts.}
Each case gives all methods the same caption:
\begin{itemize}
\item \textbf{SpatialVID and DynPose:} the caption distributed with the dataset.
\item \textbf{Cam$\times$Time:} a scene description followed by the camera and time sentences of the
clip; paired cases use the caption of the target clip.
\item \textbf{BlenderObj:} the scene caption written by Qwen3-VL-8B-Instruct followed by the description
of the camera path and the sentence for the temporal pattern (Sec.~\ref{sec:supp_blenderobj}).
\end{itemize}
TrajectoryCrafter appends the quality phrase of its released code to the caption, GEN3C runs
without prompt upsampling, and negative prompts are each method's default.

\newpara{Sampling.}
Each method uses its released sampler, number of steps, and guidance scale, with one sample per case
and a fixed seed (Table~\ref{tab:supp_baselines}).

\begin{table*}[t]
\centering
\footnotesize
\setlength{\tabcolsep}{3.5pt}
\caption{\textbf{Baseline settings.} Native gives the output that each method generates; all outputs are mapped to 81 frames at $832\times480$ as described in Sec.~\ref{sec:supp_baseline_eval}. In the camera column, $\hat{\mathbf P}\cdot\Delta$ applies the requested per-frame camera change to the source-camera estimate of the method, with the translation scaled by the dataset-to-estimate Sim(3) scale. Every method receives the same caption per case.}
\label{tab:supp_baselines}
\vspace{-3mm}
\begin{tabularx}{\textwidth}{@{}>{\raggedright\arraybackslash}p{0.12\textwidth}>{\raggedright\arraybackslash}p{0.15\textwidth}>{\raggedright\arraybackslash}p{0.14\textwidth}>{\raggedright\arraybackslash}X>{\raggedright\arraybackslash}X>{\raggedright\arraybackslash}p{0.09\textwidth}@{}}
\toprule
Method & Checkpoint (backbone) & Native $\rightarrow$ evaluation & Camera / time input & Geometry & Steps / CFG / seed\\\midrule
ReCamMaster & step 20K (Wan2.1-1.3B) & $81\times480\times832$, as is & target relative to the first source frame, frames $0,4,\dots,80$; no time input & none & 50 / 5.0 / 0\\
TrajectoryCrafter & TrajectoryCrafter (CogVideoX-Fun-5B-InP) & $49\times384\times672$; frame repetition to 81 & $\hat{\mathbf P}\cdot\Delta$ on DA3 cameras, 49 frames; no time input & DA3-LARGE-1.1 depth (default: DepthCrafter) & 50 / 6.0 / 0\\
GEN3C & GEN3C-Cosmos-7B$^{\ast}$ (Cosmos 7B) & $121\times704\times1280$; first 81 frames & $\hat{\mathbf P}\cdot\Delta$ on DA3 cameras, 49 frames mapped to 81 and 40 endpoint copies; no time input & DA3-LARGE-1.1 RGB-D in Cache4D (default: MoGe) & 35 / 1.0$^{\ast}$ / 0\\
Vista4D & 384p49, step 30K (Wan2.1-14B) & $49\times384\times672$; frame repetition to 81 & $\hat{\mathbf P}\cdot\Delta$ on DA3 reconstruction cameras; no time input & DA3-LARGE-1.1 point cloud (default: Pi3X) & 50 / 5.0 / 0\\
BulletTime & BulletTime (CogVideoX1.5-5B) & $81\times384\times640$, resized & first-source gauge in the Blender basis; time $\tau_j/30$\,s & none & 50 / 6.0 / 666\\
SpaceTimePilot & 1.3B v1 (Wan2.1-1.3B) & $81\times480\times832$, as is & first-source gauge, divided by the largest source translation, frames $0,4,\dots,80$; time indices $\tau_j$ & none & 20 / 5.0 / 0\\
NeoVerse & 14B and distilled LoRA (Wan2.1-14B) & $81\times336\times560$, resized & $\hat{\mathbf P}\cdot\Delta$ on WorldMirror cameras (Cam$\times$Time: ground-truth target in the WorldMirror gauge); render time $\tau_j$ & WorldMirror (own); BlenderObj: ground-truth $K$ and depth as prior & 4 / 1.0 / 0\\\bottomrule
\end{tabularx}\\[2pt]
{\footnotesize $^{\ast}$Default of the released GEN3C code.}
\end{table*}

\subsection{Parameters}
\label{sec:supp_efficiency}
Table~\ref{tab:supp_parameter_breakdown} lists the trainable parameters of GeoDYN (1.3B).
Together with the frozen DiT backbone, the model has 1.92B parameters; as in
Tab.~\ref{tab:mono}, the frozen VAE and text encoder are not counted. The Gaussian refinement network
accounts for only 0.2\% of the trainable parameters. GeoDYN (14B) has 18.54B parameters: a
14.29B backbone and 4.25B control modules.
\begin{table}[t]\centering\small
\caption{\textbf{Trainable parameters of GeoDYN (1.3B).} The frozen backbone, VAE, and text encoder are not included.}
\label{tab:supp_parameter_breakdown}
\vspace{-3mm}
\begin{tabular}{@{}lr@{}}\toprule
Component & Parameters\\\midrule
Input patch embedding & 0.10M\\
Input linear projection & 2.36M\\
Eight control blocks & 371.53M\\
Eight projectors & 3.70M\\
Eight unprojectors & 7.56M\\
Eight adaptive fusion modules & 113.28M\\
Shared Gaussian refinement network & 1.11M\\\midrule
Total & 499.63M\\\bottomrule
\end{tabular}\end{table}
Our implementation builds on PyTorch, spconv~\citep{spconv2022},
FlashAttention~\citep{dao2022flashattention,dao2023flashattention2}, and
Accelerate~\citep{accelerate}.

\section{Benchmark and Evaluation Details}
\label{sec:supp_benchmarks}
\subsection{Benchmarks}
\label{sec:supp_benchmark_sets}
For temporal control, Cam$\times$Time~\citep{huang2025spacetimepilot} contains 31
evaluation scenes with six temporal-control queries each (186 clips), whose camera path is that of the
source video, and provides ground-truth target videos. For spatial control on SpatialVID and
DynPose~\citep{rockwell2025dynpose}, we select 50 source videos each and apply six camera
trajectories per video (300 clips per dataset). Using only the source videos, we rank the candidates,
the 200-video SpatialVID holdout (Sec.~\ref{sec:supp_data}) and the DynPose videos, by their fraction
of dynamic pixels (Sec.~\ref{sec:supp_motion}) and select videos at evenly spaced ranks from the upper
half, so that the benchmarks emphasize dynamic content. Table~\ref{tab:supp_benchmarks} summarizes the
four evaluation sets.
\begin{table}[t]\centering\footnotesize
\caption{\textbf{Evaluation sets.} The dynamic-pixel fraction is computed per source video
(Sec.~\ref{sec:supp_motion}), and the weak-prior fraction per case as the share of target pixels where
the accumulated alpha of the WorldMirror prior is below 0.1, averaged over frames
(Sec.~\ref{app:coverage}); on BlenderObj, the prior uses ground-truth intrinsics and depth, as in
Tab.~\ref{tab:category}. Entries give the median and, below, the range.}
\label{tab:supp_benchmarks}
\vspace{-3mm}
\setlength{\tabcolsep}{3pt}
\begin{tabularx}{\linewidth}{@{}>{\raggedright\arraybackslash}Xccccc@{}}\toprule
Benchmark & Control & \makecell{Videos /\\cases} & \makecell{Ground\\truth} & \makecell{Dynamic\\pixels (\%)} & \makecell{Weak-prior\\pixels (\%)}\\\midrule
Cam$\times$Time & Temporal & 31 / 186 & \cmark & \makecell{2.8\\ {[}0.7, 19.3{]}} & \makecell{12.6\\ {[}0.6, 65.4{]}}\\
SpatialVID & Spatial & 50 / 300 & \xmark & \makecell{10.6\\ {[}5.4, 38.8{]}} & \makecell{8.7\\ {[}0.7, 89.8{]}}\\
DynPose & Spatial & 50 / 300 & \xmark & \makecell{17.4\\ {[}10.7, 36.6{]}} & \makecell{7.9\\ {[}0.3, 43.1{]}}\\
BlenderObj & Both & 100 / 600 & \cmark & \makecell{4.1\\ {[}0.1, 11.5{]}} & \makecell{40.5\\ {[}9.6, 69.8{]}}\\\bottomrule
\end{tabularx}
\end{table}

\subsection{BlenderObj Benchmark}
\label{sec:supp_blenderobj}
\begin{figure*}[t]
\centering
\includegraphics[width=\linewidth]{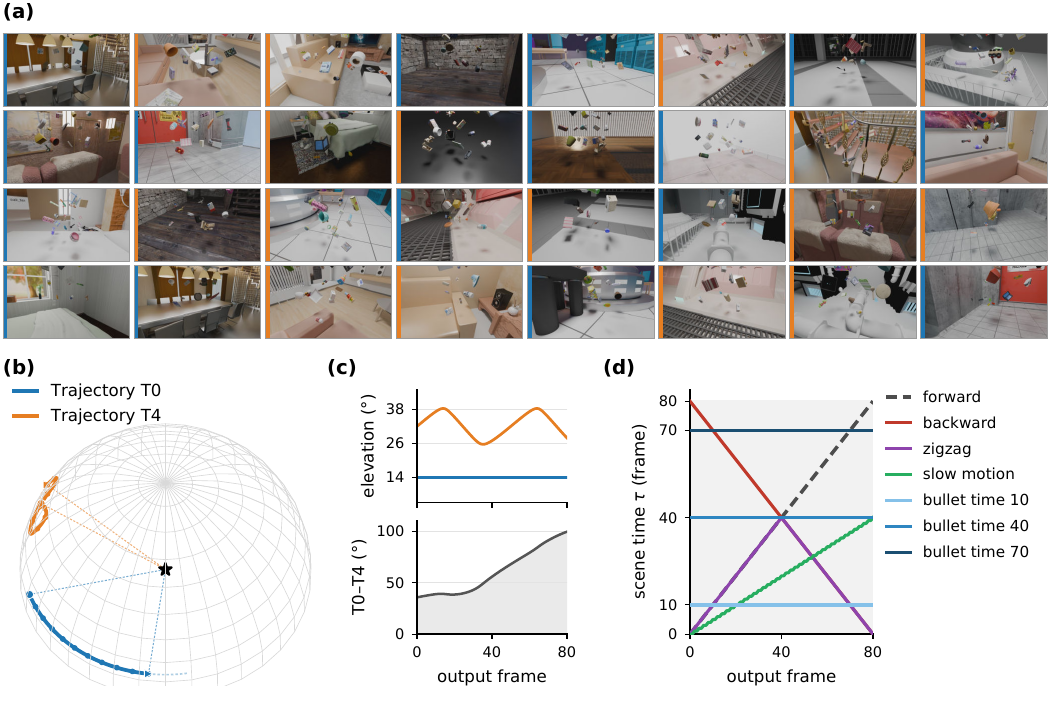}
\vspace{-4mm}
\caption{\textbf{Overview of BlenderObj.} Panel~\textbf{(a)} shows 32 of the 50 scenes, which cover all 14 static backgrounds, at output frame 50, and the strip at the left edge of each image marks its camera arc, blue for T0 and orange for T4. Panels~\textbf{(b)} and~\textbf{(c)} use scene 12. Panel~\textbf{(b)} shows the capture rig, in which each arc has 100 static cameras on a sphere around the look-at point ($\star$). A video uses the 81 cameras on the solid part of each arc, from the first camera (\textbullet) to the last ($\blacktriangleright$), and the dotted lines from these two cameras are lines of sight. Panel~\textbf{(c)} plots the camera elevation along a video in its upper part and, in its lower part, the angle between the T0 and T4 viewing directions at the same output frame. Panel~\textbf{(d)} plots the scene time $\tau$ shown at each output frame for the seven temporal patterns, and the shaded band marks the range observed by the forward source video.}
\label{fig:blenderobj_overview}
\end{figure*}

\begin{figure*}[t]
\centering
\includegraphics[width=\linewidth]{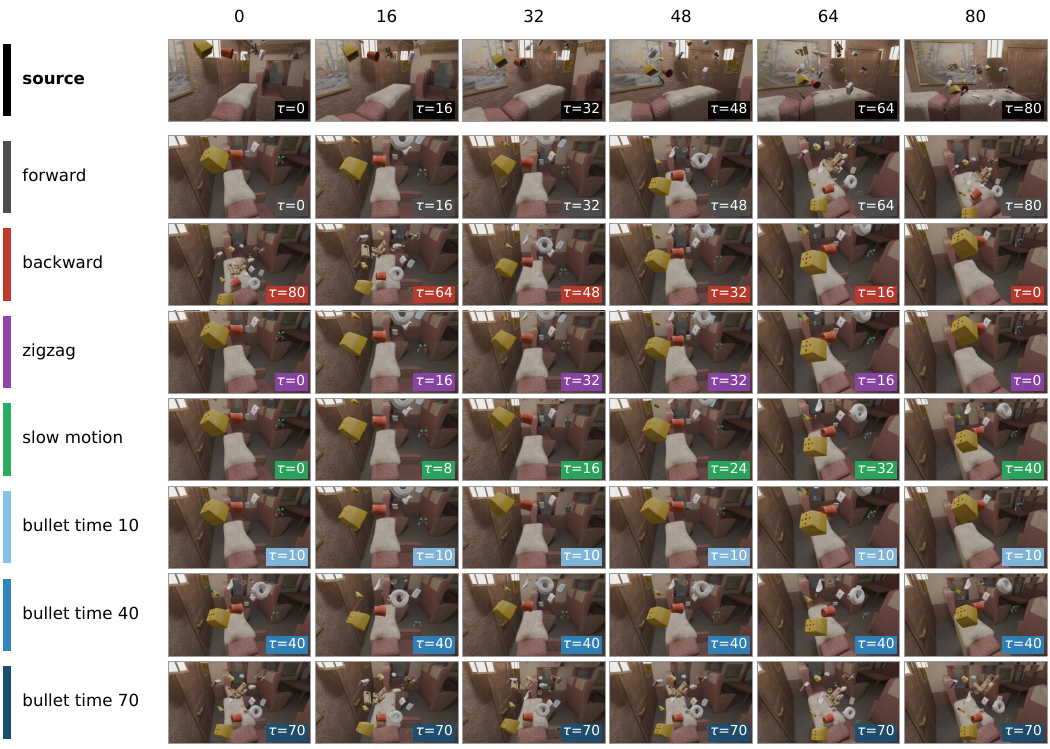}
\vspace{-4mm}
\caption{\textbf{Configurations of BlenderObj for scene 12.} The top row shows the forward source video on the T0 arc, and each row below shows the target video on the T4 arc under one temporal pattern at output frames 0, 16, 32, 48, 64, and 80. The badge on each image gives its scene time $\tau$. The forward row is the view-only case, and the other rows change both the camera and the scene time.}
\label{fig:blenderobj_configurations}
\end{figure*}

\begin{table}[t]
\centering
\footnotesize
\setlength{\tabcolsep}{4pt}
\caption{\textbf{Composition of BlenderObj.} The scene time $\tau$ is measured in rendered frames at 30 frames per second and is listed from the first to the last output frame.}
\label{tab:blenderobj_composition}
\vspace{-3mm}
\begin{tabularx}{\linewidth}{@{}l>{\raggedright\arraybackslash}X@{}}
\toprule
\multicolumn{2}{@{}l}{\textbf{Scenes}} \\
Scenes & 50 on 14 static indoor backgrounds \\
Objects & 10--18 per scene; 733 instances of 383 Google Scanned Objects models \\
Object size & Maximum extent of 0.08--0.24\,m \\
Dynamics & Rigid-body fall under a gravity of $-0.3$\,m/s$^2$; at rest by 5.4--6.0\,s \\
\midrule
\multicolumn{2}{@{}l}{\textbf{Capture}} \\
Arcs & T0 at an elevation of 14$^\circ$; T4, a figure-eight at elevations of 26--38$^\circ$ \\
Cameras & 100 static cameras per arc, 0.75$^\circ$ apart, at a radius of 1.4\,m in most scenes \\
Rendering & Cycles at $832\times480$ and 30 frames per second with a 90$^\circ$ horizontal field of view; 180 frames per camera \\
Video & 81 frames (2.7\,s) from cameras 0--80 of one arc \\
\midrule
\multicolumn{2}{@{}l}{\textbf{Temporal patterns}} \\
Forward (view only) & $\tau$ from 0 to 80 \\
Backward & $\tau$ from 80 to 0 \\
Zigzag & $\tau$ from 0 to 40 and back to 0 \\
Slow motion & $\tau$ from 0 to 40 at half speed \\
Bullet time & $\tau$ fixed at 10, 40, or 70 \\
\midrule
\multicolumn{2}{@{}l}{\textbf{Cases}} \\
Source & Forward video on one arc \\
Pairs & All 100 directed pairs: 50 from T0 to T4 and 50 from T4 to T0 \\
Cases & 700: 100 view-only and 600 view-time cases (100 per pattern) \\
View change & 58.7$^\circ$ mean difference in viewing direction; 1.36\,m mean baseline \\
\bottomrule
\end{tabularx}
\end{table}

\begin{table}[t]
\centering
\footnotesize
\setlength{\tabcolsep}{4pt}
\caption{\textbf{Static backgrounds of BlenderObj.} All backgrounds come from BlendSwap; the table gives the BlendSwap ID, license, and number of scenes of each background.}
\label{tab:blenderobj_backgrounds}
\vspace{-3mm}
\begin{tabularx}{\linewidth}{@{}>{\raggedright\arraybackslash}Xccc@{}}
\toprule
Background & BlendSwap ID & License & Scenes \\
\midrule
Modern living room  & 67465 & CC0 & 7 \\
Living room         & 86344 & CC0 & 6 \\
Bachelor's quarters & 84443 & CC0 & 4 \\
Space hallway       & 87980 & CC0 & 4 \\
Karate dojo         & 92673 & CC0 & 3 \\
Secret laboratory   & 68393 & CC0 & 3 \\
Train compartment   & 85062 & CC0 & 3 \\
Concrete hallway    & 84399 & CC0 & 3 \\
Warm bedroom        & 70652 & CC0 & 2 \\
Living room 2       & 84817 & CC0 & 1 \\
Blacksmith interior & 26466 & CC0 & 4 \\
Laboratory          & 9285  & CC0 & 4 \\
Game room           & 30212 & CC-BY-SA & 3 \\
Dojo                & 30652 & CC0 & 3 \\
\midrule
Total               &       &     & 50 \\
\bottomrule
\end{tabularx}
\end{table}

\newpara{Overview.}
BlenderObj complements Cam$\times$Time~\citep{huang2025spacetimepilot}, whose queries do not cover diverse camera control, with exact ground truth for videos that change both the camera path and the scene time.
In each scene, rigid objects are dropped into a static indoor environment and simulated until they come to rest.
Instead of a single moving camera, 100 static cameras along each of two arcs render the scene, and every camera records the whole simulation.
A video is therefore a path through this grid of cameras and scene times: its $n$-th frame is the image of the $n$-th camera of an arc at the scene time $\tau$ that the temporal pattern assigns to that frame.
Since all cameras observe the same simulation in one metric world frame, every combination of viewpoint and scene time has an exact rendering, which serves as the ground truth.
Table~\ref{tab:blenderobj_composition} summarizes the composition, Fig.~\ref{fig:blenderobj_overview} gives an overview, and Fig.~\ref{fig:blenderobj_configurations} shows one scene in every configuration.
We will release the benchmark.

\newpara{Static backgrounds.}
The 50 scenes are built on 14 indoor Blender environments (Table~\ref{tab:blenderobj_backgrounds} and Fig.~\ref{fig:blenderobj_overview}a): living rooms, a bedroom, a studio apartment, a train compartment, dojos, laboratories, hallways, a blacksmith's workshop, and a game room.
All of them were downloaded from BlendSwap\footnote{\url{https://www.blendswap.com}}; thirteen are released under CC0 and one under CC-BY-SA.
Each background is imported unchanged with its own lights, to which we add a local area light and a point light, and it never moves, so only the objects are dynamic.
For every scene, the objects are dropped onto a horizontal support surface of the background, such as a floor, a table top, a seat, a step, or a bed, which is chosen from a manually verified set of support patches.
The support mesh and all background meshes within 2.5\,m act as passive mesh colliders, so the objects land on and bounce off the actual furniture rather than an invisible ground plane.
Each background hosts one to seven scenes, which differ in the support surface, the objects, and the camera placement.

\newpara{Dynamic objects.}
The objects come from Google Scanned Objects~\citep{downs2022gso}, using the 1{,}033 models of the Kubric conversion~\citep{greff2022kubric}.
Each scene contains 10--18 objects drawn uniformly at random, and each object is rescaled to a maximum extent of 0.08--0.24\,m.
The 50 scenes contain 733 object instances of 383 distinct models, including consumer goods, toys, bottles, cans, cups, shoes, bags, media cases, and action figures.
The objects start on a 0.24\,m grid above the support, stacked in layers from a height of 0.65\,m in steps of 0.30\,m, and fall as rigid bodies under a reduced gravity of $-0.3$\,m/s$^2$ with linear and angular damping of 0.25 and 0.65.
These settings slow down the falls and contacts so that the objects come to rest within the 6\,s simulation, with a median of 5.75\,s, and the 2.7\,s covered by a video therefore show the objects falling and colliding.

\newpara{Cameras and rendering.}
All cameras of a scene look at one point above the support surface.
We use two arcs on a sphere around this point (Fig.~\ref{fig:blenderobj_overview}b and~c): T0, a low arc at a constant elevation of 14$^\circ$, and T4, a spherical figure-eight whose elevation oscillates between 26$^\circ$ and 38$^\circ$.
The radius is 1.4\,m in most scenes and is adjusted to 1.25--1.67\,m where the arc would otherwise come too close to the geometry.
Each arc carries 100 static cameras spaced 0.75$^\circ$ apart, and a video uses cameras 0--80 in order, which cover 60$^\circ$ of the arc in 81 frames.
The azimuth of each arc is fitted per scene so that the whole path keeps a clearance of 20\,cm from the geometry and an unobstructed view of the objects.
The scenes are rendered with Blender Cycles through BlenderProc~\citep{Denninger2023} at $832\times480$ and 30 fps with a 90$^\circ$ horizontal FOV, using up to 32 samples per pixel with adaptive sampling and Intel Open Image Denoise.

\newpara{Temporal patterns.}
A temporal pattern fixes the scene time $\tau$ shown at each output frame, where $\tau$ is measured in rendered frames at 30 frames per second (Fig.~\ref{fig:blenderobj_overview}d and Table~\ref{tab:blenderobj_composition}).
\emph{Forward} plays $\tau$ from 0 to 80, \emph{backward} from 80 to 0, \emph{zigzag} from 0 to 40 and back to 0, and \emph{slow motion} from 0 to 40 at half speed, whereas \emph{bullet time} holds $\tau$ at 10, 40, or 70 while the camera keeps moving.
Every $\tau$ of a target lies in $[0,80]$, the range observed by the forward source video, so no target extrapolates the motion.

\newpara{Pairs and cases.}
A case pairs a forward \emph{source} video on one arc with a \emph{target} video on the other arc under one temporal pattern.
The source and the target share the output-frame index, while the target changes both the camera arc and the scene time (Fig.~\ref{fig:blenderobj_configurations}).
We evaluate both directions in every scene without any selection, which gives 100 directed pairs, 50 from T0 to T4 and 50 from T4 to T0.
The source and target cameras differ in viewing direction by 58.7$^\circ$ on average (30--106$^\circ$ per pair and 12--137$^\circ$ per frame), with a mean baseline of 1.36\,m.
The forward pattern yields 100 \emph{view-only} cases, which test novel view synthesis at matched scene times, and the six other patterns yield 600 \emph{view-time} cases, 100 per pattern.
Tab.~\ref{tab:category} and Table~\ref{tab:supp_temporal} evaluate all 600 view-time cases, grouped by the type of temporal control (Sec.~\ref{app:category}); the view-only cases are not evaluated here, since SpatialVID and DynPose evaluate spatial control.

\newpara{Geometry prior.}
NeoVerse and GeoDYN build the WorldMirror prior from the source video with the ground-truth intrinsics and depth of the source frames, which the renderings provide exactly, so that the comparison separates how the prior is delivered from errors of the reconstruction; Sec.~\ref{sec:supp_coverage_error} repeats it with WorldMirror's own depth. BulletTime and SpaceTimePilot use no geometry prior.

\newpara{Prompts.}
Every video has a three-part prompt: a scene caption, a description of the camera path, and a fixed sentence for the temporal pattern.
Qwen3-VL-8B-Instruct~\citep{bai2025qwen3vl} writes the caption once per scene from the T0 forward video.

\subsection{Camera and Time Queries}
\label{sec:supp_queries}
\newpara{Spatial control.}
For SpatialVID and DynPose, each trajectory moves from the source camera to an
endpoint over 80 frames, interpolating rotation spherically and translation
linearly. We use six trajectory families: pan and tilt ($15^\circ$), lateral,
vertical, and forward translation (0.1 scene units), and orbit ($15^\circ$ with
unit radius). Each video uses one direction per family, alternating directions
across videos. The target camera is
$\mathbf P_t^{\rm desired}=\mathbf P_t^{\rm src}\mathbf C_t$, where $\mathbf C_t$
is the relative motion, and the source intrinsics are kept.

\newpara{Temporal control.}
Cam$\times$Time queries specify a requested scene time for each of the 81 output
frames, covering direction (backward, zigzag), bullet time (early, middle, late),
and motion speed (slow motion). Requested times are expressed on the source frame
axis and may be fractional; camera paths and scene times are given as separate
inputs.

\subsection{Metrics}
\label{sec:supp_metrics}
\newpara{Reconstruction metrics.}
PSNR, SSIM~\citep{wang2004ssim}, and LPIPS~\citep{zhang2018lpips} (AlexNet) are
computed per frame against the ground-truth target at $480\times832$ and averaged
over clips.

\newpara{FID and FVD.}
FID~\citep{heusel2017fid} uses Inception features of all frames, and
FVD~\citep{unterthiner2018fvd} uses I3D features of 16 uniformly sampled frames
of each video. On Cam$\times$Time and BlenderObj (Table~\ref{tab:supp_temporal}), the ground-truth
targets serve as references; on
SpatialVID and DynPose, which have no target views, the source videos
are used instead.

\newpara{VBench.}
We report five VBench~1.0~\citep{huang2024vbench} dimensions: subject consistency,
background consistency, aesthetic quality, imaging quality, and temporal
flickering (Table~\ref{tab:supp_vbench}).

\subsection{Camera Evaluation}
\label{sec:supp_mono_eval}\label{sec:supp_controlled_comparison}
We estimate the camera trajectories of the source and generated videos with
ViPE~\citep{huang2025vipe} using Depth Anything 3~\citep{lin2025depthanything3} depth on
Cam$\times$Time, SpatialVID, DynPose, and BlenderObj (Sec.~\ref{sec:supp_coverage_error}). For the monocular benchmarks, the target trajectory is
obtained by composing the estimated source trajectory with the instructed relative
motion. The generated trajectory is aligned to the target with Sim(3) Umeyama
alignment, and we report the camera-center error relative to the median scene depth
(translation, \%) and the geodesic rotation error (degrees).
In Tab.~\ref{tab:controlled}, camera errors average all cases (186 Cam$\times$Time and 300
SpatialVID cases), as in Tab.~\ref{tab:mono}: a case whose similarity fit is degenerate, that is, whose
least-squares scale is not positive or not finite (for example, for a reversed or static generated
trajectory), is scored with the scale clamped to zero, translation error is capped at 100\% of the
scene depth, and rotation error does not depend on the scale. The
scale is clamped to zero in 36, 49, 14, 31, and 15 Cam$\times$Time cases for WorldMirror, NeoVerse
(1.3B), NeoVerse (14B), GeoDYN (1.3B), and GeoDYN (14B), and in 20, 4, 11, and 6 SpatialVID cases
for the last four. Tab.~\ref{tab:ablation} averages over all 186
Cam$\times$Time cases.

\section{Differences from GeoNVS}
\label{sec:supp_geonvs}
GeoDYN shares three elements with GeoNVS~\citep{kang2026geonvs}: features are uplifted onto Gaussians
by a rendering-weighted average at every denoising step, their renderings enter the backbone through
gated cross-attention (Eq.~\eqref{eq:feature_fusion}), and training renders the uplifted features back
to the input views and aligns them with the original features by a cosine loss
(Eq.~\eqref{eq:source_loss}). The two methods differ in five respects. First, GeoNVS synthesizes novel views of a static scene from posed reference images, with
static 3D Gaussians as the prior, so it controls only the camera. GeoDYN synthesizes videos of a
dynamic scene from a monocular source video along a camera--time trajectory, which adds temporal
control, such as bullet time, slow motion, and backward or zigzag playback, to camera control. It
uplifts the features of each source time onto the matching slice of the 4D Gaussians, renders them
at the requested time, and also renders a Gaussian-indexed source-correspondence map that gives each
target pixel its source time and location (Sec.~\ref{sec:supp_source_corr}). Second, GeoNVS
fine-tunes camera-conditioned U-Net backbones with LoRA, so its backbone already receives the target
camera, and the rendered features correct the backbone features. GeoDYN uses a frozen Wan2.1
DiT~\citep{wan2025} that takes no trajectory input, so the camera and the time reach the backbone
only through the target-aligned tokens of the control branch. Third, GeoNVS uplifts the backbone's
own reference-view features, aggregated from its multi-scale encoder into one map at the latent
resolution. GeoDYN uplifts control-branch features computed from the clean source video, after a
projector maps each token to $r^2$ features of 64 channels on a grid $r$ times finer
(Eq.~\eqref{eq:highres_projection}), with $r=2$ in GeoDYN (1.3B) and $r=4$ in GeoDYN (14B), so the
per-Gaussian feature stays small while transport runs above the token resolution. Fourth, GeoNVS
applies its adapter once per denoising step, between the encoder and the decoder of its U-Net: it
uplifts the aggregated encoder features and adds the corrected features to the decoder through skip
connections. GeoDYN applies transport after each of its eight control blocks, uplifting, refining, and
rendering the output of that block anew and fusing the result into a different backbone block.
Fifth, GeoNVS refines the rendered 2D features with a ResNet, after adding a positional encoding of
the Gaussian that contributes most to each pixel, and keeps the opacities of the prior. GeoDYN
refines the Gaussians themselves before rendering, with 4D sparse convolutions that update their
features and opacities (Sec.~\ref{sec:supp_refinement}), so the compositing weights of the transport
also adapt. The adaptive fusion taken from GeoNVS is effective but does not explain the advantage of GeoDYN on
its own (Sec.~\ref{app:reimpl}). In place of the additive injection of NeoVerse (1.3B), it improves
PSNR, SSIM, LPIPS, FID, and FVD on Cam$\times$Time, lowering FID from 100.63 to 65.89 and FVD from
715.91 to 534.21, yet GeoDYN (1.3B) remains better in all five with fewer trainable parameters
than NeoVerse (1.3B) + adaptive fusion (Table~\ref{tab:supp_fusion_matched}). The remaining gap is largest where the prior covers the
target: 1.47\,dB in strong-prior PSNR, against 0.20\,dB in weak-prior regions.

\section{What the Backbone Can Copy}
\label{sec:supp_copy}
\begin{figure*}[t]\centering
\includegraphics[width=\linewidth]{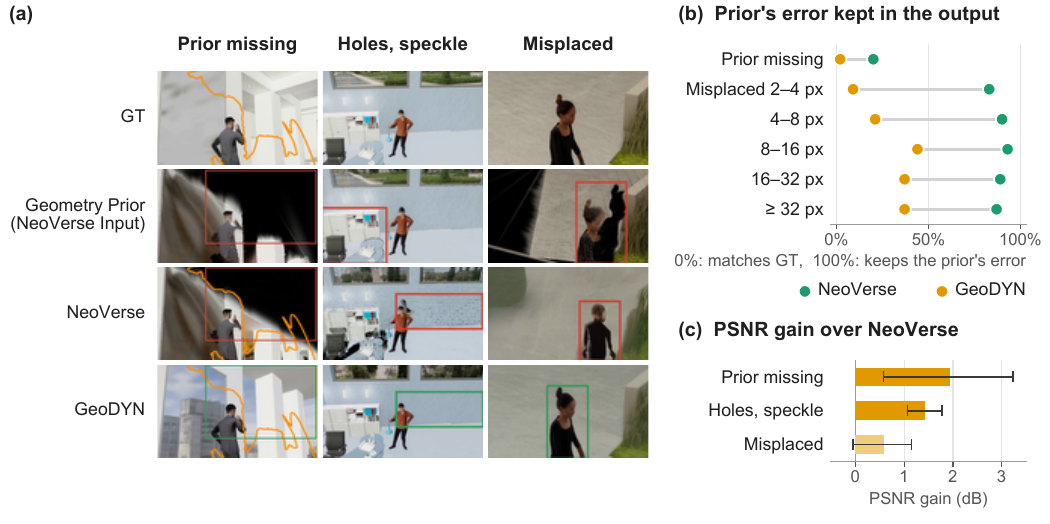}
\vspace{-6mm}
\caption{\textbf{What the backbone can copy.} (a) Examples of the three render errors of (c) on Cam$\times$Time. The first two columns compare GeoDYN (14B) with NeoVerse (14B), and the third the matched 1.3B pair. (b) Share of the prior's error kept in the output by the matched 1.3B pair, where the prior is missing and where it misplaced the content, binned by the shift. (c) PSNR gain of GeoDYN (1.3B) over NeoVerse (1.3B) in the patches of each render error, with 95\% scene-bootstrap intervals.}
\label{fig:supp_copy}
\end{figure*}
Section~\ref{sec:supp_geonvs} shows that the adaptive fusion taken from GeoNVS does not explain the advantage of
GeoDYN and that the remaining gap is largest where the prior covers the target. We trace it to what
the backbone receives. Pixel rendering gives the backbone a color image of the prior at the target
view, so the backbone can copy it, including its holes, speckle, and misplaced content. Feature
transport forms no rendered color: the Gaussians only decide where the source-video features go, and
the backbone can only weigh what arrives (Eq.~\eqref{eq:feature_fusion}). If this difference explains
the gap, GeoDYN should gain where the render is wrong, and both models should follow a prior whose
geometry is wrong but consistent.

We test both predictions on the 186 Cam$\times$Time clips with the matched 15K-step models of
Tab.~\ref{tab:controlled}, which share the backbone, the WorldMirror prior, and the training data. At
frames $0,4,\dots,80$, we classify each $32\times32$ patch of the target view by what is wrong with the
prior render there, using the accumulated alpha of the prior and the optical flow from the ground truth
to the render: the prior is \emph{missing} where the alpha is below 0.1, has \emph{holes and speckle}
where it lies between 0.1 and 0.9, and has \emph{misplaced} the content where the flow shifts it by
8\,px or more. For each patch, we measure the share of the prior's error that remains in the output:
where the prior is missing, how much of the hole the output keeps, and where the prior misplaced the
content, where the output puts it between the ground-truth position (0\%) and the position in the
prior (100\%). Intervals are 95\% bootstrap intervals over the 31 scenes.

Fig.~\ref{fig:supp_copy} supports the first prediction. Where the prior is missing, NeoVerse (1.3B)
keeps 20\% of the prior's error in the output, against 2\% for GeoDYN (1.3B). NeoVerse (1.3B) also leaves
misplaced content near the position in the prior at every shift, whereas GeoDYN (1.3B) moves it toward
the ground truth, most of all for small shifts (Fig.~\ref{fig:supp_copy}b). GeoDYN (1.3B) gains
1.95\,dB of PSNR where the prior is missing and 1.42\,dB where it has holes and speckle, both with
intervals above zero, and 0.58\,dB in misplaced patches, where the interval includes zero
(Fig.~\ref{fig:supp_copy}c). In the examples of Fig.~\ref{fig:supp_copy}a, the hole and the misplaced
person of the render reappear in the output of NeoVerse, and its speckle turns into streaks and a
ghost, while the output of GeoDYN shows none of them.

The adaptive fusion alone does not produce these gains: the gate can turn off a missing prior, but
it cannot remove the wrong colors of a prior that is present. With the adaptive fusion in place of its
additive injection (Sec.~\ref{app:reimpl}), NeoVerse (1.3B) keeps 4\% of the prior's error where the
prior is missing (against 20\%) and follows the misplacement less (50\% against 89\% on average), but it
gains nothing over the original NeoVerse (1.3B) in patches with holes and speckle or misplaced content
($-0.06$ and $-0.44$\,dB).

The second prediction holds as well: the fusion weight of GeoDYN follows the coverage of the prior
rather than its correctness (Sec.~\ref{sec:supp_wrong_geometry}), and under a depth prior that is wrong
but consistent, the matched pair follows the error to the same extent
(Table~\ref{tab:supp_wrong_geometry_nv}). The advantage of feature transport is therefore specific to
errors that a rendered image carries, such as holes, speckle, and misplaced content. Pixel rendering
hands them to the backbone as colors it can copy, whereas feature transport delivers features that
the backbone can only weigh.

\end{document}